%% file: main.tex
\documentclass{article}

\usepackage{microtype}
\usepackage{graphicx}
\usepackage{subcaption}
\usepackage{booktabs}
\usepackage{multirow}
\usepackage{hyperref}

\usepackage[preprint]{lookahead}
\hypersetup{pdftitle={Looking One Row Ahead: Posterior Uncertainty within Tabular Foundation Models}, pdfauthor={Simon Strebl, Tim Jahn}}

\usepackage{amsmath}
\usepackage{amssymb}
\usepackage{mathtools}
\usepackage{amsthm}
\usepackage[capitalize,noabbrev]{cleveref}

\theoremstyle{plain}
\newtheorem{theorem}{Theorem}[section]
\newtheorem{proposition}[theorem]{Proposition}

\theoremstyle{definition}
\newtheorem{definition}[theorem]{Definition}
\theoremstyle{remark}

\usepackage{xcolor}
\usepackage{xspace}
\newcommand{\Rate}{\emph{Rate}\xspace}
\newcommand{\Size}{\emph{Size}\xspace}
\newcommand{\ES}{\emph{ES}\xspace}
\usepackage{tikz}                                  %
\usetikzlibrary{arrows.meta, patterns, decorations.pathreplacing}
\newcommand{\setupname}[1]{\texttt{#1}}           %

\newcommand{\E}{\mathbb{E}}

\DeclareMathOperator{\Cov}{Cov}
\DeclareMathOperator{\Var}{Var}

\papertitlerunning{Looking One Row Ahead: Posterior Uncertainty within Tabular Foundation Models}

\begin{document}
\raggedbottom   %

\twocolumn[
  \papertitle{Looking One Row Ahead: \\
  Posterior Uncertainty within Tabular Foundation Models}

  \begin{paperauthorlist}
    \paperauthor{Simon Strebl}{tub}
    \paperauthor{Tim Jahn}{tub}
  \end{paperauthorlist}
  \paperaffiliation{tub}{Technische Universit\"at Berlin, Berlin, Germany}
  \papercorrespondingauthor{Simon Strebl}{s.strebl@tu-berlin.de}

  \paperkeywords{martingale posterior, prior-data fitted networks, tabular foundation models, flow matching, uncertainty quantification}

  \vskip 0.3in
]

\printAffiliationsAndNotice{}

\input{sections_v2/00_abstract}
\input{sections_v2/01_introduction}
\input{sections_v2/02_background}
\input{sections_v2/03_lookahead}
\input{sections_v2/07_related}                      %
\input{sections_v2/05_setup}
\input{sections_v2/06_results}
\input{sections_v2/08_conclusion}

\section*{Acknowledgements}
Funded by the Deutsche Forschungsgemeinschaft (DFG, German Research Foundation) under Germany's Excellence Strategy
-- The Berlin Mathematics Research Center MATH+ (EXC-2046/1, EXC-2046/2, project ID: 390685689), project EF-LI-Opt-4
``Adaptive Model Selection for Prior-Data Fitted Networks''.

\bibliography{references}
\bibliographystyle{lookahead}

\newpage
\appendix
\onecolumn
\makeatletter
\def\addcontentsline#1#2#3{\def\@tempa{#1}\def\@tempb{toc}\ifx\@tempa\@tempb
  \addtocontents{toc}{\protect\contentsline{#2}{#3}{\thepage}{\@currentHref}\protected@file@percent}\fi}
\setcounter{tocdepth}{2}
\section*{Contents of the Appendix}
{\parskip\z@ \@starttoc{toc}}%
\makeatother
\newpage
\input{sections_v2/appendix}

\end{document}

%% file: sections_v2/00_abstract.tex
\begin{abstract}
Martingale posteriors replace the prior and likelihood of Bayesian inference by a predictive rule that imputes the
unobserved part of the population, and tabular foundation models (TFMs) are strong predictive rules for small tables.
Predictive resampling with a TFM, however, needs one network call per imputed row and takes minutes per posterior.
Yet the TFM already knows how uncertain it is. One only has to ask it the right way. We
show that looking one row ahead suffices for the first two moments of the regression function, through which
regression coefficients depend on the population. For a coherent predictive rule, the look-ahead yields the posterior
covariance exactly. Against a TFM's drift, it is robust. Our method needs no extra training, applies to any non-copying TFM, and is fast. An additional
look-back corrects the
width of the posterior by observing how far the center moves when rows are left out, and the covariance is widened to match. On an established benchmark and against various baselines, our method is best in real binary classification. In real regression, it comes close to costly or specially trained methods.
\end{abstract}

%% file: sections_v2/01_introduction.tex
\section{Introduction}
\label{sec:intro}

\begin{figure}[!t]                                  %
  \centering
  \input{figures/lookahead}
  \caption{The one-step look-ahead. (1) One TFM call on the observed table $D$ gives the posterior means $m$
  of the regression function at the observed rows. (2) Appending a copy of row $x_i$ with a label $y^\ast$ from the
  predictive of step 1 shows how the predictions react. The weighted mean over three $y^\ast$, one call each
  (one per class for classification), gives row $i$ of the posterior covariance $C$. (3) Each posterior draw of $\theta$ is a weighted fit to means
  drawn from $\mathcal N(m,C)$.}
  \label{fig:schematic}
\end{figure}
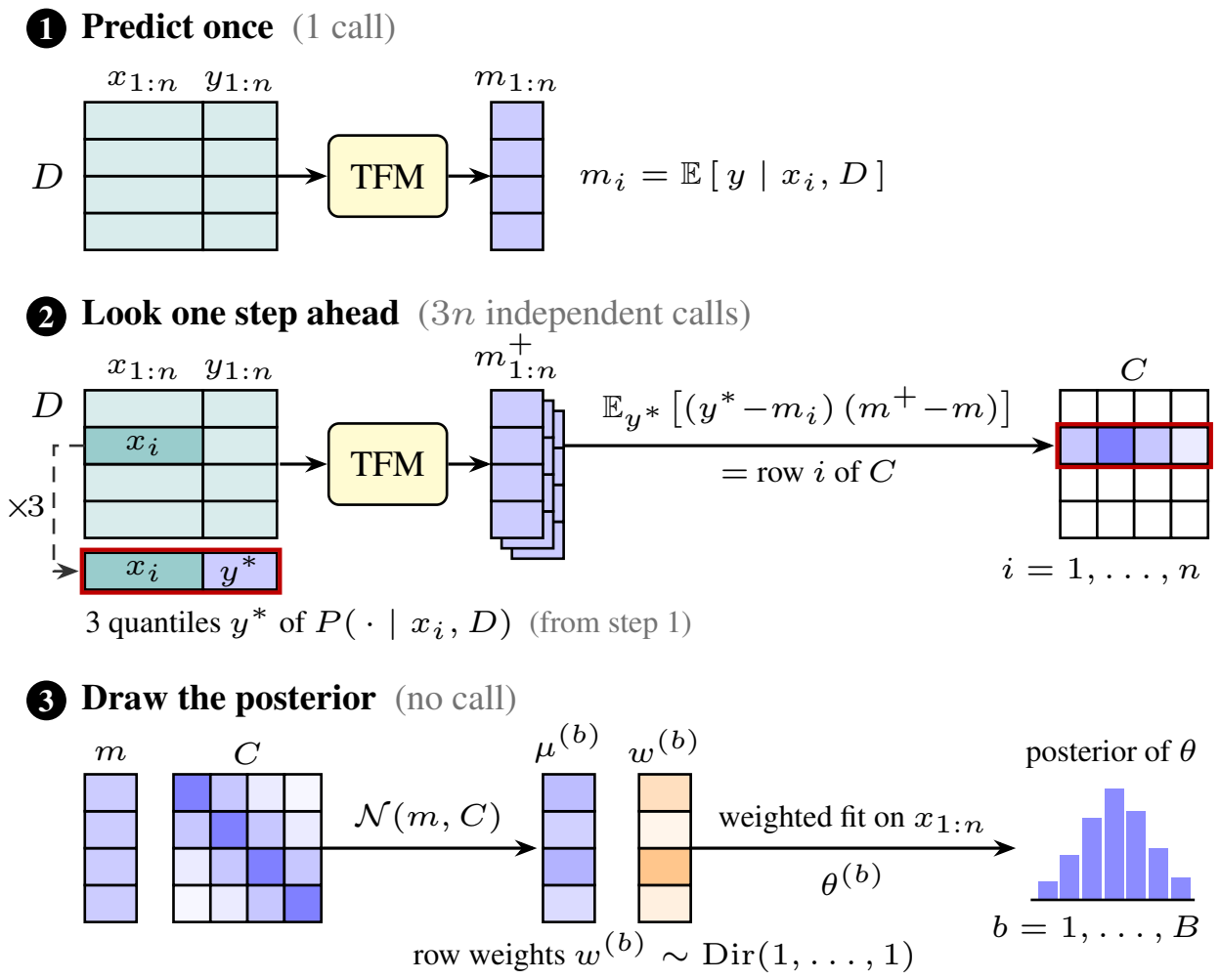

We see only a small table of $n$ rows, yet we ask about a property of the whole population behind it. How uncertain should we be?
To answer this, classical Bayesian uncertainty quantification demands a prior-likelihood pair. Choosing this pair manually is a major challenge in an otherwise powerful inference tool \citep{zhang2022r2d2,bissiri2016general}.
Martingale posteriors proposed by \citet{fong2023martingale} offer a different perspective. Uncertainty about this property, the parameter of interest, does not emerge from the observed data, but from the missing data. If the whole population were observed, the parameter would be known exactly. The key is a predictive rule that imputes the unobserved part of the population. The parameter computed on each imputed population is then one posterior draw. Martingale posteriors thus shift the assumptions from the prior-likelihood pair to the predictive rule.

The framework leaves open which predictive rule to choose, and learned rules are a natural candidate
\citep{lee2023mpnp,nagler2025amp}. For tables, the obvious choice is a tabular foundation model (TFM), a network
pretrained on synthetic tables that predicts on a new table in context, without further training
\citep{hollmann2025tabpfn,qu2026tabiclv2}. \citet{ng2026tabmgp} run predictive resampling \citep{fong2023martingale}
with one: they impute the population one row at a time and sample each label from the TFM given all rows before it.
Such a \emph{rollout} is the baseline for uncertainty quantification with a TFM, but its steps cannot run in parallel,
and one posterior takes minutes on a GPU (\cref{sec:cost}).
\par

A single call already returns the TFM's prediction at every row, but not how these predictions vary together
across possible futures, and this dependence is what turns predictions into a posterior. The rollout obtains it by
simulating whole populations. It stops at a finite horizon $M$, while the martingale posterior is defined in the
limit $M\to\infty$, and since a TFM is not strictly Bayesian \citep{falck2024martingale,fortini2026decomposition}, its predictions drift
along the path (\cref{sec:la-rollout}).

We avoid this cost. The TFM already knows how uncertain it is, and our one-step \textbf{look-ahead} asks it directly. The
coefficients of a linear or logistic working
model depend on the unobserved population only through the regression function at the observed rows, whose value
at row $i$ we denote by $\mu_i$ (\cref{sec:lookahead}). We approximate the posterior of $\mu=(\mu_1,\dots,\mu_n)$ by
a Gaussian whose mean at row $i$ is the TFM's prediction $m_i$. For its covariance, we append a copy of row $i$ with a
label $Y_i^\ast$ sampled from the TFM's own predictive and record
the new predictions $m_j^{+}$ at all observed rows $j$ (\cref{fig:schematic}). If the rule is coherent, that is, the
predictive of one Bayesian model, then
\[ \Cov(\mu_i,\mu_j\mid D)=\E\bigl[(Y_i^\ast-m_i)\,(m_j^{+}-m_j)\,\big|\,D\bigr], \]
where $D$ is the observed table. This holds exactly at every sample size (Proposition~\ref{prop:identity}). The look-ahead thus targets the limit without a
rollout and without training. Its calls run in parallel, and like predictive resampling it applies to any TFM that
does not copy the label of a repeated row (\cref{sec:la-rollout}).

For a TFM, the identity holds only approximately. The TFM's reaction to the appended label has three parts: a drift
that does not depend on the label, a part that is linear in the label, and a remainder. The look-ahead reads the linear
part alone. It is therefore unaffected by the drift, and the identity needs less than coherence. It holds whenever this part and the predictive variance are
the ones that Bayes' rule gives (\cref{sec:la-rollout}).

The look-ahead takes the TFM's predictive variance and the linear part of its reaction as given. If the TFM
understates them, the sets are too small (App.~\ref{app:clt-exact}). A second
step, the \textbf{look-back}, checks the resulting width on the observed rows (\cref{sec:la-lookback}). It leaves out
rows, refits the working model to the TFM's predictions and compares the spread of these fits with the width that the
look-ahead claims. Where the fits vary more, it widens the covariance. This is the step
from model-based to robust standard errors. Its correction can only widen the sets, and nothing is tuned. The
look-back needs only further calls to the TFM, and with binary labels it also shrinks the center toward the
bias-reduced fit of \citet{firth1993bias}.

The estimators $U_n$ and $V_n$ of the predictive central limit theorem \citep{fortini2026decomposition} also avoid
the rollout. They are consistent as $n$ grows, where the identity is exact at every $n$, and $U_n$ counts the drift as
variance, which the look-ahead does not (\cref{sec:la-rollout}). On the real regression tables, both need wider sets
than ours.
In concurrent work, EpICL \citep{braun2026epicl} trains a posterior head on the trunk of a TFM that returns
a joint posterior of the regression function in one forward pass, for regression only. The look-ahead needs no such
head, since the unchanged network's reaction to one more label already separates what it does not know from the noise in the
labels.
Trained networks can also impute the future rows, in a rollout with a buffer \citep{hassan2026buffer} or all at once
by flow matching, as in our FlowMGP. We train both on our own prior, built on that of TabICLv2 \citep{qu2026tabiclv2},
and use them as baselines (App.~\ref{sec:flowmgp}).

On the benchmark of \citet{ng2026tabmgp}, a
look-ahead posterior takes seconds where predictive resampling takes minutes (\cref{sec:cost}).
With the look-back, it reaches the reference coverage (\cref{sec:setup}) on every real regression and binary setup, with both TFMs we
test, TabPFN~3.5 \citep{priorlabs2026tabpfn35} and Kumo Tabular Large \citep[Kumo-L,][]{qu2026kumo}. With binary labels, it is
more accurate than predictive resampling. On the real regression tables, it is as accurate as EpICL's
trained head and close to predictive resampling.
On additional and wider real tables, it reaches the reference coverage on every table with binary labels and, in
regression, on more tables than EpICL's head (\cref{sec:unseen}). With few labels and a pool of unlabeled rows, it gives
better intervals than prediction-powered inference in both tasks (\cref{sec:fewlabels}).

Our contributions are:
\begin{itemize}
  \setlength{\itemsep}{1pt}
  \item A one-step \emph{look-ahead} that turns the reaction of a TFM to one appended row into the posterior covariance
        of the regression function (\cref{sec:lookahead}).
        Special cases of the identity behind it appear in earlier and concurrent work
        \citep{johnson2024experts,braun2026epicl}. New is its use in place of predictive resampling, with class
        labels as well as in regression.
  \item An analysis of how the errors of a TFM enter. The reaction to one appended row splits into a drift, a
        part that is linear in the label and a remainder, and the look-ahead reads the linear part alone
        (Proposition~\ref{prop:split}). It is thus robust to the drift of a TFM's predictions, which predictive
        resampling accumulates along its path (\cref{sec:coherence}).
  \item A \emph{look-back} that checks the look-ahead's width on the observed rows by a jackknife of the center and widens
        the covariance where the network is overconfident (\cref{sec:la-lookback}).
  \item A comparison with predictive resampling, the predictive central limit theorem, EpICL and two trained
        samplers of the future rows on two TFMs, in which our method is best with binary labels on real tables and
        close to costly or trained methods in regression (\cref{sec:experiments}).
\end{itemize}
\par

%% file: figures/lookahead.tex
\newcommand{\calls}[1]{\hspace{0.5em}{\normalfont\color{black!55}(#1)}}   %
\begin{tikzpicture}[x=1cm, y=1cm, font=\scriptsize, >={Stealth[length=1.5mm]}, line width=0.5pt,   %
    ctx/.style={draw=black, fill=teal!15},              %
    rowi/.style={draw=black, fill=teal!40},
    pred/.style={draw=black, fill=blue!20},
    net/.style={draw=black, rounded corners=2pt, fill=yellow!22, minimum width=0.8cm, minimum height=0.55cm, inner sep=1.5pt},
    flow/.style={->, black, semithick},
    copy/.style={->, densely dashed, black!80},
    hl/.style={draw=red!75!black, thick},
    note/.style={font=\tiny, black, inner sep=1pt},
    num/.style={circle, fill=black, text=white, font=\tiny\bfseries, inner sep=0.8pt, minimum size=0.27cm},
    head/.style={anchor=west, font=\scriptsize\bfseries, inner sep=0pt},
    pics/tableD/.style={code={
      \foreach \r in {0,...,3} {
        \draw[ctx] (0.35,0.25*\r) rectangle ++(0.8,0.25);
        \draw[ctx] (1.15,0.25*\r) rectangle ++(0.5,0.25);
      }
      \node[note] at (0.75,1.14) {$x_{1:n}$};
      \node[note] at (1.4,1.14) {$y_{1:n}$};
      \node[net] (-tfm) at (2.4,0.5) {TFM};
      \foreach \r in {0,...,3} { \draw[pred] (3.1,0.25*\r) rectangle ++(0.35,0.25); }
      \draw[flow] (-tfm) -- (3.1,0.5);
    }}]
  \begin{scope}[yshift=4.55cm]
  \node[num] at (0.09,1.5) {1};
  \node[head] at (0.32,1.5) {Predict once\calls{1 call}};
  \pic (a) at (0,0) {tableD};
  \node[anchor=east, inner sep=1pt] at (0.26,0.5) {$D$};
  \draw[flow] (1.65,0.5) -- (a-tfm);
  \node[note] at (3.275,1.14) {$m_{1:n}$};
  \node[note, anchor=west] at (3.65,0.5) {$m_i = \mathbb{E}\,[\,y \mid x_i, D\,]$};
  \end{scope}
  \begin{scope}[yshift=2.6cm]
  \node[num] at (0.09,1.5) {2};
  \node[head] at (0.32,1.5) {Look one step ahead\calls{$3n$ independent calls}};
  \foreach \o in {0.14,0.07} { \foreach \r in {0,...,3} { \draw[pred] (3.1+\o,0.25*\r-\o) rectangle ++(0.35,0.25); } }   %
  \pic (b) at (0,0) {tableD};
  \node[anchor=east, inner sep=1pt] at (0.26,0.9) {$D$};
  \draw[rowi] (0.35,0.5) rectangle ++(0.8,0.25) node[midway, font=\tiny] {$x_i$};
  \draw[rowi] (0.35,-0.35) rectangle ++(0.8,0.25) node[midway, font=\tiny] {$x_i$};
  \draw[pred] (1.15,-0.35) rectangle ++(0.5,0.25) node[midway, font=\tiny] {$y^\ast$};
  \draw[hl] (0.33,-0.37) rectangle (1.67,-0.08);
  \draw[copy] (0.35,0.625) -- (0.14,0.625) |- (0.31,-0.225);
  \node[note, anchor=east, inner sep=0.5pt] at (0.11,0.2) {$\times\!3$};
  \node[note, anchor=west] at (0.31,-0.58) {3 quantiles $y^\ast$ of $P(\,\cdot \mid x_i, D)$\calls{from step 1}};
  \node[note, anchor=east] at (7.95,-0.225) {$i = 1, \dots, n$};
  \draw[flow] (1.67,0.5) -- (b-tfm);
  \node[note, anchor=south] at (3.275,1.04) {$m^{+}_{1:n}$};
  \foreach \r in {0,...,3} { \foreach \c in {0,...,3} { \draw[draw=black, fill=white] (6.95+0.25*\c,0.25*\r) rectangle ++(0.25,0.25); } }
  \foreach \c/\v in {0/22,1/50,2/22,3/8} { \draw[draw=black, fill=blue!\v] (6.95+0.25*\c,0.5) rectangle ++(0.25,0.25); }
  \draw[hl] (6.93,0.48) rectangle (7.97,0.77);
  \node[note] at (7.45,1.14) {$C$};
  \draw[flow] (3.59,0.625) -- (6.91,0.625) node[note, midway, above=1.5pt] {$\mathbb{E}_{y^\ast}\bigl[(y^\ast{-}m_i)\,(m^{+}{-}m)\bigr]$} node[note, midway, below=1.5pt] {$=$ row $i$ of $C$};
  \end{scope}
  \begin{scope}[yshift=0cm]
  \node[num] at (0.09,1.5) {3};
  \node[head] at (0.32,1.5) {Draw the posterior\calls{no call}};
  \foreach \r in {0,...,3} { \draw[pred] (0.35,0.25*\r) rectangle ++(0.35,0.25); }
  \node[note] at (0.525,1.14) {$m$};
  \foreach \r in {0,...,3} { \foreach \c in {0,...,3} {
    \pgfmathtruncatemacro{\k}{abs(3-\r-\c)}
    \pgfmathtruncatemacro{\v}{ifthenelse(\k==0,50,ifthenelse(\k==1,22,ifthenelse(\k==2,8,3)))}
    \draw[draw=black, fill=blue!\v] (0.95+0.25*\c,0.25*\r) rectangle ++(0.25,0.25);
  } }
  \node[note] at (1.45,1.14) {$C$};
  \foreach \r/\v in {0/14,1/30,2/18,3/26} { \draw[draw=black, fill=blue!\v] (3.45,0.25*\r) rectangle ++(0.35,0.25); }
  \foreach \r/\v in {0/12,1/45,2/8,3/25} { \draw[draw=black, fill=orange!\v] (4.1,0.25*\r) rectangle ++(0.35,0.25); }
  \node[note, anchor=south] at (3.625,1.04) {$\mu^{(b)}$};
  \node[note, anchor=south] at (4.275,1.04) {$w^{(b)}$};
  \draw[flow] (1.95,0.5) -- (3.41,0.5) node[note, midway, above=1.5pt] {$\mathcal N(m, C)$};
  \node[note] at (4.275,-0.2) {row weights $w^{(b)} \sim \mathrm{Dir}(1,\dots,1)$};
  \draw[flow] (4.45,0.5) -- (6.65,0.5) node[note, midway, above=1.5pt] {weighted fit on $x_{1:n}$} node[note, midway, below=1.5pt] {$\theta^{(b)}$};
  \foreach \h [count=\k from 0] in {0.12,0.3,0.55,0.75,0.6,0.35,0.15} {
    \fill[blue!45] (6.8+0.15*\k,0.15) rectangle ++(0.13,\h);
  }
  \draw[black] (6.75,0.15) -- (7.86,0.15);
  \node[note] at (7.3,1.14) {posterior of $\theta$};
  \node[note, anchor=east] at (7.95,-0.05) {$b = 1, \dots, B$};
  \end{scope}
\end{tikzpicture}%

%% file: sections_v2/02_background.tex
\section{Background}
\label{sec:background}

\paragraph{PFNs and TFMs.} A prior-data fitted network (PFN) is trained on synthetic datasets from a prior over data-generating processes to predict held-out labels given the rest of a dataset. The minimizer of its log-likelihood loss is the prior's posterior predictive distribution \citep{muller2022pfn}, so a trained PFN approximates Bayesian prediction in one forward pass. TFMs such as TabPFN~3.5 and Kumo-L are PFNs whose prior consists of structural causal models (SCMs). Given a table $D=(x_i,y_i)_{i=1}^n$ as context, a TFM returns the distribution $P(\cdot\mid x,D)$ of the label at covariates $x$, its \emph{predictive}. A \emph{predictive rule} assigns a predictive to every table. A TFM is one, and so is the posterior predictive of a Bayesian model. A TFM's predictive at $x$ depends only on $x$ and $D$, since query rows do not attend to each other.

\begingroup
\setlength{\parskip}{2pt}

\begin{figure}[!t]  %
  \centering
  \includegraphics[width=\columnwidth]{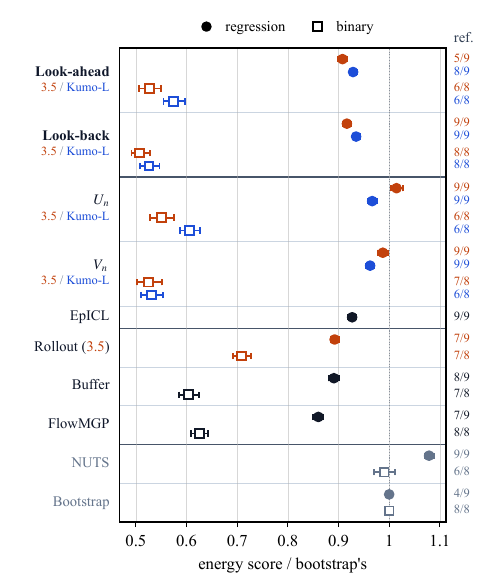}
  \caption{Energy score relative to the Bayesian bootstrap's on the 17 real datasets of the main benchmark
  (9 regression, 8 binary), as geometric means with 90\,\% bootstrap intervals (below 1 is better). Column ref.\ counts the
  datasets whose \Rate reaches ref.\ (\cref{sec:setup}).}
  \label{fig:cost-quality}
\end{figure}

\paragraph{Epistemic Uncertainty of a TFM.}
A predictive mixes two kinds of uncertainty: aleatoric and epistemic. Aleatoric uncertainty is the noise of a label around the regression function $\mu(x)=\E[Y\mid X=x]$. Epistemic uncertainty concerns $\mu$ itself and vanishes with more data.
The posterior of a working model's coefficients depends on the epistemic part alone (\cref{sec:la-mean}), and it needs this part jointly over rows, namely the covariance of $\mu$ at different rows given $D$.
A TFM's predictive at single rows does not provide it.

\paragraph{Martingale Posteriors.}
A predictive rule completes the population one row at a time: starting from $D$, each new row copies the covariates
of a uniformly chosen earlier row, a P\'olya urn \citep{blackwell1973ferguson} as in \citet{ng2026tabmgp}, and takes
its label from the predictive given all rows so far. In the limit, the completed
population has a distribution $F_\infty$, and the martingale posterior (MGP) of \citet{fong2023martingale} is the law
of $\theta(F_\infty)$ given $D$, for a functional $\theta$ such as the least-squares coefficients. This limit exists if
the predictions do not drift on average as rows are appended, i.e.\ if they are martingales (the rows are then c.i.d.,
\citealp{berti2004cid}), or under the weaker a.c.i.d.\ condition \citep{battiston2025acid}. For the posterior
predictive of a Bayesian model, the MGP is that model's posterior. Predictive resampling approximates the MGP
by simulation: it runs the completion many times up to a finite horizon $N=n+M$ and evaluates $\theta(F_N)$ on each.

\endgroup

%% file: sections_v2/03_lookahead.tex
\section{One-Step Look-Ahead}
\label{sec:lookahead}

\label{sec:la-mean}
Since every future row copies the covariates of an earlier row, the completed table contains only copies of
$x_1,\dots,x_n$. Their shares converge to the weights
$w\sim\mathrm{Dir}(1,\dots,1)$ of the Bayesian bootstrap \citep{rubin1981bayesian}, independent of the labels. Let
$\mu_i:=\E[Y\mid X=x_i]$ be the regression function of the completed table at $x_i$ and
let $\tilde x_i:=(1,x_i^\top)^\top$ be the covariates of row $i$ with an intercept.  Then the least-squares coefficients of the
limit are
\[ \theta(F_\infty)=\Bigl(\sum_{i=1}^n w_i\,\tilde x_i\tilde x_i^\top\Bigr)^{-1}\sum_{i=1}^n w_i\,\tilde x_i\,\mu_i, \]
and hence linear in $\mu=(\mu_1,\dots,\mu_n)$ and free of the label noise. For binary labels, $\theta(F_\infty)$ is the weighted
logistic fit to the probabilities $\mu_i$. The target of the uncertainty quantification is therefore the posterior of
$\mu$ given $D$, the regression function at the observed rows. A draw of $\theta$ needs only a draw of $\mu$ and of $w$,
not the whole imputed population.
The observed rows suffice because the completed table has no other covariate values. The
same holds for every functional that depends on the population through its regression function, such as a difference
of group means (App.~\ref{app:functionals}), and the $x_i$ may include rows without a label (\cref{sec:fewlabels}).

A TFM returns the first moment of this posterior directly. The mean of its predictive at any covariate value $x$ is the
posterior mean of the regression function there, so one call gives $m_i:=\E[\mu_i\mid D]$ at every row. It does not
return the second moment, the covariance of $\mu_i$ and $\mu_j$ given $D$ (\cref{sec:background}). The look-ahead obtains it by appending one row to the table and measuring how the means $m_i$ change.

\subsection{Covariance from One Appended Row}
\label{sec:la-identity}
We call a predictive rule coherent if it is the predictive of one Bayesian model, at $D$ and one row further.
\begin{definition}[Coherence]\label[definition]{def:coherent}
A predictive rule is \emph{coherent at} $D$ if there is a law $\Pi(dF\mid D)$ over conditional laws $F$ of the
label given the covariates such that for all $x$, $x'$ and almost all $y$
\begin{gather*}
P(\cdot\mid x,D)=\textstyle\int F(\cdot\mid x)\,\Pi(dF\mid D),\\
P(\cdot\mid x',D^{+})=\textstyle\int F(\cdot\mid x')\,\Pi(dF\mid D^{+}).
\end{gather*}
Here $D^{+}=D\cup\{(x,y)\}$, and $\Pi(dF\mid D^{+})$ is $\Pi(dF\mid D)$ updated by Bayes' rule with the label $y$ at
$x$. The laws $F$ have finite second moments.

\end{definition}
The posterior predictive of a Bayesian model for the label given the covariates is coherent at every $D$, with its posterior being $\Pi(dF\mid D)$. A TFM is trained to approximate such a predictive (\cref{sec:background}, and
remark (vi) of App.~\ref{app:proof-identity} for priors over joint laws). Coherence is thus the aim of the training and not a
property of the trained network, and the gap is significant: on TabPFN~3.5, most of the change of a prediction after one
appended row does not depend on the row's label, which a coherent rule excludes (App.~\ref{app:la-matrix}). A method that reads uncertainty off these changes should therefore ask as little of them
as possible. We first state what the look-ahead computes for a coherent rule (Proposition~\ref{prop:identity}).
\cref{sec:la-rollout} then shows that on a network it reads one part of one update alone, and that the
label-independent change above is not part of it.

To state the result, let $Y_i^\ast\sim P(\cdot\mid x_i,D)$ be a label sampled at the observed row $x_i$, and let $m_j^{+}(Y_i^\ast)$ be the
predictive mean at $x_j$ after the row $(x_i,Y_i^\ast)$ is appended to $D$.
The look-ahead's matrix is
\[ C_{ij}:=\E\bigl[(Y_i^\ast-m_i)\,\bigl(m_j^{+}(Y_i^\ast)-m_j\bigr)\,\big|\,D\bigr]. \]

\begin{proposition}[Covariance identity]\label{prop:identity}
For a predictive rule that is coherent at $D$ and all $i,j\le n$,
\[ C_{ij}=\Cov(\mu_i,\mu_j\mid D). \]
The same holds for any two covariate values in place of $x_i$ and $x_j$.
\end{proposition}

The proof computes $\E[(Y_i^\ast-m_i)(Y'-m_j)\mid D]$ for a second fresh label $Y'$ at $x_j$ in two ways, conditioning
on $F$ and on $Y_i^\ast$ (App.~\ref{app:proof-identity}), an application of the law of total covariance.
Intuitively, the covariance of $\mu_i$ and $\mu_j$ is the reaction of the prediction at
$x_j$ to one more label at $x_i$, weighted by how far the label lies from its mean.
For class labels, the case $i=j$ is the epistemic variance
of \citet{johnson2024experts}.
The identity holds at every $n$, not only asymptotically, which matters on small tables
(App.~\ref{app:clt-exact}).

\label{sec:la-procedure}
\begin{algorithm}[t]
\caption{One-step look-ahead for the limit $N\to\infty$.}
\label{alg:lookahead}
\renewcommand{\algorithmicrequire}{\textbf{Input:}}
\renewcommand{\algorithmicensure}{\textbf{Output:}}
\begin{algorithmic}[1]
  \REQUIRE table $D$, TFM, number of draws $B$
  \STATE $m \gets$ predictive means at $x_{1:n}$ given $D$
  \FOR{$i=1$ {\bfseries to} $n$}
    \STATE $(y_s,\omega_s)_{s\le S} \gets$ label values and weights at $x_i$
    \STATE $m^{+}_s \gets$ the means given $D\cup\{(x_i,y_s)\}$
    \STATE $C_{i\cdot} \gets \sum_{s}\omega_s\,(y_s-m_i)\,(m^{+}_s-m)^\top$
  \ENDFOR
  \STATE $C \gets$ positive semi-definite part of $(C+C^\top)/2$
  \FOR{$b=1$ {\bfseries to} $B$}
    \STATE $\mu\sim\mathcal N(m,C)$, \ $w\sim\mathrm{Dir}(1,\dots,1)$
    \STATE $\theta^{(b)}\gets$ fit of $\mu$ on $x_{1:n}$ with weights $w$
  \ENDFOR
  \ENSURE posterior draws $\theta^{(1)},\dots,\theta^{(B)}$
\end{algorithmic}
\end{algorithm}
\cref{alg:lookahead} estimates the matrix $C$ of Proposition~\ref{prop:identity} with the TFM. The expectation
over $Y_i^\ast$ becomes a weighted sum over $S$ label values per row (line 3): three quantiles of the predictive in
regression (the three-point Gauss--Hermite rule), and the labels themselves for class labels, where the sum is exact
(App.~\ref{app:la-calls}). The $1+nS$ calls are independent of each other and run in batches, and the posterior
draws need no further call.

\subsection{What the Look-Ahead Approximates}
\label{sec:la-approx}
The look-ahead replaces the posterior of $\mu$ by the Gaussian with the same mean and covariance.
Since least squares is linear in $\mu$, the mean and the covariance of $\theta$ given the weights $w$ are exact for a
coherent predictive, and so are those of any other linear functional of the regression function.
A network that predicts well but whose reaction to an appended row is off gives a well-centered posterior of the wrong
width, since the center comes from its prediction and the width from its reaction (\cref{sec:controlled} measures
both).
As long as no $C_{ii}$ exceeds the predictive variance $v_i$ at its row, the output in regression is the exact
posterior of a coherent Gaussian model that has the network's predictive means and variances and whose one-step
reaction gives the same matrix $C$ (remark (iv) of App.~\ref{app:proof-identity}).

\subsection{How the Network's Errors Enter}
\label{sec:la-rollout}

Proposition~\ref{prop:identity} covers the rule that a TFM is trained toward. The trained network is not coherent,
and the gap is not small (\cref{sec:la-identity}). This subsection therefore analyzes the reaction to one appended row by splitting it into three parts. We show which
of them $C$ reads for any rule and name the errors of a network that enter the look-ahead (proof in
App.~\ref{app:proof-split}).
Let
$v_i:=\Var(Y_i^\ast\mid D)$ be the predictive variance at $x_i$, and
\begin{gather*}
d_{ij}:=\E\bigl[m_j^{+}(Y_i^\ast)\mid D\bigr]-m_j,\\
b_{ij}:=\Cov\bigl(Y_i^\ast,m_j^{+}(Y_i^\ast)\mid D\bigr)/v_i,\\
e_{ij}(y):=m_j^{+}(y)-m_j-d_{ij}-b_{ij}\,(y-m_i).
\end{gather*}
The mean at $x_j$ then moves by
\[ m_j^{+}(y)-m_j=d_{ij}+b_{ij}\,(y-m_i)+e_{ij}(y), \]
that is, by the \emph{drift} $d_{ij}$, the expected move, which does not depend on the label, by the \emph{gain} $b_{ij}$ times
the label's deviation, and by a remainder that depends on the label but not linearly. A coherent rule has no drift,
since its means are a martingale, but it has a gain and in general a remainder. Drift and gain are the intercept and
the slope of the least-squares line of the move on the label, and the remainder is its residual.
\begin{proposition}[Three parts of the reaction]\label{prop:split}\label{prop:drift}
For any predictive rule with finite second moments and all $i,j\le n$, the three parts of the move are
uncorrelated given $D$,
\begin{align*}
&\E\bigl[(m_j^{+}(Y_i^\ast)-m_j)^2\,\big|\,D\bigr]\\
&\quad=d_{ij}^2+v_i\,b_{ij}^2+\E\bigl[e_{ij}(Y_i^\ast)^2\,\big|\,D\bigr],
\end{align*}
and the look-ahead's matrix holds the second part alone,
\[ C_{ij}=\Cov\bigl(Y_i^\ast,m_j^{+}(Y_i^\ast)\mid D\bigr)=v_i\,b_{ij}. \]
The remainder is zero for labels with two values.
\end{proposition}
The drift drops out of $C$ because the label's deviation has mean zero, and the remainder because it is
uncorrelated with the label. The look-ahead thus reads the gain and nothing else, and neither of the two other parts
can widen or narrow it. It returns the covariance of a posterior whenever the rule has the predictive variance and the
gain of that posterior at $D$, as every coherent rule does (remark (v) of App.~\ref{app:proof-identity}), so errors in these two
are the ones it inherits (\cref{sec:la-lookback}).
TFMs drift (\cref{sec:la-identity}, App.~\ref{app:la-matrix}), as is known for TabPFN
\citep{ng2026tabmgp,fortini2026decomposition}, and both networks also have a remainder (\cref{tab:split}).

The look-ahead is the shortest possible rollout: it takes one step, and the identity stands in for all further ones.
We call a rule \emph{coherent along a rollout} if $\Pi(dF\mid D)$ of \cref{def:coherent}, updated by Bayes' rule row
by row, gives its predictive at every table the rollout passes through. For such a rule, the look-ahead's covariance
is exact (Proposition~\ref{prop:identity}), the rollout has the same width as $M\to\infty$, and the covariance of the
means after $K$ imputed rows and the expected look-ahead matrix at that table add up to $C$
(Proposition~\ref{prop:budget} in App.~\ref{app:proof-budget}), which gives a check of this coherence on a network
(\cref{sec:coherence}). There, the look-ahead inherits the error of one update and the rollout the errors along its
whole path, where the drifts add up and the squares of the two other parts add to the spread
(remark (iii) of App.~\ref{app:proof-split}). The estimator $U_n$ (App.~\ref{app:clt-impl}) sums the second moments of these moves
and so holds the squared drift and remainder next to the gain (remark (i) of App.~\ref{app:proof-split}), and $V_n$ sums squared steps along the observed rows
(\cref{sec:related}).

\par

\emph{Inputs and the copy check.} In practice, the look-ahead needs predictive means given $D$ alone and with one additional row (in
regression also quantiles given $D$), and one property that every coherent predictive has: a repeated row counts as new evidence. For a
coherent predictive, an appended copy of $x_i$ with label $y$ moves the prediction at $x_i$ toward $y$ by the epistemic
share $\psi=C_{ii}/v_i\le1$ on average over $y$, and $\psi<1$ whenever
the labels carry noise.
Some TFMs instead copy the label of an exact duplicate, as if it belonged to the same
individual. Their reaction then measures the copy, not their uncertainty. A copy check of $\psi$ takes one call per row
(App.~\ref{app:copy}).

\subsection{Look-Back: Checking the Width on the Observed Rows}
\label{sec:la-lookback}

Two quantities of the network enter $C$, its predictive variance and its gain (\cref{sec:la-rollout}). Neither is
compared with the observed labels. If the network understates one of them, the sets are too small, and $C$ does not
show it. This occurs on small tables whose posterior is known exactly (App.~\ref{app:clt-exact}). The look-back checks
the width
against the observed labels by removing rows and recording how far the center moves.

We draw $R$ random subsets of $n-h$ rows. From each, the TFM predicts all $n$ rows, and the working model is fitted to
these predictions. The coefficients $\hat\theta_1,\dots,\hat\theta_R$ give the delete-$h$ jackknife estimate
\citep{shao1989general} of the center's sampling covariance,
\[ V_{\mathrm{jack}}=\frac{n-h}{h}\,\widehat{\Cov}\bigl(\hat\theta_1,\dots,\hat\theta_R\bigr). \]
For the same coefficients, the look-ahead claims the covariance $A=JCJ^\top$, where $J$ maps the regression function
to the coefficients (for least squares, $J=\tilde X^{+}$ with $\tilde X:=(\tilde x_1,\dots,\tilde x_n)^\top$). For a
coherent rule whose model fits the data, the two agree to first order. Where the jackknife finds more variance, we add
the difference before the draws of \cref{alg:lookahead},
\[ C\;\leftarrow\;C+\tilde X\,\bigl(V_{\mathrm{jack}}-A\bigr)_+\,\tilde X^\top, \]
with $(\cdot)_+$ the positive semi-definite part. This is the step from model-based to robust standard errors, and it
keeps at least the larger of the two variances in every direction. With the exact sampling covariance, it leaves a
well-specified linear rule unchanged and restores the scale of one that understates its label noise
(Proposition~\ref{prop:lookback} in App.~\ref{app:proof-lookback}, App.~\ref{app:lb-check}).

For class labels, the logistic fit is not linear in $\mu$, and we use the scalar form $C\leftarrow\max(1,Q)\,C$ with
$Q=\operatorname{tr}(V_{\mathrm{jack}})/\operatorname{tr}(A)$ and $J$ the Jacobian of the fit at $m$. A wider set does not
repair a center that is off, so there we also shrink the center toward the bias-reduced fit of \citet{firth1993bias},
with the weight of \citet{green1991james} (App.~\ref{app:lb-details}).

The width correction only widens, its scale is not tuned, and it adds $R$ calls on smaller tables ($n$ more for the
shrinkage). In contrast to $V_n$, it is a lower bound for the look-ahead's width and not the estimate itself
(App.~\ref{app:clt-impl}).
App.~\ref{app:ablate} removes or replaces $C$, the jackknife and the center one at a time.
\par

%% file: sections_v2/07_related.tex
\section{Related Work}
\label{sec:related}

\paragraph{Predictive Resampling with TFMs.} \citet{ng2026tabmgp} use TabPFN~v2, a TFM by \citet{hollmann2025tabpfn}, as the predictive rule for martingale posteriors. Each future row takes its covariates from a P\'olya urn over all previous rows and its label from the TFM and is appended to the context, until a finite horizon is reached.
TFMs are only approximately Bayesian, so their rollouts need not be martingales \citep{falck2024martingale}, and the diagnostics of \citet{ng2026tabmgp} suggest that TabPFN~v2's are not. To guarantee the property, \citet{nagler2025amp} continue a single PFN predictive with a copula update that is a martingale by construction.
This update works at one covariate value at a time and gives no joint law across rows, hence no posterior for the
coefficients.
The look-ahead instead takes a single step at the observed table, and the drift of the predictions does not enter it
(Proposition~\ref{prop:drift}).

\paragraph{Trained Samplers.}
Predictive resampling can also be made faster by training a network to sample the future rows. This is done row by row, with the encoded context cached and each new sample attending to the earlier ones \citep{hassan2026buffer}, or for all rows at once, as MPNP \citep{lee2023mpnp} does for neural processes. For tables, we build such a joint sampler ourselves, FlowMGP (App.~\ref{sec:flowmgp}). We include it and the cached sampler as baselines trained for this task, both on one prior that we adapt from TabICLv2's \citep{qu2026tabiclv2} so that observed covariates recur with fresh labels (\cref{sec:setup}).

\paragraph{Epistemic Tabular Foundation Models.}
EpICL \citep{braun2026epicl} trains a head on the trunk of Kumo-L \citep{qu2026kumo}, frozen except for its last two
in-context layers. The head returns a joint law of the regression function directly, a warped Student-$t$ process over
any set of rows. Separately, as a baseline for a frozen TFM, its authors append one row at two label values and take the difference of
the predictions, which they call an autoregressive joint and use to choose rows for batch active learning.
This is the identity behind the look-ahead
with a two-point rule, justified there for a Gaussian joint law.
We show that the identity holds for any coherent
predictive and is unaffected by label-independent drift (\cref{sec:la-rollout}).

\paragraph{Asymptotic Approximations.}
A rollout can also be shortened or avoided by asymptotics. For parametric rules, \citet{fong2024asymptotics} replace
its tail by a Gaussian limit. For TabPFN, \citet{fortini2026decomposition} give the estimators $U_n$ and $V_n$
from the steps that the predictive means take when a row joins the table: $U_n$ uses the step after one further row
with a label from the predictive, $V_n$ the steps along the observed rows as they enter one at a time
(App.~\ref{app:clt-impl}).
Like $U_n$, the look-ahead appends one row, but it weights the reaction by the label's
deviation from its mean, which removes the label-independent part (\cref{sec:controlled}, App.~\ref{app:clt-exact}).

%% file: sections_v2/05_setup.tex
\section{Experimental Setup}
\label{sec:setup}

\paragraph{Benchmarks.}
We use the benchmark and protocol of \citet{ng2026tabmgp}. It includes 16 linear regression setups (7 synthetic, 9 real) and 12 binary setups (4 synthetic, 8 real), with $n=20$ to $100$ rows and up to $12$ covariates. Its remaining two setups, \setupname{wine} and \setupname{yeast}, have five classes and $n=200$ (App.~\ref{app:setups}). Each setup draws 100 tables of $n$ observations from a population $F^*$, the known data-generating process (synthetic) or the full dataset (real). For each, a method returns $B=100$ draws of the posterior for the risk minimizer $\theta(F^*)$. Methods limited to a finite number of future rows return draws of $\theta(F_N)$ at the horizon $N=n+500$. All other methods are read in the limit $N\to\infty$ (App.~\ref{app:attainable} gives the effect of the horizon).
Since the benchmark has 17 real regression and binary setups, none with more than 12 covariates, we add 20 real tables from OpenML \citep{bischl2021openml} of similar size and 22 wider ones with 13 to 30 covariates and $n\le200$ (App.~\ref{app:unseen}).

\paragraph{Metrics.}
Following \citet{ng2026tabmgp}, we report the Rate and the Size, and we add the energy score. In each of the 100 repetitions, we form the axis-parallel ellipsoid around the mean of the $B=100$ draws that contains 95\,\% of them, and the \emph{Rate} is the share of repetitions in which this ellipsoid contains $\theta(F^*)$ (\cref{fig:metrics}). Because even the exact posterior stays below the nominal 0.95 (App.~\ref{app:attainable}), we compare the Rate with that of a reference posterior of the right width, which we call \emph{ref.} This reference is centered at the least-squares or logistic-regression estimate on the observed table and uses that estimate's sampling covariance under $F^*$. All methods are compared with this one reference, since $\theta(F^*)$ is the target of each. Across the 28 setups, ref.\ lies between 0.80 and 0.93. In logistic regression with $n\le 100$, the estimate on the observed table has a large sampling spread, so the reference is wide there and a method can cover as often with a much smaller set (App.~\ref{app:attainable}).
A Rate reaches ref.\ if it is at most 0.05 below it.
Since larger sets cover more easily, we also report the \emph{Size}, the median trace of the draws' covariance divided by the reference's. Among methods whose Rate reaches ref., smaller is better.
The energy score (\emph{ES}) is the mean distance of the draws to $\theta(F^*)$ minus half their mean distance to each other (\cref{fig:es}). As a proper scoring rule, it rewards calibration and sharpness together \citep{gneiting2007strictly}. %
We report it relative to the Bayesian bootstrap's in \cref{fig:cost-quality} and \cref{tab:main,tab:main-syn}, so values below 1 are better. Because sets that are too narrow can still score well, we read the ES only for methods whose Rate reaches ref.

\paragraph{Baselines.}
We compare with the predictive resampling of \citet{ng2026tabmgp}, using TabPFN~3.5 \citep{priorlabs2026tabpfn35} in
place of their TabPFN~v2 \citep{hollmann2025tabpfn}. This autoregressive \emph{rollout}, as we call it, is run in our batched implementation (App.~\ref{app:repro}) on the same observed tables and urns at its
authors' horizon $N=n+500$. Our look-ahead runs on the same network in the same configuration (one forward pass per call, no ensembling, the query fingerprinted as a new row, App.~\ref{app:copy}), so look-ahead against rollout compares two procedures on one network.
We also run the look-ahead, $U_n$ and $V_n$ on Kumo-L \citep{qu2026kumo}, but not its rollout, which takes several
times as long as that of TabPFN~3.5. App.~\ref{app:v2} repeats the comparison on TabPFN~v2.
App.~\ref{sec:quality} also gives the copy check by which we chose TabPFN~3.5 and Kumo-L among nine networks.
Two trained samplers show what a network trained for the task adds. The cached sampler of \citet{hassan2026buffer} with a buffer of 32 rows (\emph{Buffer}) imputes the future row by
row. \emph{FlowMGP} imputes all future labels at once by flow matching. Both are trained on the same prior, an adapted
TabICLv2 SCM prior \citep{qu2026tabiclv2} (App.~\ref{sec:flow-prior}), so look-ahead against them also compares two networks
and priors. Like the rollout, they stop at $N=n+500$, and they are trained on regression and binary labels only.
\emph{EpICL} \citep{braun2026epicl} returns a joint law of the regression function
from a TFM's trunk (\cref{sec:related}). The released model is a regressor and enters the regression comparisons only.
The estimators $U_n$ and $V_n$ of the predictive central limit theorem \citep{fortini2026decomposition} read the variance
from how the predictions move when a row joins the table (App.~\ref{app:clt-impl}).
Three classical posteriors complete the comparison: NUTS \citep{hoffman2014nuts}, the conjugate NIG posterior (regression) and the Bayesian
bootstrap (App.~\ref{app:protocols}).

%% file: sections_v2/06_results.tex
\section{Results}
\label{sec:experiments}

\input{sections_v2/tab_main}

\subsection{The Main Benchmark}
\label{sec:benchmark}

The 17 real and 11 synthetic setups are summarized in \cref{tab:main} and \cref{tab:main-syn}, respectively.
Averaging over the setups of a group hides individual failures. A method can have the lower mean \ES\ and still
reach the reference \Rate\ on fewer setups. We therefore report the number of setups that reach the reference
next to each mean. The tables give an overview of the baselines and our methods. Results per setup are in
App.~\ref{app:persetup}.
Intervals for the comparisons of this section are in App.~\ref{app:paired}.

\paragraph{Real tables.} With binary labels, the look-ahead on TabPFN~3.5 and $V_n$ have the lowest \ES\ among the
methods without look-back (0.53 each), but miss one or two of the eight references. Adding the look-back lowers
the \ES\ further (from 0.53 to 0.51 on TabPFN~3.5, from 0.57 to 0.53 on Kumo-L) and reaches all eight references.
On TabPFN~3.5 this gain rests on \setupname{sepsis}, one of the two setups that the look-ahead misses. On Kumo-L the
look-back also lowers the \ES\ on the six setups that both reach (App.~\ref{app:paired}).
The trained samplers follow: the Buffer has the lower \ES\ (0.60 against 0.63), while FlowMGP reaches one
reference more (8/8 against 7/8). The rollout on TabPFN~3.5 misses one reference and has slightly wider
posteriors (\Size\ 0.30 against 0.27 and 0.28) and a higher \ES\ (0.71).
Its \Size\ is 1.7 times the look-ahead's on the same network (0.30 against 0.18), and the drift of the network's
predictions accounts for this excess (\cref{sec:coherence}).
NUTS and the Bayesian bootstrap have the
widest posteriors (\Size\ 0.41 and 0.48) and the highest \ES\ (0.99 and 1).
In regression, the rollout and the trained samplers have the lowest \ES\ (0.86 to 0.89), but miss one or two of
the nine references. With the look-back, the look-ahead reaches all nine on both networks, at an \ES\ of 0.92
and 0.93. EpICL, which is also built on Kumo-L, reaches all nine as well, at the same \ES\ (0.93) and with
narrower posteriors (\Size\ 0.74 against 1.10 and 1.15). The plain look-ahead on Kumo-L matches EpICL in \Size\
and \ES\ (0.75 and 0.93) and misses one reference (\setupname{abalone}, \Rate\ 0.79 against 0.88). On these setups, the
trained head therefore does not lower the \ES\ below what our method reads out of Kumo-L itself, but gains the
ninth reference at the narrow width (App.~\ref{app:head-trunk}). $U_n$, $V_n$ (App.~\ref{app:clt-nets}) and NUTS reach every reference, but with a \Size\ of 1.4 to 2.3
and an \ES\ close to the bootstrap's (0.96 to 1.08). The NIG posterior
and the Bayesian bootstrap miss three and five references.

\paragraph{Synthetic setups.} With binary labels, only the rollout, $U_n$, $V_n$ on Kumo-L and the Buffer reach all four references.
The Buffer and $V_n$ on Kumo-L have the lowest \ES\ of these (0.47 and 0.48, against 0.60 to 0.78). NUTS reaches none, and every other
method misses exactly one: \setupname{GMM(0)} or, for the bootstrap, \setupname{logistic}. Among these, FlowMGP has the
lowest \ES\ (0.46), followed by the look-ahead (0.50--0.51), which the look-back does not improve.
In regression the differences are larger. The look-back recovers the one to three references that the look-ahead
misses, at three to four times the \Size\ and a higher \ES\ (about 1.03, from 0.93). All other methods except the
bootstrap (0/7) reach every reference, with \Size\ between 0.90 and 7.33. The Buffer, EpICL and the rollout have
the lowest \ES\ (0.87, 0.89 and 0.90). The rest lie between 0.94 and 1.11, and NUTS at 1.40.

\subsection{Additional Real Tables}
\label{sec:unseen}
On the 20 additional OpenML tables of similar size as the main benchmark, the picture does not change for our methods
(App.~\ref{app:unseen}). With binary labels, the look-ahead reaches all
ten references even without the look-back, at half the rollout's \Size\ and a lower \ES\ (0.35 against 0.60). In
regression, the look-back reaches eight of ten on both networks, while EpICL, the rollout and FlowMGP fall to four or five.
$V_n$ reaches nine, with wider posteriors.

\paragraph{Wider tables.} On the wider tables, methods limited to a finite horizon are not reported due to computation time (rollout) or training scope (FlowMGP and Buffer). The comparison is among the other methods. The look-ahead
again reaches all twelve references with binary labels. $V_n$ has a slightly lower \ES\ than the look-back on both networks
(0.31 and 0.34 against 0.34 and 0.36). In regression, every method built on a network except $V_n$ loses coverage. The
look-back reaches six of ten references on both networks, the look-ahead alone none or two and EpICL two, while $V_n$
reaches nine on TabPFN~3.5 and seven on Kumo-L, with 1.6 and 1.3 times the look-back's \Size. Only NUTS
reaches all ten, with six times the bootstrap's \Size.

\subsection{Inference Time}
\label{sec:cost}
Per posterior on one RTX A6000 (medians over the 28 main benchmark setups), the look-ahead and $U_n$ take 0.70\,s on TabPFN~3.5 and
0.87\,s on Kumo-L, the look-back 1.2 and 1.5\,s, $V_n$, FlowMGP and EpICL 1.6 to 2.1\,s, the Buffer 5.05\,s and the rollout
269\,s. These are medians over $n=20$ to
100, and the methods scale differently with $n$. EpICL makes one forward pass and stays at about 2\,s up to $n=200$. The
look-ahead makes $1+3n$ calls in regression and $1+2n$ with binary labels, each with the $n$ observed rows as context, so its
time grows roughly with $n^2$, as does that of $U_n$. $V_n$ grows alike at two to three times the look-ahead's time. With the
look-back, our method is therefore faster than EpICL at $n=20$, comparable at $n=50$ and slower from $n=100$ on. At $n=200$
on the wider tables, it takes 13 to 14\,s on TabPFN~3.5 and $V_n$ 25 to 34\,s.

\subsection{Further Experiments}
\label{sec:further}
Beyond the benchmark, we apply the look-ahead in two further settings (few labels with an unlabeled pool, labels
with few values), examine where the widths of the methods come from (tables with a known posterior, the drift of the
predictions) and evaluate functionals beyond the coefficients.

\paragraph{Few labels.}\label{sec:fewlabels}

The look-ahead matrix is defined at any two rows, labeled or not (\cref{sec:lookahead}), so the look-ahead also
gives a posterior for a population of which only a few rows are labeled. On 13 additional tables with 30, 100 or 300 labeled rows and a pool of
500 unlabeled ones, its intervals for the slopes on TabPFN~3.5 have 0.64 to 0.79 times the interval score \citep{gneiting2007strictly} of prediction-powered inference \citep{angelopoulos2023ppi} in
regression and 0.18 to 0.74 times for binary labels (below 1 is better). Its coverage is 0.93 to 0.96 in regression
and 0.87 to 0.91 with binary labels, against 0.86 to 0.93 and 0.74 to 0.94 for prediction-powered inference
(\cref{tab:fewlabels}). $V_n$, extended to the pool, is level in five of six cells but covers only
0.83 and 0.66 with 30 labels. EpICL's head is level in regression (App.~\ref{app:fewlabels}).

\paragraph{Labels with few values.}\label{sec:fewvalues}
In regression, labels often take only a few values, as ratings and counts do. We cut the labels of the
benchmark's real tables into five ordered levels and add four public tables whose labels are ordinal by nature. On
all of them, the look-ahead on Kumo-L is ahead of EpICL in the three versions we test, with interval scores 0.77 to
0.95 times theirs and a coverage of 0.91 to 0.93 of the coefficients against 0.82 to 0.87. With half of the labels set
to zero, a single atom, the look-ahead is level with EpICL as released (App.~\ref{app:head-atoms}, \cref{tab:atoms}).

\paragraph{Center and width.}\label{sec:controlled}
Tables with a known posterior separate what the read-out gets wrong from what the network gets wrong.
On linear regression tables from a conjugate prior ($d=3$ and 10, $n=20$ to 200, 100 tables
per cell), the look-ahead on the exact predictive reproduces the exact variance. On TabPFN~3.5 and Kumo-L, it is too
narrow at small $n$ (down to 0.26 and 0.35 of the exact variance at $n=20$) and reaches the exact coverage in 3 and 2 of
8 cells. The width, not the center, costs this coverage wherever the two can be told apart. Both look-backs reach the
exact coverage in all 8 cells on both networks, at 1.10 to 1.25 times the exact variance (medians), $U_n$ and $V_n$ in 6
to 8 cells at 1.6 to 2.9 times, and EpICL in at most one (\cref{tab:cw}).

\paragraph{Drift of the predictions.}\label{sec:coherence}\label{sec:disagree}
The look-ahead is unaffected by the drift of the network's predictions (Proposition~\ref{prop:split}), whereas
$U_n$ holds its square and a rollout accumulates it. On the conjugate tables with 10 covariates, the drift carries
most of $U_n$'s excess on TabPFN~3.5. Without it, $U_n$ has 0.52 to 1.35 times the exact variance, from 1.38 to 5.20
(App.~\ref{app:clt-exact}, \cref{tab:split}). With binary labels, the rollout's \Size\ on TabPFN~3.5 is 1.7 to 1.9 times the
look-ahead's on the same network (\cref{tab:main,tab:main-syn}). At the same horizon, the trace of its covariance of
the coefficients is 1.4 to 2.2 times the look-ahead's, and 1.1 times for a coherent control. The drift carries this
excess. With the drift that accumulates along the rollout taken out of its completed
tables, the ratio falls from 1.8 to 1.0 in the median over the 22 setups, and from 2.0 to 0.8 on the 14 where
clipping the corrected label fractions to $[0,1]$ changes little. In regression, a check of coherence along the
rollout (Proposition~\ref{prop:budget}) finds that the rollout of TabPFN~3.5 spends 1.4 times what its look-ahead
reads, where rules that are coherent by construction come out at 0.95 to 1.04 (App.~\ref{app:budget}).

\paragraph{Functionals beyond the coefficients.}
The draws of the regression function also give posteriors for other functionals of the completed table, such as
means, quantiles and ranks.
In regression, the scalar look-back reaches every pair of a setup and a functional of the first moments or the ranks on
both networks, and about half of those of the second moments (App.~\ref{sec:beyond}).

%% file: sections_v2/tab_main.tex
\begin{table}[t]
\caption{Real tables of the benchmark of \citet{ng2026tabmgp}, means over the setups of a group (geometric for \Size\ and \ES). \emph{ref?}: setups whose \Rate\ reaches ref.\ (\cref{sec:setup}). Lower \Size\ and \ES\ are better among methods that reach ref.}
\label{tab:main}
\centering
\footnotesize
\setlength{\tabcolsep}{1pt}
\edef\rT{\noexpand\rule{0pt}{\the\dimexpr\ht\strutbox+\belowrulesep\relax}}%
\edef\rB{\noexpand\rule[-\the\dimexpr\dp\strutbox+\aboverulesep\relax]{0pt}{\the\dimexpr\dp\strutbox+\aboverulesep\relax}}%
\setlength{\aboverulesep}{0pt}\setlength{\belowrulesep}{0pt}%
\begin{tabular*}{\columnwidth}{@{\extracolsep{\fill}}l@{}c|cccc@{}c|cccc@{}}
\toprule
\multicolumn{1}{@{}l@{}}{\rT\textbf{Real tables}} & \multicolumn{1}{@{}c@{}}{} & \multicolumn{4}{c}{Binary} & \multicolumn{1}{@{}c@{}}{} & \multicolumn{4}{c}{Regression} \\
\rB & \multicolumn{1}{@{}c@{}}{} & \multicolumn{4}{c}{8 setups, ref.\ 0.89} & \multicolumn{1}{@{}c@{}}{} & \multicolumn{4}{c}{9 setups, ref.\ 0.91} \\
\cmidrule(lr){3-6}\cmidrule(lr){8-11}
\rT\rB & \multicolumn{1}{@{}c@{}}{} & \Rate & \textcolor{.!55}{\emph{ref?}} & \Size & \ES & \multicolumn{1}{@{}c@{}}{} & \Rate & \textcolor{.!55}{\emph{ref?}} & \Size & \ES \\
\midrule
\rT Look-ahead (3.5) &  & 0.92 & \textcolor{.!55}{6/8} & 0.18 & 0.53 &  & 0.89 & \textcolor{.!55}{5/9} & 0.73 & 0.91 \\
\quad + look-back &  & 0.98 & \textcolor{.!55}{8/8} & 0.21 & 0.51 &  & 0.97 & \textcolor{.!55}{9/9} & 1.10 & 0.92 \\
Look-ahead (Kumo-L) &  & 0.92 & \textcolor{.!55}{6/8} & 0.20 & 0.57 &  & 0.89 & \textcolor{.!55}{8/9} & 0.75 & 0.93 \\
\rB \quad + look-back &  & 0.97 & \textcolor{.!55}{8/8} & 0.23 & 0.53 &  & 0.97 & \textcolor{.!55}{9/9} & 1.15 & 0.93 \\ \midrule
\rT \rB Rollout (3.5) &  & 0.97 & \textcolor{.!55}{7/8} & 0.30 & 0.71 &  & 0.88 & \textcolor{.!55}{7/9} & 0.68 & 0.89 \\ \midrule
\rT Buffer &  & 0.97 & \textcolor{.!55}{7/8} & 0.27 & 0.60 &  & 0.92 & \textcolor{.!55}{8/9} & 0.74 & 0.89 \\
\rB FlowMGP &  & 0.98 & \textcolor{.!55}{8/8} & 0.28 & 0.63 &  & 0.92 & \textcolor{.!55}{7/9} & 0.71 & 0.86 \\ \midrule
\rT EpICL &  & -- & -- & -- & -- &  & 0.91 & \textcolor{.!55}{9/9} & 0.74 & 0.93 \\
$U_n$ (3.5) &  & 0.93 & \textcolor{.!55}{6/8} & 0.25 & 0.55 &  & 0.99 & \textcolor{.!55}{9/9} & 2.30 & 1.01 \\
$V_n$ (3.5) &  & 0.93 & \textcolor{.!55}{7/8} & 0.20 & 0.53 &  & 1.00 & \textcolor{.!55}{9/9} & 2.32 & 0.99 \\
$U_n$ (Kumo-L) &  & 0.92 & \textcolor{.!55}{6/8} & 0.27 & 0.61 &  & 0.95 & \textcolor{.!55}{9/9} & 1.39 & 0.97 \\
\rB $V_n$ (Kumo-L) &  & 0.94 & \textcolor{.!55}{6/8} & 0.24 & 0.53 &  & 0.99 & \textcolor{.!55}{9/9} & 1.67 & 0.96 \\ \midrule
\rT NUTS &  & 0.93 & \textcolor{.!55}{6/8} & 0.41 & 0.99 &  & 0.98 & \textcolor{.!55}{9/9} & 2.11 & 1.08 \\
NIG &  & -- & -- & -- & -- &  & 0.88 & \textcolor{.!55}{6/9} & 0.83 & 0.99 \\
\rB Bootstrap &  & 0.98 & \textcolor{.!55}{8/8} & 0.48 & 1 &  & 0.81 & \textcolor{.!55}{4/9} & 0.70 & 1 \\
\bottomrule
\end{tabular*}
\end{table}

\begin{table}[t]
\caption{As \cref{tab:main}, for the synthetic setups of the benchmark.}
\label{tab:main-syn}
\centering
\footnotesize
\setlength{\tabcolsep}{1pt}
\edef\rT{\noexpand\rule{0pt}{\the\dimexpr\ht\strutbox+\belowrulesep\relax}}%
\edef\rB{\noexpand\rule[-\the\dimexpr\dp\strutbox+\aboverulesep\relax]{0pt}{\the\dimexpr\dp\strutbox+\aboverulesep\relax}}%
\setlength{\aboverulesep}{0pt}\setlength{\belowrulesep}{0pt}%
\begin{tabular*}{\columnwidth}{@{\extracolsep{\fill}}l@{}c|cccc@{}c|cccc@{}}
\toprule
\multicolumn{1}{@{}l@{}}{\rT\textbf{Synthetic setups}} & \multicolumn{1}{@{}c@{}}{} & \multicolumn{4}{c}{Binary} & \multicolumn{1}{@{}c@{}}{} & \multicolumn{4}{c}{Regression} \\
\rB & \multicolumn{1}{@{}c@{}}{} & \multicolumn{4}{c}{4 setups, ref.\ 0.88} & \multicolumn{1}{@{}c@{}}{} & \multicolumn{4}{c}{7 setups, ref.\ 0.86} \\
\cmidrule(lr){3-6}\cmidrule(lr){8-11}
\rT\rB & \multicolumn{1}{@{}c@{}}{} & \Rate & \textcolor{.!55}{\emph{ref?}} & \Size & \ES & \multicolumn{1}{@{}c@{}}{} & \Rate & \textcolor{.!55}{\emph{ref?}} & \Size & \ES \\
\midrule
\rT Look-ahead (3.5) &  & 0.90 & \textcolor{.!55}{3/4} & 0.35 & 0.51 &  & 0.86 & \textcolor{.!55}{6/7} & 0.79 & 0.94 \\
\quad + look-back &  & 0.90 & \textcolor{.!55}{3/4} & 0.35 & 0.51 &  & 0.99 & \textcolor{.!55}{7/7} & 2.67 & 1.04 \\
Look-ahead (Kumo-L) &  & 0.87 & \textcolor{.!55}{3/4} & 0.31 & 0.50 &  & 0.79 & \textcolor{.!55}{4/7} & 0.62 & 0.93 \\
\rB \quad + look-back &  & 0.90 & \textcolor{.!55}{3/4} & 0.34 & 0.50 &  & 1.00 & \textcolor{.!55}{7/7} & 2.62 & 1.02 \\ \midrule
\rT \rB Rollout (3.5) &  & 0.95 & \textcolor{.!55}{4/4} & 0.66 & 0.78 &  & 0.95 & \textcolor{.!55}{7/7} & 0.90 & 0.90 \\ \midrule
\rT Buffer &  & 0.93 & \textcolor{.!55}{4/4} & 0.34 & 0.47 &  & 0.97 & \textcolor{.!55}{7/7} & 1.09 & 0.87 \\
\rB FlowMGP &  & 0.88 & \textcolor{.!55}{3/4} & 0.31 & 0.46 &  & 0.95 & \textcolor{.!55}{7/7} & 1.10 & 1.00 \\ \midrule
\rT EpICL &  & -- & -- & -- & -- &  & 0.96 & \textcolor{.!55}{7/7} & 1.29 & 0.89 \\
$U_n$ (3.5) &  & 1.00 & \textcolor{.!55}{4/4} & 1.22 & 0.62 &  & 0.99 & \textcolor{.!55}{7/7} & 2.72 & 1.04 \\
$V_n$ (3.5) &  & 0.84 & \textcolor{.!55}{3/4} & 0.46 & 0.61 &  & 1.00 & \textcolor{.!55}{7/7} & 4.00 & 1.11 \\
$U_n$ (Kumo-L) &  & 1.00 & \textcolor{.!55}{4/4} & 1.41 & 0.60 &  & 0.93 & \textcolor{.!55}{7/7} & 1.11 & 0.94 \\
\rB $V_n$ (Kumo-L) &  & 0.91 & \textcolor{.!55}{4/4} & 0.39 & 0.48 &  & 1.00 & \textcolor{.!55}{7/7} & 3.24 & 1.06 \\ \midrule
\rT NUTS &  & 0.71 & \textcolor{.!55}{0/4} & 0.72 & 0.99 &  & 1.00 & \textcolor{.!55}{7/7} & 7.33 & 1.40 \\
NIG &  & -- & -- & -- & -- &  & 0.93 & \textcolor{.!55}{7/7} & 1.22 & 0.99 \\
\rB Bootstrap &  & 0.85 & \textcolor{.!55}{3/4} & 0.81 & 1 &  & 0.60 & \textcolor{.!55}{0/7} & 0.42 & 1 \\
\bottomrule
\end{tabular*}
\end{table}

%% file: sections_v2/08_conclusion.tex
\section{Conclusion and Limitations}
\label{sec:conclusion}

\paragraph{Conclusion.}
We obtain martingale posteriors from a tabular foundation model without predictive resampling and without
additional training. The one-step look-ahead reads the posterior covariance of the regression function off the TFM's
reaction to one appended row. It is fast, exact for a coherent predictive, and robust to the drift that the
predictions of TFMs show. With the look-back, our method is best with binary labels on the real tables of the
benchmark and close to costly or trained methods in regression, and on additional real regression tables it reaches
the reference coverage more often than the trained methods. Much of a TFM's uncertainty about the regression function
is thus already in the network.

\paragraph{Limitations.}
The look-ahead describes the regression function by two Gaussian moments around the TFM's prediction. It
therefore corrects no center that is off, and the label noise gets no posterior, so sets for its functionals are too
narrow. The look-back repairs the width, but also widens the sets of a coherent rule. Like predictive resampling,
both need a network that does not copy repeated rows. All results are for tables of at most 300 labeled rows and 30
covariates.

%% file: sections_v2/appendix.tex
\renewcommand{\topfraction}{0.95}
\renewcommand{\bottomfraction}{0.9}
\renewcommand{\textfraction}{0.05}
\renewcommand{\floatpagefraction}{0.75}
\setcounter{topnumber}{4}
\setcounter{totalnumber}{6}

\input{sections_v2/app_proofs}
\input{sections_v2/app_la_details}
\input{sections_v2/app_benchmarks}

\input{sections_v2/app_further}
\input{sections_v2/app_head}
\input{sections_v2/app_clt}
\input{sections_v2/app_other_tfms}

\input{sections_v2/app_flowmgp}

%% file: sections_v2/app_proofs.tex
\section{Proofs and Additional Results}
\label{app:proof}

\subsection{Covariance Identity}
\label{app:proof-identity}

\begin{proof}[Proof of Proposition~\ref{prop:identity}]
Given $D$, let $F\sim\Pi(\cdot\mid D)$, and let $Y_i^\ast\sim F(\cdot\mid x_i)$ and $Y'\sim F(\cdot\mid x_j)$ be two
fresh labels that are independent given $F$ (for $i=j$, two independent labels at the same row). Marginally,
$Y_i^\ast\sim P(\cdot\mid x_i,D)$, as in the proposition. We compute $\E[(Y_i^\ast-m_i)(Y'-m_j)\mid D]$ in two ways. First,
conditioning on $F$ and using the independence of the two labels given $F$,
\[ \E\bigl[(Y_i^\ast-m_i)(Y'-m_j)\,\big|\,D\bigr]=\E\bigl[(\mu_i-m_i)(\mu_j-m_j)\,\big|\,D\bigr]=\Cov(\mu_i,\mu_j\mid D), \]
since $m_i=\E[\mu_i\mid D]$. Second, conditioning on $Y_i^\ast$,
\[ \E\bigl[(Y_i^\ast-m_i)(Y'-m_j)\,\big|\,D\bigr]=\E\bigl[(Y_i^\ast-m_i)\,\bigl(\E[Y'\mid D,Y_i^\ast]-m_j\bigr)\,\big|\,D\bigr]. \]
By coherence, the law of $Y'$ given $D$ and $Y_i^\ast$ is the predictive at $x_j$ after the row $(x_i,Y_i^\ast)$ is appended,
so $\E[Y'\mid D,Y_i^\ast]=m_j^{+}(Y_i^\ast)$, and the right-hand side is $C_{ij}$. Nothing in this argument uses that $x_i$
and $x_j$ are observed rows, which gives the second sentence of the proposition.
\end{proof}

\emph{Remarks.}
\begin{enumerate}
\renewcommand{\labelenumi}{(\roman{enumi})}
\item For a coherent rule, the tower rule gives $\E[m_j^{+}(Y_i^\ast)\mid D]=m_j$, so its drift $d_{ij}$
(\cref{sec:la-rollout}) is zero and its means are a martingale.
\item For a coherent rule and $i=j$, the identity gives $C_{ii}=\Var(\mu_i\mid D)$. With the predictive variance $v_i=\Var(Y_i^\ast\mid D)$,
the law of total variance gives $v_i-C_{ii}=\E[\Var_F(Y\mid x_i)\mid D]\ge0$, the expected label noise at $x_i$. The
label law for the functionals uses this split (App.~\ref{app:la-matrix}).
\item In Bayesian linear regression with known noise variance, the identity can be checked by hand. By Gaussian
conditioning, a label $y^\ast$ at $x_i$ moves the mean at $x_j$ by $\Cov(\mu_i,\mu_j\mid D)\,(y^\ast-m_i)/v_i$, which
is linear in $y^\ast$, and its expected product with $Y_i^\ast-m_i$ is $\Cov(\mu_i,\mu_j\mid D)$. Any
quadrature with the right first two moments is then exact. The same holds for the normal-inverse-gamma prior with
unknown noise, where the predictive is a Student-$t$ law and the mean update is the same linear function of $y^\ast$.
\item For a network that is not coherent, the look-ahead still returns the martingale posterior of a coherent rule,
provided that $C_{ii}\le v_i$ at every row. Let $m$ and $v$ be the network's predictive means and variances and $C$ the
matrix of \cref{alg:lookahead}. The Gaussian model with prior $\mu\sim\mathcal N(m,C)$ and labels
$Y_i=\mu_i+\varepsilon_i$, with independent $\varepsilon_i\sim\mathcal N(0,v_i-C_{ii})$, is coherent. Its predictive at
$x_i$ has mean $m_i$ and variance $v_i$, and a label $y$ at $x_i$ moves its mean at $x_j$ by $C_{ji}(y-m_i)/v_i$, so the
identity returns the same matrix $C$. Hence $\mathcal N(m,C)$ is this model's exact posterior of $\mu$, and the
look-ahead's posterior of $\theta$ is its martingale posterior. The model's reaction is linear in the label,
whereas the network's need not be. For a coherent network, the model's posterior and the network's coincide in the
first two moments of $\mu$.
\item What the look-ahead needs. Let $\Pi(dF\mid D)$ be a posterior over conditional laws with finite second moments.
The rule that has its predictive and updates it by Bayes' rule is coherent at $D$. Let $v_i^{\Pi}$ be the variance of
this rule's predictive at $x_i$ and $b_{ij}^{\Pi}$ its gain (\cref{sec:la-rollout}), the gain of Bayes' rule.
Propositions~\ref{prop:identity} and~\ref{prop:split}, applied to this rule, give
$\Cov(\mu_i,\mu_j\mid D)=v_i^{\Pi}\,b_{ij}^{\Pi}$. Any rule has $C_{ij}=v_i\,b_{ij}$
(Proposition~\ref{prop:split}), so
\[ C_{ij}=\frac{v_i}{v_i^{\Pi}}\cdot\frac{b_{ij}}{b_{ij}^{\Pi}}\;\Cov(\mu_i,\mu_j\mid D) \]
wherever the covariance is not zero: the errors in the predictive variance and in the gain multiply, and no other
error of the rule enters (App.~\ref{app:clt-exact} measures both factors on the conjugate tables). A rule with the
predictive variance and the gain of $\Pi$ at $D$ thus returns the posterior covariance. A coherent rule meets this
condition, and it also has no drift, Bayes' remainder and Bayes' updated predictive, none of which the look-ahead
asks for.
\item Priors over joint laws. The posterior predictive of a prior on $F$ alone is coherent at every $D$: $\Pi(dF\mid
D)$ is the posterior, and an appended row updates it by Bayes' rule with its label. The priors of TFMs generate
covariates and labels together (\cref{sec:background}), so the covariates of a row can carry information on $F$ as
well. If they carry none, the posterior predictive is coherent as before. Otherwise, an appended row also moves the
means through its covariates alone. This move does not depend on the row's label, so it counts as drift
(\cref{sec:la-rollout}) and does not enter $C$ (Proposition~\ref{prop:split}).
\end{enumerate}
\par

\subsection{Three Parts of the Reaction}
\label{app:proof-split}\label{app:proof-propagation}

\begin{proof}[Proof of Proposition~\ref{prop:split}]
All moments are conditional on $D$. The label $Y_i^\ast$ is drawn from the rule's own predictive at $x_i$, so it has
mean $m_i$ and variance $v_i$, and $\E[(Y_i^\ast-m_i)\,c]=0$ for every constant $c$. With $c=m_j$,
\[ C_{ij}=\E\bigl[(Y_i^\ast-m_i)\,m_j^{+}(Y_i^\ast)\bigr]=\Cov\bigl(Y_i^\ast,m_j^{+}(Y_i^\ast)\bigr)=v_i\,b_{ij}, \]
and a shift of $m_j^{+}$ that does not depend on the appended label, such as the drift, is such a constant as well and
leaves $C_{ij}$ unchanged. By the definitions of $d_{ij}$ and $b_{ij}$,
\begin{gather*}
\E[e_{ij}(Y_i^\ast)]=0,\\
\E[(Y_i^\ast-m_i)\,e_{ij}(Y_i^\ast)]=\Cov(Y_i^\ast,m_j^{+}(Y_i^\ast))-b_{ij}\,v_i=0 ,
\end{gather*}
so the remainder does not enter $C_{ij}$ either.
Let $\Delta_i=m^{+}(Y_i^\ast)-m$ be the vector of the moves at the observed rows after a label $Y_i^\ast$ at $x_i$, and
$d_i$, $b_i$ and $e_i=e_i(Y_i^\ast)$ the vectors of its three parts. By the two lines above, the parts $d_i$,
$b_i\,(Y_i^\ast-m_i)$ and $e_i$ are uncorrelated, and the first is constant. In the second moment of the move, the mixed
terms therefore vanish,
\[ \E\bigl[\Delta_i\Delta_i^\top\bigr]=d_id_i^\top+v_i\,b_ib_i^\top+\E\bigl[e_ie_i^\top\bigr], \]
and the first display of the proposition is the diagonal of this identity. A function of a label with two values is
affine in it, so the remainder vanishes there.
\end{proof}

\emph{Remarks.}
\begin{enumerate}
\renewcommand{\labelenumi}{(\roman{enumi})}
\item Summed over the rows, the matrix identity of the proof splits the estimator
$U_n=\sum_{i\le n}\E[\Delta_i\Delta_i^\top\mid D]$ of App.~\ref{app:clt-impl},
\[ U_n=\sum_{i\le n}d_id_i^\top+C^\top V^{-1}C+R,\qquad R:=\sum_{i\le n}\E\bigl[e_ie_i^\top\,\big|\,D\bigr], \]
with $V=\mathrm{diag}(v_1,\dots,v_n)$, since $b_i$ is row $i$ of $V^{-1}C$. The three terms are positive
semi-definite. \cref{tab:split} reports their shares.
\item With the three-point rule, the expectations are weighted sums over the three label values. The proposition
holds for these sums, with $m_i$ and $v_i$ the weighted mean and variance of the label values, and $e_i$ is then the
curvature of the move over the three values. The implementation centers at the predictive mean
(App.~\ref{app:la-matrix}).
\item Along a rollout, fix the rows that the urn draws. Step $k$ draws a label $Y_k$ at one of them from the
predictive given the table $D_{k-1}$ before the step, and the means move by $\Delta^{(k)}$, with the three parts of
the proposition at $D_{k-1}$. Hence
\[ m_K-m_0=\sum_{k\le K}d^{(k)}+M_K,\qquad M_K=\sum_{k\le K}\bigl(\Delta^{(k)}-d^{(k)}\bigr). \]
The terms of $M_K$ have mean zero given the steps before them, so they are uncorrelated, and
$\E[M_KM_K^\top]=\sum_{k\le K}\E\bigl[v^{(k)}\,b^{(k)}b^{(k)\top}+R^{(k)}\bigr]$, with $v^{(k)}$, $b^{(k)}$ and
$R^{(k)}$ the predictive variance, the gain and the second moment of the remainder at step $k$. The drifts thus add up
along the path, and the two other parts add their squares. For a rule that is coherent along the rollout, $d^{(k)}=0$
and $\E[M_KM_K^\top]=C_0-\E[C_K]$ (Proposition~\ref{prop:budget}).
\end{enumerate}

\par

\subsection{Coherence Budget}
\label{app:proof-budget}

\begin{proposition}[Coherence budget]
\label{prop:budget}
For a predictive rule that is coherent along the rollout and $K\ge1$, let $m_K$ and $C_K$ be the means and the look-ahead matrix at the observed
rows after $K$ rows have been imputed from the rule itself. Then
$C_0=\E[C_K]+\E\bigl[(m_K-m_0)(m_K-m_0)^\top\bigr]$.
\end{proposition}

A coherent rollout thus spends exactly the covariance $C_0$ that the look-ahead reads off: how far the means have moved
after $K$ rows and what remains uncertain add up to $C_0$. The budget ratio
$\rho(K):=\bigl(\operatorname{tr}(\E[C_K])+\E\lVert m_K-m_0\rVert^2\bigr)/\operatorname{tr}(C_0)$ equals 1 for
a rule that is coherent along the rollout
and is above 1 when a rollout of the network spends more than the look-ahead reads off, measured on the means
at the observed rows.
It needs rollout prefixes, not completed rollouts. For the coefficients, $\rho_\theta$ maps $C_K$ and $m_K$ through
the fit (App.~\ref{app:budget}).

\begin{proof}[Proof of Proposition~\ref{prop:budget}]
Let the rule be coherent along the rollout (\cref{sec:la-rollout}), with one
model in the sense of \cref{def:coherent}. Applied at the context $D\cup Z_{n+1:n+K}$,
Proposition~\ref{prop:identity} gives $C_K=\Cov(\mu\mid D,Z_{n+1:n+K})$ under this model, and
$m_K=\E[\mu\mid D,Z_{n+1:n+K}]$ with $\E[m_K\mid D]=m_0$. The law of total covariance,
$\Cov(\mu\mid D)=\E[C_K\mid D]+\Cov(m_K\mid D)$, is the claim. The one model matters: with a model of its own at
each table, $C_K$ is the covariance under that table's model, and the sum can differ from $C_0$.
\end{proof}
\par

App.~\ref{app:budget} describes the estimator of the two budget ratios and reports them on TabPFN~3.5 and Kumo-L.
\par

\subsection{Look-Back on an Overconfident Rule}
\label{app:proof-lookback}

\begin{proposition}[Look-back on an overconfident rule]\label{prop:lookback}
Let the predictive rule be that of the Bayesian linear model $Y=\tilde x^\top\theta+\varepsilon$ in the covariates of
the working model, with prior $\theta\sim\mathcal N(0,\Lambda^{-1})$ and assumed noise variance $s^2$. Assume that
$\tilde X$ has full column rank and that, given the covariates, the observed labels are uncorrelated and have the
variance $\sigma^2$. Denote by $\Sigma=(\tilde X^\top\tilde X/s^2+\Lambda)^{-1}$ the rule's posterior covariance of
$\theta$, by $A=JCJ^\top$ the covariance that the look-ahead claims for the coefficients, and by $V$ the sampling
covariance of the center given the covariates. Then the following hold.
\begin{enumerate}
\renewcommand{\labelenumi}{(\roman{enumi})}
\item The look-ahead claims $A=\Sigma$, whatever $\sigma^2$ is.
\item The center has the sampling covariance $V=(\sigma^2/s^2)\,(\Sigma-\Sigma\Lambda\Sigma)$.
\item If the rule is well specified, $s^2=\sigma^2$, the look-back with $V$ in place of $V_{\mathrm{jack}}$ leaves
$A$ unchanged.
\item If the rule understates the label noise, $s^2<\sigma^2$, and
$(\sigma^2/s^2-1)\,\tilde X^\top\tilde X/s^2\succeq\Lambda$, the look-back with $V$ in place of $V_{\mathrm{jack}}$
replaces $A$ by $V$.
\end{enumerate}
\end{proposition}

A rule that understates the label noise by the factor $\sigma^2/s^2$ is thus widened by this factor, up to the prior's
share, and with a flat prior the corrected claim $\sigma^2(\tilde X^\top\tilde X)^{-1}$ is the posterior covariance of
the well-specified model. The proposition uses the exact $V$. App.~\ref{app:lb-check} checks its jackknife estimate on
the same rule.

\begin{proof}[Proof of Proposition~\ref{prop:lookback}]
The look-back replaces the claim $A$ by $A+(V-A)_+$, with $(\cdot)_+$ the positive semi-definite part
(\cref{sec:la-lookback}). We compute $A$, then $V$, and then the difference $V-A$.

\emph{Part (i), the claim $A$.} The rule is the predictive of a Bayesian model, so it is coherent. Its posterior is
$\theta\mid D\sim\mathcal N(\hat\theta,\Sigma)$ with $\hat\theta=\Sigma\tilde X^\top y/s^2$. The regression function at
the observed rows is $\mu=\tilde X\theta$, so $\Cov(\mu\mid D)=\tilde X\Sigma\tilde X^\top$. By
Proposition~\ref{prop:identity}, this is the look-ahead's matrix $C$. Least squares has $J=\tilde X^{+}$, and
$J\tilde X=I$ since $\tilde X$ has full column rank. Hence $A=JCJ^\top=\Sigma$. The noise variance $\sigma^2$ of the
labels does not appear in this step.

\emph{Part (ii), the sampling covariance $V$.} The rule predicts $\tilde X\hat\theta$ at the observed rows. The center
is the least-squares fit to these predictions, which is $J\tilde X\hat\theta=\hat\theta$. It is linear in the labels
$y$. With $\Cov(y\mid\tilde X)=\sigma^2I$,
\[ V=\frac{\sigma^2}{s^4}\,\Sigma\tilde X^\top\tilde X\Sigma . \]
The definition of $\Sigma$ gives $\tilde X^\top\tilde X/s^2=\Sigma^{-1}-\Lambda$. Inserting this,
\[ V=\frac{\sigma^2}{s^2}\,\Sigma\,(\Sigma^{-1}-\Lambda)\,\Sigma=\frac{\sigma^2}{s^2}\,(\Sigma-\Sigma\Lambda\Sigma). \]

\emph{Parts (iii) and (iv), the correction.} Write $\kappa=\sigma^2/s^2$. By (i) and (ii),
\[ V-A=\kappa\,(\Sigma-\Sigma\Lambda\Sigma)-\Sigma=\Sigma\,\bigl((\kappa-1)\,\Sigma^{-1}-\kappa\Lambda\bigr)\,\Sigma
=\Sigma\,\bigl((\kappa-1)\,\tilde X^\top\tilde X/s^2-\Lambda\bigr)\,\Sigma , \]
where the last step inserts $\Sigma^{-1}=\tilde X^\top\tilde X/s^2+\Lambda$. For $\kappa=1$, the difference is
$-\Sigma\Lambda\Sigma$, which is negative semi-definite. Its positive part is zero, and $A$ stays as it is. For
$\kappa>1$ and $(\kappa-1)\,\tilde X^\top\tilde X/s^2\succeq\Lambda$, the matrix in the middle is positive
semi-definite, and so is $V-A$. Its positive part is then $V-A$ itself, and the look-back returns $A+(V-A)=V$.
\end{proof}
\par

%% file: sections_v2/app_la_details.tex
\section{Details of the Look-Ahead and the Look-Back}
\label{app:la-details}

\subsection{Network Calls}
\label{app:la-calls}
One call on $D$ with the $n$ observed rows as queries returns, for every row, the predictive mean $m_i$ and the
predictive variance $v_i$. In regression, it also returns the $S=3$ label values, the predictive quantiles at the levels
0.5, 0.9584 and 0.0416.
These are the levels $\Phi(0)$ and $\Phi(\pm\sqrt3)$ of the standard normal distribution function $\Phi$. With
weights $2/3$, $1/6$ and $1/6$, they form the three-point Gauss--Hermite rule, which computes the expectation over
$Y_i^\ast$ in Proposition~\ref{prop:identity} exactly when the predictive is Gaussian and the update linear in the label,
as in Bayesian linear regression with known noise (App.~\ref{app:proof-identity}), and approximates it otherwise. Here, $v_i$ is the variance of the 400 quantiles at the levels $(k+1/2)/400$, $k=0,\dots,399$.
For binary labels, the call returns $p_i$, and $v_i=p_i(1-p_i)$. The $nS$ further calls, each
on $D$ plus one row with the $n$ observed rows as queries, run in batches. In total, these are $1+3n$ forward passes in
regression, $1+2n$ for binary labels and $1+nL$ for $L$ classes, each over at most $n+1$ context rows. The matrix is
built from differences of predictions, so all calls run in single precision with one ensemble member
(App.~\ref{app:repro}).

\subsection{The Matrix, Its Diagnostics and the Read-Out}
\label{app:la-matrix}
The raw matrix is $C_{ij}=\sum_s\omega_s\,(y^\ast_{i,s}-m_i)\,(m^{+}_{j}(y^\ast_{i,s})-m_j)$ in regression and
$C_{ij}=v_i\,(m_j^{+}(1)-m_j^{+}(0))$ for binary labels. We use $(C+C^\top)/2$ with its negative eigenvalues set to zero.

\paragraph{Diagnostics.} Four numbers describe how far a network's update is from a coherent one
(\cref{tab:la-diag}). The asymmetry is $\lVert C-C^\top\rVert_F/\lVert C+C^\top\rVert_F$, and the negative part is the sum
of the negative eigenvalues of the symmetrized matrix relative to the sum of the positive ones. A coherent predictive
gives zero for both. The share of the predictive variance that the look-ahead assigns to the regression function is the
mean of $C_{ii}/v_i$ over the rows. Finally, a coherent predictive makes the means a martingale, so that
$m^{+}_{j}(y^\ast_{i,s})$ averaged over the label values with their weights equals $m_j$. The martingale defect
\[ \Bigl(\sum_{ij}d_{ij}^2\Big/\sum_{ij}\sum_s\omega_s\bigl(m^{+}_{j}(y^\ast_{i,s})-m_j\bigr)^2\Bigr)^{1/2},\qquad
d_{ij}=\sum_s\omega_s\,m^{+}_{j}(y^\ast_{i,s})-m_j, \]
is 0 for a martingale and 1 if the means move the same way whatever the label (for binary labels, the label values are 0
and 1 with weights $1-p_i$ and $p_i$). On TabPFN~3.5, most of the movement of the means after one appended row does not depend on
its label (defect 0.68 to 0.97), on Kumo-L less (0.25 to 0.88). By Proposition~\ref{prop:split}, this
part does not enter $C$, whereas a rollout accumulates it. The negative part is small throughout, so the projection to a positive
semi-definite matrix changes little, and the asymmetry is the larger of the two corrections.

\begin{table}[htbp]
\centering\small
\caption{Diagnostics of the look-ahead's raw matrix on the 28 setups of the main benchmark. A cell is the range over the
setups of the median over the 100 repetitions. A coherent predictive gives 0 for the asymmetry, the negative part and the
defect.}
\label{tab:la-diag}
\begin{tabular}{@{}llcccc@{}}
\toprule
Network & Labels & Asymmetry & Negative part & Share & Defect \\
\midrule
TabPFN~3.5 & regression & 0.18--0.42 & 0.00--0.04 & 0.15--0.80 & 0.73--0.96 \\
 & binary & 0.03--0.38 & 0.00--0.08 & 0.06--0.47 & 0.68--0.97 \\
Kumo-L & regression & 0.12--0.34 & 0.00--0.01 & 0.22--0.49 & 0.25--0.73 \\
 & binary & 0.07--0.21 & 0.00 & 0.05--0.43 & 0.30--0.88 \\
TabPFN~v2 & regression & 0.12--0.30 & 0.00--0.20 & 0.06--0.37 & 0.55--0.90 \\
 & binary & 0.06--0.26 & 0.00--0.08 & 0.03--0.26 & 0.65--0.91 \\
\bottomrule
\end{tabular}
\end{table}
\paragraph{Quadrature nodes.}
In regression, the drift drops out of the quadrature's $C$ (Proposition~\ref{prop:drift}) only if the nodes' weighted
mean equals $m_i$. On the benchmark's regression setups, the two differ by 0.01 to 0.09 predictive standard deviations (median per
setup, on TabPFN~3.5 and Kumo-L). Centering the nodes on their weighted mean changes $C$ by 3.0 and 4.9\,\% on TabPFN~3.5 and by
1.8 and 2.4\,\% on Kumo-L, the \Rate by at most 0.011 and the energy score by at most 0.2\,\% (medians over the synthetic and
over the real setups). Nodes at $m_i$ and $m_i\pm\sqrt{3v_i}$ change $C$ by 27 to 58\,\%, yet the \Rate by at most 0.006 and
the \Size by at most 4\,\% (50 repetitions per setup, the same urns and random numbers).

\paragraph{Read-out.} In the limit, the draws are those of \cref{alg:lookahead}. For draw $b$, we draw
$\mu^{(b)}=m+\xi^{(b)}$ with $\xi^{(b)}\sim\mathcal N(0,C)$, for binary labels clipped to $[0,1]$, and weights $w^{(b)}$
over the observed rows from the flat Dirichlet distribution. $\theta^{(b)}$ is the weighted least-squares fit to
$\mu^{(b)}$ or the weighted logistic fit to $\mu^{(b)}$ as fractional labels. The benchmark tables use this read-out.
The functionals of App.~\ref{sec:beyond} need labels on the completed table. In regression, a copy of $x_i$ gets the label $\mu_i^{(b)}+s_i\varepsilon$ with
$\varepsilon\sim\mathcal N(0,1)$ and $s_i^2=\max(v_i-C_{ii},\,0.05\,v_i)$, the expected label noise of remark (ii) in
App.~\ref{app:proof-identity} with a lower bound. For binary labels, a copy of $x_i$ gets a Bernoulli label with
probability $\mu_i^{(b)}$. The lower
bound is never active on Kumo-L and TabPFN~v2 (medians per setup). On TabPFN~3.5, it is active at 10 to 15\,\% of the rows
on the seven synthetic regression setups and at 6 and 10\,\% on \setupname{kin8nm} and \setupname{grid}.

\subsection{Look-Back: Constants and the Shrunk Center}
\label{app:lb-details}
The subsets of \cref{sec:la-lookback} are drawn uniformly without replacement and leave out $h=\lfloor n/4\rfloor$ rows
each. Each subset is one call with $n-h$ context rows and the $n$ observed rows as queries, and $\hat\theta_r$ is the
unweighted fit of the working model to its predictions. In regression, we use the matrix form with $R=128$ subsets. For
class labels, we use the scalar form with $R=32$ subsets, where $J=(\tilde X^\top\Omega\tilde X)^{-1}\tilde X^\top$ with
$\Omega=\mathrm{diag}(\hat p_i(1-\hat p_i))$ and $\hat p$ being the fitted probabilities of the logistic fit $\hat\theta$ to
$m$. These are the two forms of the rows ``+ look-back'' in all tables, and \cref{tab:cw} gives both forms in regression.

The shrunk center for class labels compares $\hat\theta$ with Firth's fit $\hat\theta_{\mathrm F}$ to the observed
labels. Let $\Delta=\hat\theta-\hat\theta_{\mathrm F}$. Further, let $V_\Delta$ be its delete-one jackknife covariance ($n$ further
calls, each on the table without one row, with Firth's fit recomputed on the same rows) and
$\tau=\Delta^\top V_\Delta^{-1}\Delta$. For $p$ coefficients, the weight on Firth's fit is
\[ \lambda=\max\bigl(0,\;1-(p-2)/\tau\bigr), \]
so the network's center is kept as long as the two fits differ by no more than their noise ($\tau\le p-2$). A draw
$\theta$ of the corrected look-ahead, with mean $\bar\theta$ and covariance $\Sigma$ over the draws, is replaced by
\[ \bar\theta-\lambda\Delta+\bigl((1-\lambda)\,\Sigma^{1/2}+\lambda\,\Sigma_{\mathrm F}^{1/2}\bigr)\,\Sigma^{-1/2}\,(\theta-\bar\theta), \]
where $\Sigma_{\mathrm F}$ is the inverse Fisher information at Firth's fit and the square roots are symmetric.
$\lambda=0$ returns the corrected look-ahead and $\lambda=1$ the Wald posterior of Firth's fit. With class labels, the
look-back thus takes $32+n$ further calls, and in regression 128.

\subsection{The Look-Back on a Rule with a Known Answer}
\label{app:lb-check}
Proposition~\ref{prop:lookback} uses the exact sampling covariance $V$. Here we run its rule through the code used for
the TFMs, with the jackknife in place of $V$. The rule has $\Lambda=I$, $\sigma^2=1$ and $s^2=1/\kappa$, so it understates
the label noise by the factor $\kappa$. Coefficients are drawn from the prior, the covariates are standard normal, and
the cells are $n=20$, 50, 100 or 200 rows with 3 or 10 covariates. The look-ahead reproduces the rule's posterior
covariance to numerical precision in every cell.

\paragraph{Scalar form} (32 subsets, 400 tables per cell). The factor $Q$ follows the overconfidence. With 3 covariates
and $n=50$, its median is 0.99, 1.51, 2.03, 3.08 and 4.12 for $\kappa=1$, 1.5, 2, 3 and 4, and it is within 2\,\% of
$\operatorname{tr}(V)/\operatorname{tr}(A)$ at $n=100$ and 200. With 10 covariates, it overshoots by 30, 12 and 3\,\% at
$n=50$, 100 and 200 and by a factor of about two at $n=20$, where the fits on 15 rows are unstable. The 95\,\% intervals
of the uncorrected look-ahead cover 0.93 at $\kappa=1$ and 0.65 at $\kappa=4$. Corrected, the coverage is flat in
$\kappa$, 0.92 to 0.96 for $n\ge50$. On the exact rule ($\kappa=1$), the correction raises the interval score by at most
2\,\% for $n\ge50$ and by 4 to 9\,\% at $n=20$.

\paragraph{Matrix form} (128 subsets, 200 tables per cell). The coverage is restored as well. For $n\ge50$ and
$\kappa\ge2$, it is 0.93 to 0.96, within 0.02 of the exact rule's own, where the uncorrected look-ahead covers 0.80 to
0.83 at $\kappa=2$ and 0.63 to 0.68 at $\kappa=4$. Against the correction with the exact $V$, its trace is 1 to 8\,\%
larger with 3 covariates and 36, 18 and 6 to 7\,\% larger with 10 covariates at $n=50$, 100 and 200. On the exact rule,
which the correction with the exact $V$ leaves unchanged, the jackknife's noise makes the matrix form conservative,
because the positive part keeps the directions in which the noise points upward. At these three sample sizes, the trace
of the coefficients' covariance grows by 21, 15 and 12\,\% with 3 covariates and by 47, 33 and 22\,\% with 10. The exact
rule covers 0.92 to 0.95 without the correction and 0.96 to 0.97 with it, at an interval score that is at most 7\,\%
larger. At $n=20$, the matrix form over-widens like the scalar one. A share of the larger sets of the look-back in
regression (\cref{tab:main}) can therefore stem from the jackknife's noise and not from the network.

\subsection{What the Matrix Adds}
\label{app:ablate}
This ablation removes or replaces parts of the look-ahead's read-out on the main benchmark (\cref{tab:ablate}).
\emph{Weights only} sets $C=0$. \emph{Jackknife only} replaces $C$ by the look-back's jackknife covariance
$V_{\mathrm{jack}}$, mapped to the rows. For binary labels, the jackknife alone and the scalar look-back also run with the
shrunk center, and the network's or Firth's center is combined with the scalar look-back's spread or with Firth's Wald
covariance (App.~\ref{app:lb-details}). All variants use the same network calls, normal numbers and weights.

\paragraph{Regression.} With the weights alone, no setup reaches the reference on TabPFN~3.5 and 2 of 16 do on Kumo-L.
The jackknife alone reaches all 16 on both networks, as the matrix form does, with slightly smaller sets and an energy
score within 1\,\%.

\paragraph{Binary labels.} The weights alone reach 3 of 12 references on both networks. At the network's center, the
scalar look-back reaches as many references as the jackknife alone. On the real tables, it has smaller sets and a lower
energy score, and on the synthetic setups the energy scores are closer. Firth's Wald covariance at the network's center
reaches all 12 references on both networks, against 9 and 10 for the scalar look-back, with larger sets and about the
same energy score on the setups both reach. On the real tables, the network's center has a lower energy score than
Firth's with either spread, and on the synthetic setups the two are close. The look-back with the shrunk center, the
method of \cref{tab:main}, has the lowest energy score on the real tables and reaches 11 of 12 references.

\paragraph{Summary.} Without $C$, the read-out loses its coverage. In regression, the jackknife over the TFM's
predictions can take the place of $C$, at the same coverage and accuracy. With binary labels, $C$ gives the lower energy
score on the real tables. Firth's fit alone, without the TFM, reaches all 12 references. On the real tables, its energy
score (0.58 and 0.57) is lower than that of the rollout and the trained samplers in \cref{tab:main} (0.60 to 0.71) but
higher than the look-back's (0.51 and 0.53). On the synthetic setups, the two are level, and Firth's fit reaches one
reference more. Firth's fit covers the logistic working model only. In regression, the classical posteriors of
\cref{tab:main} miss references (NIG, the Bayesian bootstrap) or have a higher energy score than the look-back (NUTS,
1.08 against 0.92 and 0.93). With few labels and an unlabeled pool, Firth's fit, like the plain fit of
\cref{tab:fewlabels}, can use the labeled rows only. There the look-ahead's interval score is 0.20 to 0.69 times the
plain fit's with binary labels (App.~\ref{app:fewlabels}).

\input{sections_v2/tab_ablate}

\subsection{More than Two Classes}
\label{app:la-classes}
Write $p_{i,a}$ for the predictive probability of class $a$ at row $i$ and $p^{+}_{j,b}(i,a)$ for the probability of
class $b$ at row $j$ after appending $(x_i,a)$. Proposition~\ref{prop:identity}, applied to the indicator of class $a$,
gives the raw matrix
\[ C_{(i,a),(j,b)}=p_{i,a}\Bigl(p^{+}_{j,b}(i,a)-\sum_{k\le L}p_{i,k}\,p^{+}_{j,b}(i,k)\Bigr), \]
which is the binary formula for $L=2$. Its rows and columns sum to zero over the classes of a row, and the symmetric
positive semi-definite part keeps this. The draws $p+\xi^{(b)}$ with $\xi^{(b)}\sim\mathcal N(0,C)$ are clipped at zero
and renormalized per row, a copy of $x_i$ gets a class label with these probabilities, and $\theta$ is the multinomial
logistic fit with the first class as the reference.

We test the look-ahead with five classes on the two remaining setups of \citet{ng2026tabmgp}, \setupname{yeast} and
\setupname{wine} ($n=200$, 28 and 40 coefficients, 1001 network calls per table). Every method but the rollout is read
in the limit, on TabPFN~3.5 with one seed. The reference is a rough bar on these two setups, since 8 and
5\,\% of its subsamples are separated and left out.

In the limit, the look-ahead's coverage is too low with five classes, because its sets are too small. Its \Rate is
0.60 and 0.80, against 0.74 and 0.80 for the reference, at 0.06 and 0.05 of the reference's
\Size. The scalar look-back moves the \Rate by at most 0.01. $U_n$ and $V_n$ reach ref.\ on both setups, with
sets 2.9 and 3.4 and 1.5 and 1.3 times the look-ahead's, and so does the rollout at $M=500$, with sets
5.4 and 2.9 times the look-ahead's. The \ES of $U_n$ is 1.08 and 1.04 times the look-ahead's, that of
$V_n$ 1.08 and 0.81 times and the rollout's 3.0 and 2.3 times.

%% file: sections_v2/tab_ablate.tex
\begin{table}[t]
\caption{Parts of the look-ahead's read-out on the main benchmark at $M=\infty$ (App.~\ref{app:ablate}). Columns as in \cref{tab:main}, means over the setups of a group. $^\dagger$: the look-back of \cref{tab:main,tab:main-syn}.}
\label{tab:ablate}
\centering
\scriptsize
\setlength{\tabcolsep}{4pt}
\begin{tabular}{@{}l@{\hskip 10pt}cccc@{\hskip 14pt}cccc@{}}
\toprule
 & \multicolumn{4}{c@{\hskip 14pt}}{Real tables} & \multicolumn{4}{c}{Synthetic setups} \\
\cmidrule(r{14pt}){2-5}\cmidrule{6-9}
 & \Rate & \textcolor{.!55}{\emph{ref?}} & \Size & \ES & \Rate & \textcolor{.!55}{\emph{ref?}} & \Size & \ES \\
\midrule
\textbf{Regression} & \multicolumn{4}{c@{\hskip 14pt}}{9 setups, ref.\ 0.91} & \multicolumn{4}{c}{7 setups, ref.\ 0.86} \\
\midrule
\multicolumn{9}{@{}l}{\emph{TabPFN~3.5}} \\
\quad Look-ahead & 0.89 & \textcolor{.!55}{5/9} & 0.73 & 0.91 & 0.86 & \textcolor{.!55}{6/7} & 0.79 & 0.94 \\
\quad Weights only ($C=0$) & 0.59 & \textcolor{.!55}{0/9} & 0.34 & 0.94 & 0.45 & \textcolor{.!55}{0/7} & 0.31 & 0.98 \\
\quad Jackknife only & 0.95 & \textcolor{.!55}{9/9} & 0.97 & 0.91 & 0.99 & \textcolor{.!55}{7/7} & 2.51 & 1.03 \\
\quad Look-back, scalar form & 0.98 & \textcolor{.!55}{9/9} & 1.24 & 0.92 & 1.00 & \textcolor{.!55}{7/7} & 3.30 & 1.07 \\
\quad Look-back, matrix form$^\dagger$ & 0.97 & \textcolor{.!55}{9/9} & 1.10 & 0.92 & 0.99 & \textcolor{.!55}{7/7} & 2.67 & 1.04 \\
\addlinespace[3pt]
\multicolumn{9}{@{}l}{\emph{Kumo-L}} \\
\quad Look-ahead & 0.89 & \textcolor{.!55}{8/9} & 0.75 & 0.93 & 0.79 & \textcolor{.!55}{4/7} & 0.62 & 0.93 \\
\quad Weights only ($C=0$) & 0.64 & \textcolor{.!55}{2/9} & 0.41 & 0.96 & 0.52 & \textcolor{.!55}{0/7} & 0.33 & 0.97 \\
\quad Jackknife only & 0.95 & \textcolor{.!55}{9/9} & 1.05 & 0.93 & 0.99 & \textcolor{.!55}{7/7} & 2.49 & 1.01 \\
\quad Look-back, scalar form & 0.98 & \textcolor{.!55}{9/9} & 1.33 & 0.94 & 1.00 & \textcolor{.!55}{7/7} & 3.37 & 1.05 \\
\quad Look-back, matrix form$^\dagger$ & 0.97 & \textcolor{.!55}{9/9} & 1.15 & 0.93 & 1.00 & \textcolor{.!55}{7/7} & 2.62 & 1.02 \\
\midrule[\heavyrulewidth]
\textbf{Binary} & \multicolumn{4}{c@{\hskip 14pt}}{8 setups, ref.\ 0.89} & \multicolumn{4}{c}{4 setups, ref.\ 0.88} \\
\midrule
\multicolumn{9}{@{}l}{\emph{TabPFN~3.5}} \\
\quad Look-ahead & 0.92 & \textcolor{.!55}{6/8} & 0.18 & 0.53 & 0.90 & \textcolor{.!55}{3/4} & 0.35 & 0.51 \\
\quad Weights only ($C=0$) & 0.54 & \textcolor{.!55}{3/8} & 0.04 & 0.67 & 0.18 & \textcolor{.!55}{0/4} & 0.11 & 0.55 \\
\quad Jackknife only & 0.88 & \textcolor{.!55}{6/8} & 0.25 & 0.62 & 0.86 & \textcolor{.!55}{3/4} & 0.39 & 0.51 \\
\quad Look-back, scalar form & 0.93 & \textcolor{.!55}{6/8} & 0.19 & 0.52 & 0.90 & \textcolor{.!55}{3/4} & 0.35 & 0.51 \\
\addlinespace[2pt]
\quad Jackknife only, shrunk center & 0.97 & \textcolor{.!55}{8/8} & 0.27 & 0.60 & 0.86 & \textcolor{.!55}{3/4} & 0.39 & 0.51 \\
\quad Look-back, shrunk center$^\dagger$ & 0.98 & \textcolor{.!55}{8/8} & 0.21 & 0.51 & 0.90 & \textcolor{.!55}{3/4} & 0.35 & 0.51 \\
\addlinespace[2pt]
\quad Network's center, Firth's covariance & 0.99 & \textcolor{.!55}{8/8} & 0.23 & 0.52 & 0.98 & \textcolor{.!55}{4/4} & 0.46 & 0.50 \\
\quad Firth's center, look-back's spread & 0.95 & \textcolor{.!55}{7/8} & 0.19 & 0.58 & 0.91 & \textcolor{.!55}{4/4} & 0.35 & 0.51 \\
\quad Firth's fit alone & 0.99 & \textcolor{.!55}{8/8} & 0.23 & 0.58 & 0.99 & \textcolor{.!55}{4/4} & 0.46 & 0.50 \\
\addlinespace[3pt]
\multicolumn{9}{@{}l}{\emph{Kumo-L}} \\
\quad Look-ahead & 0.92 & \textcolor{.!55}{6/8} & 0.20 & 0.58 & 0.87 & \textcolor{.!55}{3/4} & 0.31 & 0.50 \\
\quad Weights only ($C=0$) & 0.62 & \textcolor{.!55}{3/8} & 0.04 & 0.71 & 0.08 & \textcolor{.!55}{0/4} & 0.04 & 0.60 \\
\quad Jackknife only & 0.92 & \textcolor{.!55}{6/8} & 0.28 & 0.67 & 0.92 & \textcolor{.!55}{4/4} & 0.52 & 0.53 \\
\quad Look-back, scalar form & 0.93 & \textcolor{.!55}{7/8} & 0.21 & 0.55 & 0.88 & \textcolor{.!55}{3/4} & 0.34 & 0.50 \\
\addlinespace[2pt]
\quad Jackknife only, shrunk center & 0.97 & \textcolor{.!55}{8/8} & 0.30 & 0.65 & 0.93 & \textcolor{.!55}{4/4} & 0.52 & 0.53 \\
\quad Look-back, shrunk center$^\dagger$ & 0.97 & \textcolor{.!55}{8/8} & 0.23 & 0.53 & 0.89 & \textcolor{.!55}{3/4} & 0.34 & 0.50 \\
\addlinespace[2pt]
\quad Network's center, Firth's covariance & 0.99 & \textcolor{.!55}{8/8} & 0.23 & 0.54 & 0.96 & \textcolor{.!55}{4/4} & 0.46 & 0.49 \\
\quad Firth's center, look-back's spread & 0.97 & \textcolor{.!55}{7/8} & 0.21 & 0.57 & 0.90 & \textcolor{.!55}{3/4} & 0.34 & 0.50 \\
\quad Firth's fit alone & 0.99 & \textcolor{.!55}{8/8} & 0.23 & 0.57 & 0.98 & \textcolor{.!55}{4/4} & 0.46 & 0.49 \\
\bottomrule
\end{tabular}
\end{table}

%% file: sections_v2/app_benchmarks.tex
\section{Benchmarks: Protocol and Results per Setup}
\label{app:bench}

\subsection{The Setups of the Main Benchmark}
\label{app:setups}
We use the setups of TabMGP unchanged \citep[App.~E]{ng2026tabmgp}. Each setup draws 100 observed tables of $n$ rows from
a population $F^*$, and $\theta(F^*)$ is the population risk minimizer of least squares or logistic regression.

\emph{Synthetic setups}, adapted by TabMGP from \citet[Sec.~5]{wu2023comparison}. The $d = 10$ covariates are i.i.d.\
uniform on $[-1, 1]$, and the coefficients $\beta^*$ are drawn once from $[-2, 3]^{10}$ and kept for all repetitions.
$\theta$ has $p = 11$ coefficients (intercept and slopes).
\begin{itemize}
  \item \setupname{N(0,1)}, \setupname{t5}, \setupname{t4}, \setupname{t3} ($n = 20$): $y_i = x_i^\top\beta^* + \epsilon_i$ with $\epsilon_i \sim N(0, 1)$ or Student-$t$
  errors with 5, 4 or 3 degrees of freedom.
  \item \setupname{s1}, \setupname{s2}, \setupname{s3} ($n = 20$): the same with heteroscedastic Gaussian errors whose standard deviation depends on the first
  covariate. It is $s_{\mathrm{left}}$ below the lower empirical quartile of $x_{i1}$, $s_{\mathrm{mid}}$ between the quartiles and
  1 above the upper one, with $(s_{\mathrm{left}}, s_{\mathrm{mid}}) = (0.25, 0.5)$, $(0.05, 0.25)$ and $(0.01, 0.1)$ for \setupname{s1}
  to \setupname{s3}, from weak to strong heteroscedasticity.
  \item \setupname{logistic}, \setupname{GMM(0)}, \setupname{GMM($-1$)}, \setupname{GMM($-2$)} ($n = 100$): $y_i \mid x_i \sim \mathrm{Bernoulli}(L(x_i^\top\beta^*))$
  with the logistic link $L(u) = 1/(1 + e^{-u})$ or the Gaussian-mixture link
  $L(u) = 0.7\,\Phi(u \mid a, 1) + 0.3\,\Phi(u \mid 2, 1)$ with $a = 0, -1, -2$, where $\Phi(\cdot \mid m, 1)$ is the
  normal distribution function with mean $m$ and unit variance. Under the mixture link, the logistic regression is
  misspecified.
\end{itemize}
Under $N(0, 1)$ errors and the logistic link, $\theta(F^*) = (0, \beta^{*\top})$.

\emph{Real setups} (\cref{tab:setups}). The population is the full dataset, and $\theta(F^*)$ is the regression fitted on
it. TabMGP draws each observed table with a train-test split, stratified on categorical and few-valued variables and, where
numerical variables are heavily skewed, on their bins. Continuous responses and covariates are standardized with the
population's moments and categorical covariates one-hot encoded. Nearly collinear covariates and the first level of each
categorical covariate are left out of the regression, so $\theta$ can have fewer or more coefficients than there are
covariates. The two setups with five classes, \setupname{wine} and \setupname{yeast} ($n=200$, 11 and 8 covariates), use
a multinomial logistic regression with 40 and 28 coefficients and are reported in App.~\ref{app:la-classes}.

\begin{table}[htbp]
  \centering\small
  \caption{The real setups (App.~E.3 of \citealp{ng2026tabmgp}): the data source, $n$ observed rows, $d$ covariates, $p$
  coefficients of $\theta$ (with the intercept, categorical covariates one-hot encoded, nearly collinear ones left out),
  and the population size, the number of rows of the full dataset.}
  \label{tab:setups}
  \begin{tabular}{llrrrr}
    \toprule
    Setup & Source & $n$ & $d$ & $p$ & Population \\
    \midrule
    \multicolumn{6}{l}{\emph{Linear regression}} \\
    quake & OpenML 550 & 50 & 3 & 4 & 2\,178 \\
    airfoil & OpenML 44957 & 50 & 5 & 5 & 1\,503 \\
    kin8nm & OpenML 44980 & 50 & 8 & 9 & 8\,192 \\
    concrete & OpenML 44959 & 100 & 8 & 7 & 1\,030 \\
    energy & OpenML 44960 & 50 & 8 & 6 & 768 \\
    grid & OpenML 44973 & 50 & 12 & 12 & 10\,000 \\
    abalone & OpenML 45042 & 20 & 8 & 5 & 4\,177 \\
    fish & OpenML 44970 & 50 & 6 & 6 & 908 \\
    auction & OpenML 44958 & 50 & 7 & 11 & 2\,043 \\
    \midrule
    \multicolumn{6}{l}{\emph{Logistic regression}} \\
    blood & OpenML 1464 & 50 & 4 & 4 & 748 \\
    phoneme & OpenML 1489 & 50 & 5 & 6 & 5\,404 \\
    skin & OpenML 1502 & 50 & 3 & 3 & 245\,057 \\
    rice & UCI 545 & 100 & 7 & 4 & 3\,810 \\
    mozilla & OpenML 1046 & 100 & 5 & 5 & 15\,545 \\
    telescope & UCI 159 & 50 & 10 & 9 & 19\,020 \\
    sepsis & UCI 827 & 100 & 3 & 4 & 110\,341 \\
    banknote & OpenML 1462 & 100 & 4 & 4 & 1\,372 \\
    \bottomrule
  \end{tabular}
\end{table}

\subsection{Additional and Wider Tables}
\label{app:unseen}
The 20 additional tables of \cref{sec:setup} are ten regression and ten binary tables with at most 12 covariates, chosen by
rules in two rounds. The first round holds eight tables of TabArena v0.1
\citep{erickson2025tabarena}. Its rules are a regression or binary task that is not one of TabMGP's benchmarks, at most 12
inputs after dropping identifiers, complete rows, $n=50$ or, where that design is too ill-conditioned, $n=100$, and
$n/N\le0.10$ for a population of $N$ rows. The second round holds twelve tables from the OpenML suites CTR23
\citep{fischer2023ctr23} and CC18 \citep{bischl2021openml}, which hold most of TabMGP's real tables, and the numerical
regression and classification suites of \citet{grinsztajn2022tree}. Its rules are those of the first round plus one: every input is numeric or binary. At most nine regression and eight
binary tables were allowed, as many as TabMGP's real ones, and six of each pass.

The 22 wider tables of \cref{sec:unseen} come from the same sources under the rules of the first round with another range
of inputs, 13 to 30 after dropping identifiers. Each table has the smallest $n$ of 50, 100 and 200 that passes the checks
on the design, a dataset with several versions enters once, and seven tables of TabArena and fifteen of the suites pass.

On both sets, the protocol is that of the main benchmark with 50 repetitions per table, and every method sees the same
subsamples and urns. On the additional tables, the rollout, the Buffer and FlowMGP stop at $M=500$ and all other methods are read in
the limit.
On the wider tables, the rollout is not run because of its computation time, and FlowMGP and the Buffer would be
outside the range of their training (at most 12 covariates, App.~\ref{sec:flow-prior}), so the table holds the other
methods only.
\cref{tab:unseen} summarizes both sets,
and \cref{tab:unseen-tables,tab:wide-tables} list every table.

\input{sections_v2/tab_unseen_inf}

\subsection{How the Metrics Read a Posterior}
\label{app:metrics}
\begin{figure}[htbp]
  \centering
  \includegraphics[width=\textwidth]{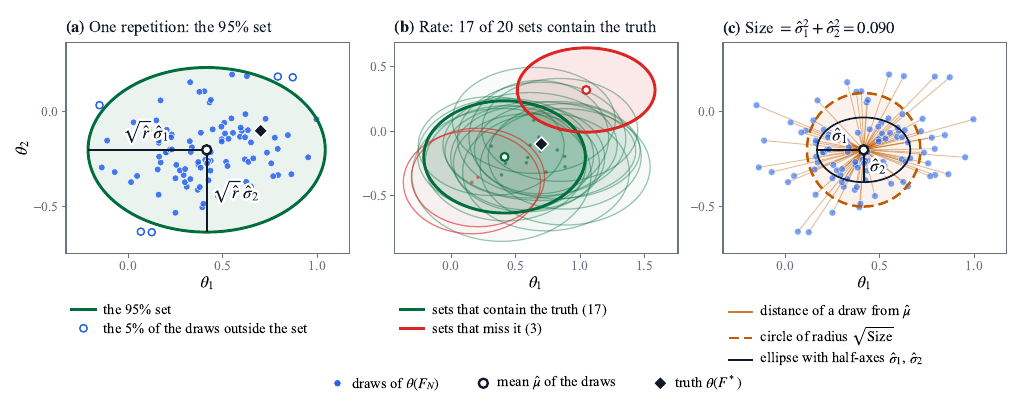}
  \caption{The \Rate and the \Size of \citet{ng2026tabmgp} on simulated draws of
  $\theta = (\theta_1, \theta_2)$, an illustration rather than a result.
  (a) One repetition: a method returns $B = 100$ draws of $\theta(F_N)$. The joint 95\% set is an axis-parallel ellipse
  around their mean $\hat\mu$, with half-axes $\sqrt{\hat r}\,\hat\sigma_j$, where $\hat\sigma_j$ is the standard deviation
  of the draws of $\theta_j$ and the cutoff $\hat r$ lets 95\% of the draws inside. The truth $\theta(F^*)$ is not used to
  build the set. (b) \Rate: each repetition draws a new observed table and returns its
  own set, so the set moves while $\theta(F^*)$ stays fixed. The sets of 20 of the 100 repetitions are drawn, green if they
  contain $\theta(F^*)$ and red if they miss it, with one of each highlighted (the green one is the set of (a)). The Rate is
  the share of sets that contain $\theta(F^*)$, here 17/20.
  (c) \Size: for the same 100 draws as in (a), the trace of their covariance,
  $\hat\sigma_1^2 + \hat\sigma_2^2$, i.e.\ the draws' mean squared distance from $\hat\mu$. The dashed circle has radius
  $\sqrt{\mathrm{Size}}$. The median over the repetitions is reported. (a) and (c) are zoomed in relative to (b).}
  \label{fig:metrics}

\end{figure}

\begin{figure}[htbp]
  \centering
  \includegraphics[width=\textwidth]{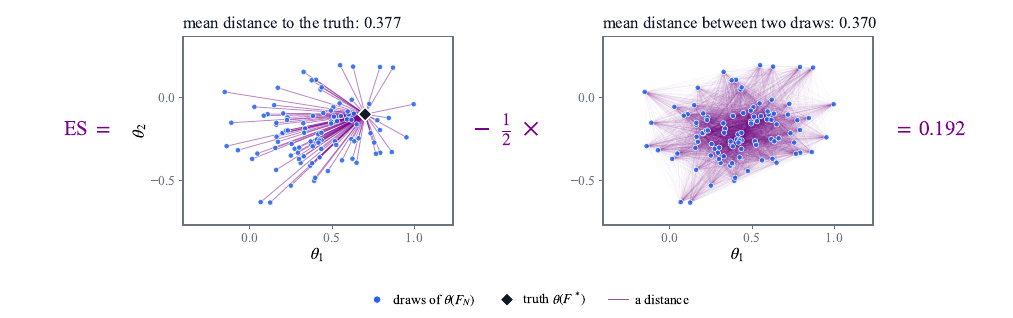}
  \caption{The energy score (ES) on the draws of \cref{fig:metrics}a: the draws' mean distance to
  $\theta(F^*)$ (left) minus half the mean distance between two draws (right, all pairs). Lower is better. It rewards a
  center near the truth and a width that is neither too narrow nor too wide, in one number. Its mean over the repetitions is
  reported.}
  \label{fig:es}

\end{figure}

\Cref{fig:metrics,fig:es} illustrate the metrics of \cref{sec:setup} on simulated draws of a two-dimensional $\theta$. In
the benchmarks, $\theta$ collects the coefficients of the linear or logistic regression, and the set is an ellipsoid in as
many dimensions. A \Rate reaches the reference's if it is at most 0.05 below it, about two standard errors of a \Rate from
100 repetitions.

\paragraph{Why the reference is below 0.95.}\label{app:attainable}
The read-out of \citet{ng2026tabmgp} keeps the \Rate below 0.95 even for draws from an exact posterior. The cutoff is the
empirical 95\,\% quantile of the 100 draws' standardized distances. In one dimension, a truth that is exchangeable with
the draws falls below it with probability $95.05/101\approx0.94$, and with the center and the diagonal covariance
estimated from the same draws, the ellipsoid covers 0.93 at $d=3$ and 0.92 at $d=10$ (simulation). The reference of
\cref{sec:setup} is read out with the same set over 5000 repetitions and therefore includes this effect. A method that
stops at $N=n+500$ loses a little more, because the completed table keeps the $n$ observed rows and $\theta(F_N)$ varies
less than the functional in the limit, to first order by the factor $M/(n+M)$ in the variance. A reference with this
factor has a \Rate that is 0.003 to 0.054 below the limit's, with a median of 0.02 over the 28 setups.
\citet{ng2026tabmgp} choose this horizon as an approximation of the limit and score the coverage of $\theta(F^*)$,
so the methods at $N=n+500$ are compared with the limit's reference as well. The same factor makes their \Size smaller,
by up to one sixth at $n=100$.
On the real tables, the horizon changes the \ES of the bootstrap, NUTS and the look-ahead by only $-2$ to
$+4$\,\%, so the \ES is compared across horizons as well. For logistic regression with
$n\le100$, the estimate on the observed table is unstable and its sampling spread large. The methods built on a network
then cover more than the reference with much smaller sets, so a \Size below 1 does not indicate a set that is too
narrow there.


\subsection{Baselines}
\label{app:protocols}
\paragraph{Networks.} Every method built on a pretrained network calls it in one configuration, described in
App.~\ref{app:repro}. The rollout is our batched implementation of the predictive resampling of \citet{ng2026tabmgp}. It
draws the future covariates from the P\'olya urn over the observed rows and one label per future row from the network's
predictive, for $M=500$ rows and $B=100$ paths, and fits $\theta$ on every completed table. FlowMGP and the Buffer are
described in App.~\ref{sec:flowmgp}, the estimators $U_n$ and $V_n$ in App.~\ref{app:clt-impl} and EpICL in
App.~\ref{app:head}.

\paragraph{Classical posteriors.} Three classical posteriors show what the parametric working model alone gives (NUTS,
NIG) and what the simplest martingale posterior gives, without any model of the labels (the Bayesian bootstrap,
\citealp{fong2023martingale}).
We let NUTS \citep{hoffman2014nuts} use the diffuse prior $\mathcal N(0,10^2I)$ of
the appendix of \citet{ng2026tabmgp} and, in regression, the noise scale fixed at 1 for standardized labels.
Their main Bayes baseline takes the Gaussian at the estimate, with the inverse Hessian of the table's loss as its
covariance, as the prior. The table then enters twice, and the sets have half the \Size. NIG is the exact posterior
of Bayesian linear regression with a normal-inverse-gamma prior and unknown noise \citep[Ch.~14]{gelman2013bda}. Its
prior is $\theta\mid\sigma^2\sim\mathcal N(0,100\,\sigma^2I)$ with $\sigma^2$ inverse gamma with shape and scale 1. NUTS
runs four chains with 1000 warm-up and 2000 kept iterations each (target acceptance 0.8, tree depth at most 10, diagonal
mass matrix, started at the maximum-likelihood estimate plus standard normal noise), and every 80th of the 8000 draws is
read out. Both draw $\theta$ directly, so their draws are the posterior in the limit. For the Bayesian bootstrap
\citep{rubin1981bayesian}, the limit puts Dirichlet weights on the observed rows, and each row keeps its observed label.
On the synthetic binary setups, NUTS reaches no reference
(\cref{tab:main-syn}). On \setupname{logistic}, the exact posterior with a nearly flat prior covers only 0.48 in the
protocol, because at $n=100$ its center lies 1.6 to 1.7 times too far out along its own main axis, which the
axis-parallel set ignores. A set with the full covariance covers 0.89.

\subsection{Implementation and Reproducibility}
\label{app:repro}
\paragraph{Tables, draws and seeds.} The 100 observed tables of a setup of the main benchmark are the repetitions of
\citet{ng2026tabmgp}, exported from their code with their seeds. The 50 observed tables of an additional or wider table
are subsamples that we draw once per table with a fixed seed. Every method returns $B=100$ draws per observed table, and
every run uses the same seed. On the main benchmark, all methods built on a network share the P\'olya urn paths, one per
draw, and the classical posteriors and the reference use the same observed tables with urn paths of their own. On the
additional and wider tables, all methods share the urn paths. The look-ahead, the look-back, $U_n$ and $V_n$ also share
the normal draws and, in the limit, the Dirichlet weights over the observed rows, so they differ only in the covariance.
Every reported number averages over the observed tables of a setup, 100 on the main benchmark and 50 elsewhere, with 100
draws each, so a method's own randomness is averaged over the tables. We did not repeat the runs with a second seed, and
FlowMGP and the Buffer are each trained once.

\paragraph{Networks.} TabPFN~3.5 and TabPFN~v2 run from the package \texttt{tabpfn}~9.0.0. We call the network itself and
not its scikit-learn interface, with one ensemble member, no feature transformation, no shuffling of features or classes,
no outlier clipping and a softmax temperature of 1. Columns that are constant in a context are dropped, and a regression
target is standardized with the context's mean and standard deviation. TabPFN~v2 uses the checkpoints of
\citet{hollmann2025tabpfn}. TabPFN gives every row a fingerprint feature that tells copies of a row apart. As shipped,
TabPFN~3.5 gives a query that equals a context row the fingerprint of that row's first copy, and the network then
copies that row's label. We change this in all our runs on TabPFN~3.5. The query is fingerprinted as a new row and gets
a fingerprint of its own, as a further repetition of that row would. This is the rule of TabPFN~v2's release, and with
it TabPFN~3.5 no longer copies the label (App.~\ref{app:copy}).
Kumo-L is
the large model of its release (weights revision v1.0.1, 215.7 million parameters), called with its first ensemble member
without the random sign flips and shuffles of columns and categories. EpICL is the released large model (weights revision
v1.0.0) with the default ensemble of its package.

\paragraph{Precision.} The look-ahead, the look-back, $U_n$ and $V_n$ run in single precision, because their matrices are
built from differences of predictions. The rollout runs with the default of the TabPFN package, half precision on the GPU
with a fallback to single precision where an output is not finite. Kumo-L runs in single precision throughout.

\paragraph{Batching and hardware.} A forward pass holds at most $2^{18}$ rows over all tables in the batch, and a run
handles ten observed tables at a time. Every run uses one GPU. The runs on TabPFN~3.5, the Buffer on the main benchmark and all times of
\cref{sec:cost} are from NVIDIA RTX A6000 cards (48\,GB). Over the 28 setups, the look-ahead with look-back, $U_n$ and $V_n$ on
TabPFN~3.5 has a peak memory of 8 to 27\,GB, the look-ahead with look-back on Kumo-L 3 to 10\,GB. The look-ahead and look-back on Kumo-L on the main benchmark ran on a Quadro RTX 6000 (24\,GB), its $U_n$
and $V_n$ on an RTX A6000. Repeated runs on one GPU type are bit-identical, and runs on different types can differ in
the last digits of a table.
The times of \cref{sec:cost} are medians over the setups of the time per posterior, which covers all network calls, the
matrix and the fits of $\theta$. Those on Kumo-L and of EpICL are from a separate timing run with 30 observed tables per
setup, the others from the benchmark runs.

\paragraph{Reference and aggregation.} The reference posterior of a setup is normal, centered at the estimate on the
observed table, with the covariance of this estimate over 4000 random subsamples of $n$ rows from the population. Its
\Rate comes from 5000 observed tables with 100 draws each, read out like a method's draws. In the tables, the \Rate is the
mean over the repetitions and then over the setups of a group. The \Size is the median over the repetitions of the trace
of the draws' covariance, divided by the reference's, and the \ES is the mean over the repetitions divided by the
bootstrap's mean. Both ratios are averaged over the setups of a group with the geometric mean.

\subsection{Results per Setup}
\label{app:persetup}
\cref{tab:setup-rate,tab:setup-size,tab:setup-es} give the \Rate, the \Size and the \ES of every method of
\cref{tab:main,tab:main-syn} on each of the 28 setups. The group means and the counts of the main tables are computed from
these rows. Three patterns are hidden by the means. First, the look-ahead without the look-back misses the reference on
the same real binary setups on both networks, \setupname{blood} and \setupname{sepsis}, and the look-back reaches both.
$U_n$ and $V_n$ miss \setupname{sepsis} on both networks. Second, the one setup that the look-back does not reach is
\setupname{GMM(0)}, where the look-ahead on both networks, FlowMGP, $V_n$ on TabPFN~3.5 and NUTS also stay below the
reference. Third, in regression the look-ahead alone falls short on five (TabPFN~3.5) and four (Kumo-L) of the 16 setups,
among them \setupname{abalone} and \setupname{N(0,1)} with $n=20$ on both networks, and the look-back reaches all of
them at a larger \Size (\cref{tab:setup-size}). The comparison with
TabPFN~v2 as the network is in App.~\ref{app:v2} (\cref{tab:main-v2}).

\input{sections_v2/tab_setups_main}

\subsection{Paired Intervals on the Main Benchmark}
\label{app:paired}
This subsection tests how much of a difference between two methods in \cref{tab:main,tab:main-syn} is noise from the
100 repetitions of a setup. All methods see the same observed tables, so we resample the repetitions of each setup 2000
times, with the same draw for both methods of a pair. \cref{tab:paired} gives the 5\,\% and 95\,\% quantiles for the
difference of the mean \Rate and for the ratio of the two \ES cells of the main table, and \cref{tab:paired-reach} for
the number of setups that reach the reference. The setups, the reference and each method's seed stay fixed, so the
intervals do not cover other data sets. The \ES ratios are determined to about one to two percent. The counts are less
stable, because a setup near the tolerance of 0.05 changes sides under resampling. A range shows how fragile a count is
and is no confidence interval. The \ES ratio covers all setups of a group. On the six real binary setups that the
look-ahead reaches without the look-back, the look-back's ratio is 0.99 on TabPFN~3.5, with an interval that contains 1,
and 0.95 on Kumo-L.

\input{sections_v2/tab_paired}

%% file: sections_v2/tab_unseen_inf.tex
\begin{table}[t]
\caption{The 20 additional tables and the 22 wider ones (App.~\ref{app:unseen}), as \cref{tab:main} with \Size\ and \ES\ relative to the Bayesian bootstrap's. The rollout, the Buffer and FlowMGP stop at $N=n+500$ and are not reported on the wider tables, every other method is read in the limit $N\to\infty$. Every table in \cref{tab:unseen-tables,tab:wide-tables}.}
\label{tab:unseen}
\centering
\footnotesize
\setlength{\tabcolsep}{3.5pt}
\begin{tabular}{@{}l@{\hskip 10pt}cccc@{\hskip 10pt}cccc@{\hskip 10pt}cccc@{\hskip 10pt}cccc@{}}
\toprule
 & \multicolumn{4}{c}{Binary, additional} & \multicolumn{4}{c}{Regression, additional} & \multicolumn{4}{c}{Binary, wider} & \multicolumn{4}{c}{Regression, wider} \\
 & \multicolumn{4}{c}{10 tables, ref.\ 0.95} & \multicolumn{4}{c}{10 tables, ref.\ 0.94} & \multicolumn{4}{c}{12 tables, ref.\ 0.95} & \multicolumn{4}{c}{10 tables, ref.\ 0.93} \\
\cmidrule(lr){2-5}\cmidrule(lr){6-9}\cmidrule(lr){10-13}\cmidrule(lr){14-17}
 & \Rate & \textcolor{.!55}{\emph{ref?}} & \Size & \ES & \Rate & \textcolor{.!55}{\emph{ref?}} & \Size & \ES & \Rate & \textcolor{.!55}{\emph{ref?}} & \Size & \ES & \Rate & \textcolor{.!55}{\emph{ref?}} & \Size & \ES \\
\midrule
Look-ahead (3.5) & 0.96 & \textcolor{.!55}{10/10} & 0.30 & 0.35 & 0.85 & \textcolor{.!55}{6/10} & 1.05 & 0.84 & 0.98 & \textcolor{.!55}{12/12} & 0.28 & 0.34 & 0.69 & \textcolor{.!55}{0/10} & 1.08 & 0.98 \\
\quad + look-back & 0.97 & \textcolor{.!55}{10/10} & 0.32 & 0.35 & 0.92 & \textcolor{.!55}{8/10} & 1.41 & 0.84 & 0.99 & \textcolor{.!55}{12/12} & 0.30 & 0.34 & 0.84 & \textcolor{.!55}{6/10} & 2.10 & 0.95 \\
Look-ahead (Kumo-L) & 0.98 & \textcolor{.!55}{10/10} & 0.36 & 0.39 & 0.84 & \textcolor{.!55}{6/10} & 1.05 & 0.85 & 0.98 & \textcolor{.!55}{12/12} & 0.31 & 0.37 & 0.70 & \textcolor{.!55}{2/10} & 1.18 & 0.97 \\
\quad + look-back & 0.99 & \textcolor{.!55}{10/10} & 0.39 & 0.38 & 0.93 & \textcolor{.!55}{8/10} & 1.53 & 0.86 & 0.99 & \textcolor{.!55}{12/12} & 0.36 & 0.36 & 0.84 & \textcolor{.!55}{6/10} & 2.13 & 0.96 \\ \midrule
Rollout (3.5) & 0.98 & \textcolor{.!55}{10/10} & 0.63 & 0.60 & 0.80 & \textcolor{.!55}{5/10} & 0.93 & 0.85 & -- & -- & -- & -- & -- & -- & -- & -- \\ \midrule
Buffer & 0.99 & \textcolor{.!55}{10/10} & 0.35 & 0.37 & 0.80 & \textcolor{.!55}{4/10} & 0.90 & 0.82 & -- & -- & -- & -- & -- & -- & -- & -- \\
FlowMGP & 0.99 & \textcolor{.!55}{10/10} & 0.35 & 0.38 & 0.83 & \textcolor{.!55}{4/10} & 0.88 & 0.82 & -- & -- & -- & -- & -- & -- & -- & -- \\ \midrule
EpICL & -- & -- & -- & -- & 0.83 & \textcolor{.!55}{4/10} & 0.92 & 0.84 & -- & -- & -- & -- & 0.75 & \textcolor{.!55}{2/10} & 1.16 & 0.89 \\
$U_n$ (3.5) & 0.99 & \textcolor{.!55}{10/10} & 0.67 & 0.38 & 0.96 & \textcolor{.!55}{8/10} & 3.17 & 0.92 & 1.00 & \textcolor{.!55}{12/12} & 0.65 & 0.36 & 0.86 & \textcolor{.!55}{6/10} & 2.27 & 0.99 \\
$V_n$ (3.5) & 0.99 & \textcolor{.!55}{10/10} & 0.45 & 0.33 & 0.97 & \textcolor{.!55}{9/10} & 2.51 & 0.87 & 1.00 & \textcolor{.!55}{12/12} & 0.35 & 0.31 & 0.92 & \textcolor{.!55}{9/10} & 3.29 & 0.97 \\
$U_n$ (Kumo-L) & 1.00 & \textcolor{.!55}{10/10} & 0.85 & 0.43 & 0.96 & \textcolor{.!55}{8/10} & 2.94 & 0.91 & 1.00 & \textcolor{.!55}{12/12} & 0.72 & 0.40 & 0.80 & \textcolor{.!55}{5/10} & 1.76 & 0.97 \\
$V_n$ (Kumo-L) & 0.99 & \textcolor{.!55}{10/10} & 0.42 & 0.37 & 0.96 & \textcolor{.!55}{9/10} & 1.97 & 0.87 & 1.00 & \textcolor{.!55}{12/12} & 0.34 & 0.34 & 0.89 & \textcolor{.!55}{7/10} & 2.69 & 0.95 \\ \midrule
NUTS & 0.82 & \textcolor{.!55}{3/10} & 0.79 & 0.90 & 0.94 & \textcolor{.!55}{8/10} & 2.46 & 1.01 & 0.69 & \textcolor{.!55}{3/12} & 0.66 & 0.93 & 0.96 & \textcolor{.!55}{10/10} & 5.92 & 1.11 \\
NIG & -- & -- & -- & -- & 0.74 & \textcolor{.!55}{4/10} & 1.14 & 1.00 & -- & -- & -- & -- & 0.68 & \textcolor{.!55}{1/10} & 1.36 & 0.99 \\
Bootstrap & 0.94 & \textcolor{.!55}{8/10} & 1.00 & 1 & 0.71 & \textcolor{.!55}{1/10} & 1.00 & 1 & 0.93 & \textcolor{.!55}{8/12} & 1.00 & 1 & 0.63 & \textcolor{.!55}{0/10} & 1.00 & 1 \\
\bottomrule
\end{tabular}
\end{table}

\begin{table}[t]
\caption{The additional tables one by one: \Rate\ of each method at its horizon, as in \cref{tab:unseen}; ref.: the \Rate\ of a posterior of the right width for the table; a star marks a \Rate\ more than 0.05 below it. LA: look-ahead, LB: look-back, $n$: observed rows. 50 repetitions per table.}
\label{tab:unseen-tables}
\centering
\scriptsize
\setlength{\tabcolsep}{3.4pt}
\begin{tabular}{@{}lrccccccccccccc@{}}
\toprule
Table & $n$ & ref. & LA (3.5) & + LB & LA (Kumo-L) & + LB & Rollout & Buffer & FlowMGP & EpICL & $V_n$ (3.5) & $V_n$ (Kumo-L) & NUTS & Bootstr. \\
\midrule
\multicolumn{15}{@{}l}{\emph{Regression}} \\
fiat500 & 50 & 0.94 & 0.74\rlap{$^*$} & 0.94 & 0.72\rlap{$^*$} & 0.94 & 0.74\rlap{$^*$} & 0.80\rlap{$^*$} & 0.74\rlap{$^*$} & 0.80\rlap{$^*$} & 1.00 & 0.96 & 1.00 & 0.56\rlap{$^*$} \\
food & 50 & 0.93 & 1.00 & 1.00 & 0.96 & 0.98 & 1.00 & 0.98 & 1.00 & 0.90 & 1.00 & 1.00 & 0.98 & 0.82\rlap{$^*$} \\
insurance & 50 & 0.94 & 0.94 & 0.98 & 0.92 & 0.98 & 0.88\rlap{$^*$} & 0.84\rlap{$^*$} & 0.88\rlap{$^*$} & 0.84\rlap{$^*$} & 1.00 & 0.98 & 1.00 & 0.82\rlap{$^*$} \\
wine & 50 & 0.93 & 0.96 & 1.00 & 0.94 & 1.00 & 0.88 & 0.94 & 0.94 & 0.86\rlap{$^*$} & 1.00 & 1.00 & 0.98 & 0.82\rlap{$^*$} \\
bikesharing & 50 & 0.93 & 0.90 & 0.96 & 0.88 & 0.96 & 0.90 & 0.86\rlap{$^*$} & 0.86\rlap{$^*$} & 0.92 & 1.00 & 1.00 & 1.00 & 0.82\rlap{$^*$} \\
delayszurich & 50 & 0.94 & 1.00 & 1.00 & 0.98 & 1.00 & 0.98 & 1.00 & 1.00 & 0.96 & 1.00 & 1.00 & 0.94 & 0.76\rlap{$^*$} \\
medicalcharges & 50 & 0.94 & 0.66\rlap{$^*$} & 0.66\rlap{$^*$} & 0.60\rlap{$^*$} & 0.66\rlap{$^*$} & 0.52\rlap{$^*$} & 0.52\rlap{$^*$} & 0.56\rlap{$^*$} & 0.68\rlap{$^*$} & 0.74\rlap{$^*$} & 0.76\rlap{$^*$} & 0.94 & 0.56\rlap{$^*$} \\
nyctaxi & 100 & 0.93 & 0.74\rlap{$^*$} & 0.92 & 0.74\rlap{$^*$} & 0.90 & 0.52\rlap{$^*$} & 0.52\rlap{$^*$} & 0.62\rlap{$^*$} & 0.74\rlap{$^*$} & 1.00 & 0.98 & 0.86\rlap{$^*$} & 0.50\rlap{$^*$} \\
spacega & 50 & 0.94 & 0.94 & 0.98 & 0.96 & 1.00 & 0.92 & 0.94 & 0.96 & 0.96 & 1.00 & 1.00 & 1.00 & 0.90 \\
sulfur & 50 & 0.94 & 0.66\rlap{$^*$} & 0.78\rlap{$^*$} & 0.68\rlap{$^*$} & 0.84\rlap{$^*$} & 0.62\rlap{$^*$} & 0.64\rlap{$^*$} & 0.70\rlap{$^*$} & 0.66\rlap{$^*$} & 0.94 & 0.94 & 0.66\rlap{$^*$} & 0.52\rlap{$^*$} \\
\multicolumn{15}{@{}l}{\emph{Binary}} \\
bankchurn & 100 & 0.95 & 0.90 & 0.92 & 0.94 & 0.94 & 0.90 & 0.98 & 0.90 & -- & 1.00 & 0.96 & 0.78\rlap{$^*$} & 0.90 \\
diabetes & 50 & 0.96 & 1.00 & 1.00 & 1.00 & 1.00 & 1.00 & 1.00 & 1.00 & -- & 1.00 & 1.00 & 0.80\rlap{$^*$} & 1.00 \\
eshipping & 100 & 0.94 & 1.00 & 1.00 & 1.00 & 1.00 & 0.98 & 1.00 & 1.00 & -- & 1.00 & 1.00 & 0.94 & 0.86\rlap{$^*$} \\
fitness & 50 & 0.97 & 0.96 & 0.96 & 1.00 & 1.00 & 1.00 & 1.00 & 1.00 & -- & 1.00 & 1.00 & 0.92 & 0.94 \\
bankmarketing & 50 & 0.94 & 0.94 & 0.94 & 0.96 & 0.98 & 1.00 & 0.98 & 0.98 & -- & 0.96 & 0.94 & 0.64\rlap{$^*$} & 0.98 \\
covertype & 50 & 0.95 & 0.98 & 0.98 & 0.98 & 0.98 & 0.98 & 1.00 & 0.98 & -- & 1.00 & 0.98 & 0.70\rlap{$^*$} & 0.88\rlap{$^*$} \\
diabetes130 & 100 & 0.94 & 0.96 & 0.96 & 1.00 & 1.00 & 0.98 & 0.98 & 1.00 & -- & 1.00 & 1.00 & 0.88\rlap{$^*$} & 0.92 \\
electricity & 50 & 0.94 & 0.98 & 0.98 & 1.00 & 1.00 & 1.00 & 1.00 & 1.00 & -- & 1.00 & 1.00 & 0.84\rlap{$^*$} & 0.96 \\
ilpd & 50 & 0.95 & 0.98 & 1.00 & 0.98 & 0.98 & 1.00 & 0.98 & 1.00 & -- & 0.98 & 1.00 & 0.76\rlap{$^*$} & 0.98 \\
wilt & 50 & 0.96 & 0.94 & 1.00 & 0.96 & 1.00 & 0.98 & 1.00 & 1.00 & -- & 1.00 & 1.00 & 0.96 & 0.98 \\
\bottomrule
\end{tabular}
\end{table}

\begin{table}[t]
\caption{As \cref{tab:unseen-tables}, for the wider tables, with the methods read in the limit.}
\label{tab:wide-tables}
\centering
\scriptsize
\setlength{\tabcolsep}{3.4pt}
\begin{tabular}{@{}lrcccccccccc@{}}
\toprule
Table & $n$ & ref. & LA (3.5) & + LB & LA (Kumo-L) & + LB & EpICL & $V_n$ (3.5) & $V_n$ (Kumo-L) & NUTS & Bootstr. \\
\midrule
\multicolumn{12}{@{}l}{\emph{Regression}} \\
cars & 50 & 0.94 & 0.82\rlap{$^*$} & 0.94 & 0.78\rlap{$^*$} & 0.96 & 0.80\rlap{$^*$} & 1.00 & 0.96 & 1.00 & 0.50\rlap{$^*$} \\
cpuact & 50 & 0.93 & 0.26\rlap{$^*$} & 0.40\rlap{$^*$} & 0.26\rlap{$^*$} & 0.38\rlap{$^*$} & 0.28\rlap{$^*$} & 0.46\rlap{$^*$} & 0.48\rlap{$^*$} & 1.00 & 0.26\rlap{$^*$} \\
elevators & 50 & 0.93 & 0.80\rlap{$^*$} & 0.96 & 0.88 & 0.94 & 0.88 & 1.00 & 1.00 & 0.92 & 0.84\rlap{$^*$} \\
fifa & 50 & 0.93 & 0.70\rlap{$^*$} & 0.82\rlap{$^*$} & 0.74\rlap{$^*$} & 0.82\rlap{$^*$} & 0.76\rlap{$^*$} & 0.88 & 0.82\rlap{$^*$} & 0.94 & 0.66\rlap{$^*$} \\
house16h & 50 & 0.93 & 0.70\rlap{$^*$} & 0.94 & 0.78\rlap{$^*$} & 0.94 & 0.82\rlap{$^*$} & 0.98 & 0.94 & 0.88 & 0.70\rlap{$^*$} \\
housesales & 100 & 0.93 & 0.86\rlap{$^*$} & 0.98 & 0.88 & 1.00 & 0.98 & 1.00 & 1.00 & 1.00 & 0.76\rlap{$^*$} \\
miami & 50 & 0.93 & 0.72\rlap{$^*$} & 0.92 & 0.72\rlap{$^*$} & 0.90 & 0.74\rlap{$^*$} & 0.98 & 0.96 & 0.98 & 0.68\rlap{$^*$} \\
pol & 100 & 0.92 & 0.56\rlap{$^*$} & 0.66\rlap{$^*$} & 0.52\rlap{$^*$} & 0.68\rlap{$^*$} & 0.62\rlap{$^*$} & 0.92 & 0.84\rlap{$^*$} & 0.98 & 0.54\rlap{$^*$} \\
sarcos & 50 & 0.93 & 0.72\rlap{$^*$} & 0.98 & 0.72\rlap{$^*$} & 0.98 & 0.78\rlap{$^*$} & 1.00 & 1.00 & 1.00 & 0.70\rlap{$^*$} \\
videotranscoding & 200 & 0.93 & 0.78\rlap{$^*$} & 0.80\rlap{$^*$} & 0.76\rlap{$^*$} & 0.84\rlap{$^*$} & 0.80\rlap{$^*$} & 1.00 & 0.94 & 0.92 & 0.70\rlap{$^*$} \\
\multicolumn{12}{@{}l}{\emph{Binary}} \\
airline & 100 & 0.94 & 0.90 & 0.98 & 0.92 & 0.98 & -- & 1.00 & 0.98 & 0.92 & 0.90 \\
churn & 200 & 0.95 & 0.96 & 0.96 & 0.96 & 0.98 & -- & 0.96 & 1.00 & 0.80\rlap{$^*$} & 0.86\rlap{$^*$} \\
creditdefault & 100 & 0.95 & 1.00 & 1.00 & 1.00 & 1.00 & -- & 1.00 & 1.00 & 0.38\rlap{$^*$} & 0.88\rlap{$^*$} \\
eyemovements & 50 & 0.94 & 1.00 & 1.00 & 1.00 & 1.00 & -- & 1.00 & 1.00 & 0.56\rlap{$^*$} & 1.00 \\
hazelnut & 100 & 0.95 & 0.94 & 0.94 & 0.92 & 0.94 & -- & 1.00 & 1.00 & 0.48\rlap{$^*$} & 0.96 \\
heloc & 50 & 0.95 & 1.00 & 1.00 & 1.00 & 1.00 & -- & 1.00 & 1.00 & 0.64\rlap{$^*$} & 0.98 \\
higgs & 100 & 0.94 & 0.98 & 1.00 & 1.00 & 1.00 & -- & 1.00 & 1.00 & 0.44\rlap{$^*$} & 0.86\rlap{$^*$} \\
jm1 & 100 & 0.95 & 1.00 & 1.00 & 1.00 & 1.00 & -- & 1.00 & 1.00 & 0.92 & 0.98 \\
kc1 & 200 & 0.96 & 1.00 & 1.00 & 1.00 & 1.00 & -- & 1.00 & 1.00 & 0.86\rlap{$^*$} & 0.86\rlap{$^*$} \\
kc2 & 50 & 0.95 & 1.00 & 1.00 & 1.00 & 1.00 & -- & 1.00 & 1.00 & 0.92 & 0.98 \\
numerai & 50 & 0.95 & 1.00 & 1.00 & 1.00 & 1.00 & -- & 1.00 & 1.00 & 0.72\rlap{$^*$} & 1.00 \\
pc1 & 100 & 0.95 & 1.00 & 1.00 & 1.00 & 1.00 & -- & 1.00 & 1.00 & 0.60\rlap{$^*$} & 0.96 \\
\bottomrule
\end{tabular}
\end{table}

%% file: sections_v2/tab_setups_main.tex
\begin{table}[t]
\caption{\Rate\ per setup of the benchmark of \citet{ng2026tabmgp}, each method at its horizon as in \cref{tab:main,tab:main-syn}. $n$: observed rows, $d$: covariates, ref.: the \Rate\ of the reference posterior in the limit. A star marks a \Rate\ more than 0.05 below ref. LA: look-ahead, + LB: with the look-back, on the network named above. Rollout: on TabPFN~3.5. 100 repetitions per setup.}
\label{tab:setup-rate}
\centering
\scriptsize
\setlength{\tabcolsep}{3pt}
\begin{tabular}{@{}lrrc@{\hskip 8pt}ccccccccccccccc@{}}
\toprule
 &  &  &  & \multicolumn{2}{c}{TabPFN~3.5} & \multicolumn{2}{c}{Kumo-L} & 3.5 & & & & \multicolumn{2}{c}{TabPFN~3.5} & \multicolumn{2}{c}{Kumo-L} & & & \\
Setup & $n$ & $d$ & ref. & LA & + LB & LA & + LB & Rollout & Buffer & FlowMGP & EpICL & $U_n$ & $V_n$ & $U_n$ & $V_n$ & NUTS & NIG & Bootstr. \\
\midrule
\multicolumn{19}{@{}l}{\emph{Regression, real}} \\
quake & 50 & 3 & 0.93 & 0.98 & 1.00 & 0.99 & 1.00 & 1.00 & 1.00 & 1.00 & 0.97 & 1.00 & 1.00 & 0.99 & 1.00 & 0.96 & 0.96 & 0.94 \\
airfoil & 50 & 5 & 0.92 & 0.92 & 0.99 & 0.89 & 1.00 & 0.91 & 0.96 & 0.98 & 0.93 & 1.00 & 1.00 & 0.94 & 1.00 & 1.00 & 0.93 & 0.90 \\
kin8nm & 50 & 8 & 0.91 & 0.91 & 0.99 & 0.96 & 0.99 & 0.87 & 0.89 & 0.84\rlap{$^*$} & 0.91 & 1.00 & 1.00 & 1.00 & 0.98 & 1.00 & 0.81\rlap{$^*$} & 0.76\rlap{$^*$} \\
concrete & 100 & 8 & 0.92 & 0.90 & 0.94 & 0.89 & 0.95 & 0.80\rlap{$^*$} & 0.81\rlap{$^*$} & 0.83\rlap{$^*$} & 0.87 & 0.96 & 0.98 & 0.89 & 0.97 & 0.97 & 0.87 & 0.87 \\
energy & 50 & 8 & 0.93 & 0.87\rlap{$^*$} & 0.95 & 0.88 & 0.94 & 0.89 & 0.93 & 0.96 & 0.90 & 0.97 & 1.00 & 0.88 & 1.00 & 1.00 & 0.98 & 0.87\rlap{$^*$} \\
grid & 50 & 12 & 0.91 & 0.83\rlap{$^*$} & 0.98 & 0.87 & 0.98 & 0.80\rlap{$^*$} & 0.90 & 0.92 & 0.92 & 1.00 & 1.00 & 0.99 & 1.00 & 1.00 & 0.87 & 0.74\rlap{$^*$} \\
abalone & 20 & 8 & 0.88 & 0.80\rlap{$^*$} & 0.97 & 0.79\rlap{$^*$} & 0.95 & 0.86 & 0.89 & 0.91 & 0.83 & 0.99 & 0.99 & 0.97 & 0.99 & 0.93 & 0.73\rlap{$^*$} & 0.59\rlap{$^*$} \\
fish & 50 & 6 & 0.92 & 0.86\rlap{$^*$} & 0.98 & 0.87 & 0.98 & 0.87 & 0.89 & 0.87 & 0.95 & 1.00 & 1.00 & 1.00 & 0.99 & 1.00 & 0.85\rlap{$^*$} & 0.78\rlap{$^*$} \\
auction & 50 & 7 & 0.92 & 0.91 & 0.95 & 0.90 & 0.98 & 0.88 & 0.98 & 0.97 & 0.88 & 0.96 & 1.00 & 0.92 & 1.00 & 1.00 & 0.96 & 0.87 \\
\multicolumn{19}{@{}l}{\emph{Regression, synthetic}} \\
N(0,1) & 20 & 10 & 0.88 & 0.78\rlap{$^*$} & 1.00 & 0.77\rlap{$^*$} & 1.00 & 0.94 & 0.98 & 0.95 & 0.95 & 0.98 & 1.00 & 0.91 & 1.00 & 1.00 & 0.93 & 0.56\rlap{$^*$} \\
s1 & 20 & 10 & 0.85 & 0.84 & 1.00 & 0.74\rlap{$^*$} & 1.00 & 0.97 & 0.99 & 0.99 & 0.96 & 1.00 & 1.00 & 0.92 & 1.00 & 1.00 & 0.99 & 0.57\rlap{$^*$} \\
s2 & 20 & 10 & 0.85 & 0.89 & 1.00 & 0.81 & 1.00 & 0.98 & 1.00 & 0.97 & 0.96 & 1.00 & 1.00 & 0.91 & 1.00 & 1.00 & 0.99 & 0.59\rlap{$^*$} \\
s3 & 20 & 10 & 0.83 & 0.92 & 1.00 & 0.81 & 1.00 & 0.99 & 1.00 & 0.97 & 0.96 & 1.00 & 1.00 & 0.91 & 1.00 & 1.00 & 1.00 & 0.63\rlap{$^*$} \\
t5 & 20 & 10 & 0.86 & 0.84 & 0.97 & 0.81 & 0.98 & 0.92 & 0.94 & 0.92 & 0.96 & 0.99 & 0.99 & 0.95 & 0.99 & 0.99 & 0.88 & 0.62\rlap{$^*$} \\
t4 & 20 & 10 & 0.87 & 0.84 & 0.99 & 0.80\rlap{$^*$} & 0.99 & 0.93 & 0.95 & 0.94 & 0.98 & 0.98 & 1.00 & 0.94 & 1.00 & 0.99 & 0.88 & 0.63\rlap{$^*$} \\
t3 & 20 & 10 & 0.87 & 0.90 & 0.98 & 0.82 & 1.00 & 0.93 & 0.95 & 0.91 & 0.97 & 0.98 & 1.00 & 0.96 & 1.00 & 0.99 & 0.84 & 0.62\rlap{$^*$} \\
\multicolumn{19}{@{}l}{\emph{Binary, real}} \\
blood & 50 & 4 & 0.92 & 0.79\rlap{$^*$} & 0.94 & 0.83\rlap{$^*$} & 0.91 & 0.86\rlap{$^*$} & 0.85\rlap{$^*$} & 0.94 & -- & 0.86\rlap{$^*$} & 0.90 & 0.84\rlap{$^*$} & 0.86\rlap{$^*$} & 0.97 & -- & 0.99 \\
phoneme & 50 & 5 & 0.90 & 0.97 & 0.99 & 0.95 & 0.96 & 0.97 & 0.99 & 0.97 & -- & 0.99 & 1.00 & 0.97 & 0.98 & 0.91 & -- & 0.96 \\
skin & 50 & 3 & 0.86 & 1.00 & 1.00 & 1.00 & 1.00 & 1.00 & 1.00 & 1.00 & -- & 1.00 & 1.00 & 1.00 & 1.00 & 1.00 & -- & 1.00 \\
rice & 100 & 7 & 0.90 & 0.98 & 0.99 & 1.00 & 1.00 & 0.99 & 1.00 & 1.00 & -- & 1.00 & 1.00 & 1.00 & 1.00 & 0.80\rlap{$^*$} & -- & 0.92 \\
mozilla & 100 & 5 & 0.91 & 0.99 & 0.99 & 0.99 & 0.99 & 0.98 & 0.98 & 0.99 & -- & 0.99 & 0.99 & 0.99 & 0.99 & 0.96 & -- & 0.99 \\
telescope & 50 & 10 & 0.89 & 0.99 & 0.99 & 0.98 & 0.98 & 1.00 & 1.00 & 1.00 & -- & 1.00 & 1.00 & 1.00 & 1.00 & 0.82\rlap{$^*$} & -- & 1.00 \\
sepsis & 100 & 3 & 0.80 & 0.65\rlap{$^*$} & 0.98 & 0.59\rlap{$^*$} & 0.93 & 0.94 & 0.93 & 0.96 & -- & 0.60\rlap{$^*$} & 0.58\rlap{$^*$} & 0.59\rlap{$^*$} & 0.69\rlap{$^*$} & 1.00 & -- & 1.00 \\
banknote & 100 & 4 & 0.90 & 1.00 & 1.00 & 1.00 & 1.00 & 1.00 & 1.00 & 1.00 & -- & 1.00 & 1.00 & 1.00 & 1.00 & 1.00 & -- & 1.00 \\
\multicolumn{19}{@{}l}{\emph{Binary, synthetic}} \\
logistic & 100 & 10 & 0.89 & 0.91 & 0.92 & 0.90 & 0.92 & 0.97 & 0.95 & 0.91 & -- & 1.00 & 0.86 & 1.00 & 0.92 & 0.69\rlap{$^*$} & -- & 0.82\rlap{$^*$} \\
GMM(0) & 100 & 10 & 0.91 & 0.79\rlap{$^*$} & 0.79\rlap{$^*$} & 0.75\rlap{$^*$} & 0.78\rlap{$^*$} & 0.96 & 0.90 & 0.83\rlap{$^*$} & -- & 1.00 & 0.63\rlap{$^*$} & 1.00 & 0.86 & 0.65\rlap{$^*$} & -- & 0.90 \\
GMM($-$1) & 100 & 10 & 0.85 & 0.93 & 0.93 & 0.90 & 0.92 & 0.94 & 0.96 & 0.92 & -- & 1.00 & 0.87 & 1.00 & 0.94 & 0.71\rlap{$^*$} & -- & 0.87 \\
GMM($-$2) & 100 & 10 & 0.88 & 0.95 & 0.95 & 0.94 & 0.96 & 0.94 & 0.91 & 0.87 & -- & 1.00 & 1.00 & 1.00 & 0.94 & 0.78\rlap{$^*$} & -- & 0.83 \\
\bottomrule
\end{tabular}
\end{table}

\begin{table}[t]
\caption{\Size\ per setup, relative to the reference posterior's in the limit (1 is the right width). Methods, horizons and setups as in \cref{tab:setup-rate}.}
\label{tab:setup-size}
\centering
\scriptsize
\setlength{\tabcolsep}{3pt}
\begin{tabular}{@{}l@{\hskip 8pt}ccccccccccccccc@{}}
\toprule
 & \multicolumn{2}{c}{TabPFN~3.5} & \multicolumn{2}{c}{Kumo-L} & 3.5 & & & & \multicolumn{2}{c}{TabPFN~3.5} & \multicolumn{2}{c}{Kumo-L} & & & \\
Setup & LA & + LB & LA & + LB & Rollout & Buffer & FlowMGP & EpICL & $U_n$ & $V_n$ & $U_n$ & $V_n$ & NUTS & NIG & Bootstr. \\
\midrule
\multicolumn{16}{@{}l}{\emph{Regression, real}} \\
quake & 0.53 & 0.66 & 0.64 & 0.97 & 0.47 & 0.47 & 0.32 & 0.56 & 2.93 & 1.63 & 2.41 & 1.09 & 0.91 & 0.82 & 0.70 \\
airfoil & 0.86 & 1.55 & 0.82 & 1.30 & 0.78 & 0.83 & 0.92 & 0.81 & 2.16 & 3.06 & 0.91 & 2.34 & 1.64 & 0.85 & 0.77 \\
kin8nm & 0.89 & 1.38 & 0.91 & 1.35 & 0.78 & 0.71 & 0.73 & 0.91 & 7.61 & 3.54 & 6.17 & 1.45 & 1.67 & 0.82 & 0.72 \\
concrete & 0.78 & 1.02 & 0.81 & 1.02 & 0.64 & 0.65 & 0.71 & 0.79 & 1.19 & 1.67 & 0.80 & 1.45 & 1.51 & 0.74 & 0.79 \\
energy & 0.85 & 1.04 & 0.85 & 1.03 & 0.77 & 1.10 & 1.04 & 0.84 & 1.21 & 3.20 & 0.84 & 3.21 & 12.16 & 1.41 & 0.83 \\
grid & 0.80 & 1.77 & 0.81 & 1.66 & 0.77 & 0.75 & 0.82 & 0.91 & 4.37 & 3.57 & 1.67 & 2.03 & 2.72 & 0.83 & 0.70 \\
abalone & 0.53 & 0.80 & 0.54 & 0.97 & 0.60 & 0.56 & 0.48 & 0.54 & 1.87 & 1.36 & 1.18 & 1.17 & 1.36 & 0.58 & 0.50 \\
fish & 0.75 & 1.19 & 0.74 & 1.35 & 0.69 & 0.67 & 0.69 & 0.78 & 2.93 & 2.21 & 1.51 & 1.66 & 1.72 & 0.71 & 0.70 \\
auction & 0.73 & 0.93 & 0.69 & 0.87 & 0.66 & 1.18 & 1.06 & 0.65 & 1.08 & 1.91 & 0.73 & 1.53 & 2.86 & 0.93 & 0.63 \\
\multicolumn{16}{@{}l}{\emph{Regression, synthetic}} \\
N(0,1) & 0.74 & 2.28 & 0.68 & 2.38 & 0.82 & 0.97 & 0.91 & 1.36 & 2.51 & 3.47 & 1.31 & 2.83 & 5.91 & 0.99 & 0.44 \\
s1 & 0.95 & 4.27 & 0.63 & 3.89 & 1.12 & 1.64 & 1.92 & 1.43 & 2.83 & 6.05 & 1.05 & 5.30 & 13.89 & 1.83 & 0.44 \\
s2 & 0.97 & 5.15 & 0.60 & 4.32 & 1.24 & 1.91 & 2.51 & 1.44 & 3.25 & 7.91 & 0.88 & 6.19 & 18.72 & 2.29 & 0.43 \\
s3 & 1.02 & 5.42 & 0.58 & 4.58 & 1.22 & 2.05 & 2.74 & 1.35 & 3.42 & 8.09 & 0.81 & 6.50 & 20.18 & 2.46 & 0.41 \\
t5 & 0.68 & 1.67 & 0.66 & 1.87 & 0.75 & 0.75 & 0.62 & 1.32 & 2.65 & 2.61 & 1.39 & 2.17 & 3.88 & 0.82 & 0.43 \\
t4 & 0.70 & 1.58 & 0.65 & 1.70 & 0.70 & 0.67 & 0.55 & 1.18 & 2.38 & 2.43 & 1.30 & 1.83 & 3.37 & 0.73 & 0.42 \\
t3 & 0.61 & 1.34 & 0.58 & 1.45 & 0.65 & 0.56 & 0.46 & 1.02 & 2.21 & 1.93 & 1.20 & 1.57 & 2.81 & 0.66 & 0.40 \\
\multicolumn{16}{@{}l}{\emph{Binary, real}} \\
blood & 0.22 & 0.30 & 0.25 & 0.34 & 0.28 & 0.28 & 0.39 & -- & 0.30 & 0.27 & 0.41 & 0.36 & 0.58 & -- & 0.66 \\
phoneme & 0.31 & 0.38 & 0.35 & 0.38 & 0.54 & 0.49 & 0.47 & -- & 0.54 & 0.49 & 0.52 & 0.48 & 0.78 & -- & 0.72 \\
skin & 0.21 & 0.18 & 0.22 & 0.17 & 0.23 & 0.22 & 0.22 & -- & 0.23 & 0.22 & 0.23 & 0.22 & 0.23 & -- & 0.28 \\
rice & 0.15 & 0.18 & 0.28 & 0.35 & 0.66 & 0.86 & 0.96 & -- & 0.31 & 0.22 & 0.47 & 0.36 & 0.82 & -- & 1.00 \\
mozilla & 0.28 & 0.28 & 0.27 & 0.27 & 0.40 & 0.32 & 0.39 & -- & 0.35 & 0.28 & 0.38 & 0.31 & 0.35 & -- & 0.55 \\
telescope & 0.21 & 0.21 & 0.24 & 0.23 & 0.46 & 0.38 & 0.27 & -- & 0.35 & 0.23 & 0.42 & 0.25 & 0.52 & -- & 0.71 \\
sepsis & 0.02 & 0.04 & 0.01 & 0.03 & 0.03 & 0.02 & 0.02 & -- & 0.02 & 0.02 & 0.01 & 0.02 & 0.09 & -- & 0.08 \\
banknote & 0.60 & 0.47 & 0.61 & 0.52 & 0.51 & 0.51 & 0.51 & -- & 0.62 & 0.44 & 0.64 & 0.44 & 0.60 & -- & 0.65 \\
\multicolumn{16}{@{}l}{\emph{Binary, synthetic}} \\
logistic & 0.35 & 0.36 & 0.32 & 0.35 & 0.70 & 0.35 & 0.32 & -- & 1.21 & 0.46 & 1.39 & 0.39 & 0.76 & -- & 0.80 \\
GMM(0) & 0.20 & 0.20 & 0.18 & 0.20 & 0.49 & 0.19 & 0.17 & -- & 0.75 & 0.24 & 0.89 & 0.23 & 0.51 & -- & 0.64 \\
GMM($-$1) & 0.43 & 0.44 & 0.38 & 0.41 & 0.75 & 0.43 & 0.38 & -- & 1.52 & 0.57 & 1.69 & 0.48 & 0.85 & -- & 0.95 \\
GMM($-$2) & 0.48 & 0.50 & 0.42 & 0.47 & 0.75 & 0.48 & 0.44 & -- & 1.60 & 0.70 & 1.90 & 0.53 & 0.84 & -- & 0.90 \\
\bottomrule
\end{tabular}
\end{table}

\begin{table}[t]
\caption{\ES\ per setup, relative to the Bayesian bootstrap's in the limit (ratio of the means over the 100 repetitions, lower is better). Methods, horizons and setups as in \cref{tab:setup-rate}.}
\label{tab:setup-es}
\centering
\scriptsize
\setlength{\tabcolsep}{3pt}
\begin{tabular}{@{}l@{\hskip 8pt}ccccccccccccccc@{}}
\toprule
 & \multicolumn{2}{c}{TabPFN~3.5} & \multicolumn{2}{c}{Kumo-L} & 3.5 & & & & \multicolumn{2}{c}{TabPFN~3.5} & \multicolumn{2}{c}{Kumo-L} & & & \\
Setup & LA & + LB & LA & + LB & Rollout & Buffer & FlowMGP & EpICL & $U_n$ & $V_n$ & $U_n$ & $V_n$ & NUTS & NIG & Bootstr. \\
\midrule
\multicolumn{16}{@{}l}{\emph{Regression, real}} \\
quake & 0.61 & 0.63 & 0.71 & 0.74 & 0.60 & 0.58 & 0.54 & 0.79 & 0.89 & 0.76 & 0.86 & 0.77 & 0.99 & 1.00 & 1 \\
airfoil & 1.01 & 1.03 & 1.01 & 1.02 & 1.00 & 0.99 & 0.98 & 0.99 & 1.10 & 1.12 & 1.01 & 1.07 & 1.03 & 1.00 & 1 \\
kin8nm & 0.93 & 0.95 & 0.90 & 0.91 & 0.92 & 0.88 & 0.89 & 0.93 & 1.20 & 1.05 & 1.07 & 0.92 & 0.99 & 0.99 & 1 \\
concrete & 1.01 & 1.01 & 1.01 & 1.01 & 1.00 & 1.00 & 0.99 & 1.00 & 1.02 & 1.03 & 1.01 & 1.02 & 0.98 & 0.98 & 1 \\
energy & 1.00 & 1.00 & 0.99 & 0.99 & 1.00 & 1.02 & 0.99 & 0.99 & 1.00 & 1.10 & 0.99 & 1.10 & 1.65 & 1.00 & 1 \\
grid & 1.00 & 1.02 & 0.97 & 1.00 & 0.98 & 0.92 & 0.91 & 0.97 & 1.16 & 1.13 & 1.00 & 1.02 & 1.07 & 1.00 & 1 \\
abalone & 0.75 & 0.75 & 0.85 & 0.83 & 0.71 & 0.71 & 0.65 & 0.80 & 0.78 & 0.74 & 0.81 & 0.82 & 0.98 & 0.98 & 1 \\
fish & 0.96 & 0.97 & 0.99 & 0.99 & 0.95 & 0.93 & 0.91 & 0.93 & 1.05 & 1.03 & 1.00 & 1.01 & 1.03 & 1.02 & 1 \\
auction & 0.99 & 0.99 & 0.98 & 0.97 & 0.98 & 1.14 & 1.02 & 0.97 & 1.00 & 1.03 & 0.98 & 1.00 & 1.12 & 0.97 & 1 \\
\multicolumn{16}{@{}l}{\emph{Regression, synthetic}} \\
N(0,1) & 0.93 & 0.97 & 0.94 & 0.99 & 0.90 & 0.83 & 0.89 & 0.92 & 1.02 & 1.03 & 0.95 & 1.00 & 1.22 & 0.95 & 1 \\
s1 & 0.97 & 1.12 & 0.96 & 1.10 & 0.93 & 0.96 & 1.23 & 0.95 & 1.09 & 1.23 & 0.98 & 1.16 & 1.65 & 0.97 & 1 \\
s2 & 0.99 & 1.23 & 0.97 & 1.16 & 0.95 & 1.05 & 1.47 & 0.96 & 1.14 & 1.39 & 0.98 & 1.28 & 1.93 & 1.03 & 1 \\
s3 & 1.00 & 1.29 & 0.98 & 1.21 & 0.96 & 1.10 & 1.59 & 0.97 & 1.18 & 1.44 & 1.00 & 1.35 & 2.08 & 1.07 & 1 \\
t5 & 0.90 & 0.92 & 0.91 & 0.94 & 0.87 & 0.78 & 0.78 & 0.83 & 0.97 & 0.96 & 0.91 & 0.94 & 1.11 & 0.97 & 1 \\
t4 & 0.90 & 0.91 & 0.89 & 0.91 & 0.85 & 0.75 & 0.74 & 0.83 & 0.95 & 0.94 & 0.89 & 0.90 & 1.10 & 0.97 & 1 \\
t3 & 0.88 & 0.88 & 0.88 & 0.89 & 0.83 & 0.70 & 0.69 & 0.76 & 0.93 & 0.91 & 0.86 & 0.90 & 1.08 & 0.97 & 1 \\
\multicolumn{16}{@{}l}{\emph{Binary, real}} \\
blood & 0.45 & 0.46 & 0.53 & 0.50 & 0.52 & 0.52 & 0.56 & -- & 0.48 & 0.46 & 0.57 & 0.52 & 0.92 & -- & 1 \\
phoneme & 0.57 & 0.53 & 0.68 & 0.58 & 0.76 & 0.63 & 0.63 & -- & 0.56 & 0.52 & 0.66 & 0.61 & 1.06 & -- & 1 \\
skin & 0.92 & 1.00 & 0.93 & 1.05 & 0.95 & 0.96 & 0.96 & -- & 0.94 & 1.06 & 0.94 & 1.02 & 0.97 & -- & 1 \\
rice & 0.19 & 0.20 & 0.25 & 0.23 & 0.61 & 0.42 & 0.59 & -- & 0.23 & 0.22 & 0.31 & 0.18 & 0.83 & -- & 1 \\
mozilla & 0.55 & 0.55 & 0.49 & 0.49 & 0.83 & 0.52 & 0.62 & -- & 0.56 & 0.47 & 0.52 & 0.48 & 0.96 & -- & 1 \\
telescope & 0.44 & 0.42 & 0.48 & 0.44 & 0.71 & 0.54 & 0.44 & -- & 0.43 & 0.34 & 0.49 & 0.39 & 1.15 & -- & 1 \\
sepsis & 0.59 & 0.45 & 0.63 & 0.45 & 0.51 & 0.51 & 0.47 & -- & 0.64 & 0.66 & 0.68 & 0.63 & 1.06 & -- & 1 \\
banknote & 0.93 & 0.86 & 0.94 & 0.87 & 0.94 & 0.93 & 0.93 & -- & 0.95 & 0.98 & 0.96 & 0.94 & 1.01 & -- & 1 \\
\multicolumn{16}{@{}l}{\emph{Binary, synthetic}} \\
logistic & 0.50 & 0.50 & 0.49 & 0.49 & 0.77 & 0.47 & 0.46 & -- & 0.61 & 0.60 & 0.59 & 0.48 & 1.00 & -- & 1 \\
GMM(0) & 0.40 & 0.40 & 0.40 & 0.40 & 0.76 & 0.34 & 0.34 & -- & 0.49 & 0.52 & 0.48 & 0.38 & 0.98 & -- & 1 \\
GMM($-$1) & 0.54 & 0.54 & 0.52 & 0.52 & 0.78 & 0.49 & 0.49 & -- & 0.66 & 0.65 & 0.63 & 0.50 & 0.99 & -- & 1 \\
GMM($-$2) & 0.61 & 0.61 & 0.60 & 0.60 & 0.80 & 0.61 & 0.61 & -- & 0.75 & 0.69 & 0.75 & 0.59 & 1.00 & -- & 1 \\
\bottomrule
\end{tabular}
\end{table}

%% file: sections_v2/tab_paired.tex
\begin{table}[t]
\caption{Paired comparisons on the main benchmark, first method against second. \emph{ref?}: setups that reach the reference (first\,$|$\,second). $\Delta$\Rate: difference of the mean \Rate. \ES: ratio, below 1 where the first is better. Brackets: 90\,\% intervals over the repetitions, gray where they contain no difference.}
\label{tab:paired}
\centering
\scriptsize
\setlength{\tabcolsep}{4pt}
\begin{tabular}{@{}l@{\hskip 10pt}ccc@{\hskip 14pt}ccc@{}}
\toprule
\multicolumn{7}{@{}l}{\textbf{Real tables}} \\[2pt]
 & \multicolumn{3}{c@{\hskip 14pt}}{Binary (8 setups)} & \multicolumn{3}{c}{Regression (9 setups)} \\
\cmidrule(r{14pt}){2-4}\cmidrule{5-7}
 & \emph{ref?} & $\Delta$\Rate & \ES & \emph{ref?} & $\Delta$\Rate & \ES \\
\midrule
\multicolumn{7}{@{}l}{\emph{Look-ahead + look-back on TabPFN~3.5, against}} \\
\quad Look-ahead (3.5) & 8\,$|$\,6 & $+0.06$ {\tiny$[+0.05,\,+0.08]$} & 0.964 {\tiny$[0.950,\,0.980]$} & 9\,$|$\,5 & $+0.09$ {\tiny$[+0.07,\,+0.10]$} & 1.010 {\tiny$[1.005,\,1.014]$} \\
\quad Rollout (3.5) & 8\,$|$\,7 & $+0.02$ {\tiny$[+0.01,\,+0.03]$} & 0.717 {\tiny$[0.701,\,0.735]$} & 9\,$|$\,7 & $+0.10$ {\tiny$[+0.08,\,+0.11]$} & 1.027 {\tiny$[1.020,\,1.034]$} \\
\quad Buffer & 8\,$|$\,7 & $+0.02$ {\tiny$[+0.01,\,+0.03]$} & 0.841 {\tiny$[0.823,\,0.861]$} & 9\,$|$\,8 & $+0.06$ {\tiny$[+0.04,\,+0.07]$} & 1.029 {\tiny$[1.018,\,1.040]$} \\
\quad FlowMGP & 8\,$|$\,8 & \textcolor{.!55}{$0.00$ {\tiny$[-0.01,\,+0.01]$}} & 0.812 {\tiny$[0.792,\,0.835]$} & 9\,$|$\,7 & $+0.05$ {\tiny$[+0.04,\,+0.07]$} & 1.066 {\tiny$[1.054,\,1.077]$} \\
\quad EpICL & -- & -- & -- & 9\,$|$\,9 & $+0.07$ {\tiny$[+0.05,\,+0.08]$} & 0.989 {\tiny$[0.980,\,0.998]$} \\
\quad $V_n$ (3.5) & 8\,$|$\,7 & $+0.05$ {\tiny$[+0.04,\,+0.06]$} & 0.967 {\tiny$[0.946,\,0.988]$} & 9\,$|$\,9 & $-0.02$ {\tiny$[-0.03,\,-0.02]$} & 0.928 {\tiny$[0.922,\,0.934]$} \\
\quad NUTS & 8\,$|$\,6 & $+0.05$ {\tiny$[+0.04,\,+0.07]$} & 0.513 {\tiny$[0.499,\,0.528]$} & 9\,$|$\,9 & \textcolor{.!55}{$-0.01$ {\tiny$[-0.02,\,0.00]$}} & 0.850 {\tiny$[0.841,\,0.858]$} \\
\addlinespace[3pt]
\multicolumn{7}{@{}l}{\emph{Look-ahead + look-back on Kumo-L, against}} \\
\quad Look-ahead (Kumo-L) & 8\,$|$\,6 & $+0.05$ {\tiny$[+0.04,\,+0.07]$} & 0.916 {\tiny$[0.904,\,0.929]$} & 9\,$|$\,8 & $+0.08$ {\tiny$[+0.07,\,+0.10]$} & 1.006 {\tiny$[1.003,\,1.011]$} \\
\quad Rollout (3.5) & 8\,$|$\,7 & \textcolor{.!55}{$0.00$ {\tiny$[-0.01,\,+0.01]$}} & 0.743 {\tiny$[0.727,\,0.760]$} & 9\,$|$\,7 & $+0.10$ {\tiny$[+0.08,\,+0.12]$} & 1.047 {\tiny$[1.039,\,1.056]$} \\
\quad Buffer & 8\,$|$\,7 & \textcolor{.!55}{$0.00$ {\tiny$[-0.01,\,+0.01]$}} & 0.872 {\tiny$[0.855,\,0.891]$} & 9\,$|$\,8 & $+0.06$ {\tiny$[+0.04,\,+0.07]$} & 1.049 {\tiny$[1.038,\,1.060]$} \\
\quad FlowMGP & 8\,$|$\,8 & \textcolor{.!55}{$-0.01$ {\tiny$[-0.02,\,0.00]$}} & 0.841 {\tiny$[0.820,\,0.864]$} & 9\,$|$\,7 & $+0.05$ {\tiny$[+0.04,\,+0.07]$} & 1.087 {\tiny$[1.075,\,1.098]$} \\
\quad EpICL & -- & -- & -- & 9\,$|$\,9 & $+0.07$ {\tiny$[+0.05,\,+0.08]$} & 1.008 {\tiny$[1.002,\,1.015]$} \\
\quad $V_n$ (Kumo-L) & 8\,$|$\,6 & $+0.03$ {\tiny$[+0.02,\,+0.04]$} & \textcolor{.!55}{0.990 {\tiny$[0.976,\,1.005]$}} & 9\,$|$\,9 & $-0.02$ {\tiny$[-0.03,\,-0.01]$} & 0.971 {\tiny$[0.967,\,0.976]$} \\
\quad NUTS & 8\,$|$\,6 & $+0.04$ {\tiny$[+0.02,\,+0.05]$} & 0.531 {\tiny$[0.516,\,0.548]$} & 9\,$|$\,9 & \textcolor{.!55}{$-0.01$ {\tiny$[-0.02,\,0.00]$}} & 0.867 {\tiny$[0.859,\,0.874]$} \\
\addlinespace[3pt]
\multicolumn{7}{@{}l}{\emph{Other pairs compared in the text}} \\
\quad Look-ahead (Kumo-L) against EpICL & -- & -- & -- & 8\,$|$\,9 & \textcolor{.!55}{$-0.01$ {\tiny$[-0.03,\,0.00]$}} & \textcolor{.!55}{1.002 {\tiny$[0.995,\,1.009]$}} \\
\quad Look-ahead (3.5) against $V_n$ (3.5) & 6\,$|$\,7 & \textcolor{.!55}{$-0.01$ {\tiny$[-0.03,\,0.00]$}} & \textcolor{.!55}{1.002 {\tiny$[0.983,\,1.023]$}} & 5\,$|$\,9 & $-0.11$ {\tiny$[-0.13,\,-0.09]$} & 0.919 {\tiny$[0.912,\,0.926]$} \\
\quad Buffer against FlowMGP & 7\,$|$\,8 & $-0.01$ {\tiny$[-0.02,\,-0.01]$} & 0.965 {\tiny$[0.952,\,0.979]$} & 8\,$|$\,7 & \textcolor{.!55}{$0.00$ {\tiny$[-0.02,\,+0.01]$}} & 1.036 {\tiny$[1.027,\,1.045]$} \\
\midrule
\multicolumn{7}{@{}l}{\textbf{Synthetic setups}} \\[2pt]
 & \multicolumn{3}{c@{\hskip 14pt}}{Binary (4 setups)} & \multicolumn{3}{c}{Regression (7 setups)} \\
\cmidrule(r{14pt}){2-4}\cmidrule{5-7}
 & \emph{ref?} & $\Delta$\Rate & \ES & \emph{ref?} & $\Delta$\Rate & \ES \\
\midrule
\multicolumn{7}{@{}l}{\emph{Look-ahead + look-back on TabPFN~3.5, against}} \\
\quad Look-ahead (3.5) & 3\,$|$\,3 & \textcolor{.!55}{$0.00$ {\tiny$[0.00,\,+0.01]$}} & \textcolor{.!55}{0.998 {\tiny$[0.996,\,1.000]$}} & 7\,$|$\,6 & $+0.13$ {\tiny$[+0.11,\,+0.15]$} & 1.102 {\tiny$[1.092,\,1.114]$} \\
\quad Rollout (3.5) & 3\,$|$\,4 & $-0.05$ {\tiny$[-0.08,\,-0.03]$} & 0.653 {\tiny$[0.619,\,0.691]$} & 7\,$|$\,7 & $+0.04$ {\tiny$[+0.03,\,+0.05]$} & 1.154 {\tiny$[1.139,\,1.169]$} \\
\quad Buffer & 3\,$|$\,4 & $-0.03$ {\tiny$[-0.06,\,-0.01]$} & 1.088 {\tiny$[1.072,\,1.103]$} & 7\,$|$\,7 & $+0.02$ {\tiny$[+0.01,\,+0.03]$} & 1.192 {\tiny$[1.173,\,1.212]$} \\
\quad FlowMGP & 3\,$|$\,3 & \textcolor{.!55}{$+0.02$ {\tiny$[-0.01,\,+0.04]$}} & 1.094 {\tiny$[1.078,\,1.109]$} & 7\,$|$\,7 & $+0.04$ {\tiny$[+0.03,\,+0.05]$} & 1.034 {\tiny$[1.016,\,1.051]$} \\
\quad EpICL & -- & -- & -- & 7\,$|$\,7 & $+0.03$ {\tiny$[+0.02,\,+0.04]$} & 1.169 {\tiny$[1.153,\,1.185]$} \\
\quad $V_n$ (3.5) & 3\,$|$\,3 & $+0.06$ {\tiny$[+0.03,\,+0.08]$} & 0.830 {\tiny$[0.819,\,0.842]$} & 7\,$|$\,7 & \textcolor{.!55}{$-0.01$ {\tiny$[-0.01,\,0.00]$}} & 0.931 {\tiny$[0.925,\,0.937]$} \\
\quad NUTS & 3\,$|$\,0 & $+0.19$ {\tiny$[+0.14,\,+0.24]$} & 0.511 {\tiny$[0.486,\,0.539]$} & 7\,$|$\,7 & \textcolor{.!55}{$0.00$ {\tiny$[-0.01,\,0.00]$}} & 0.739 {\tiny$[0.732,\,0.747]$} \\
\addlinespace[3pt]
\multicolumn{7}{@{}l}{\emph{Look-ahead + look-back on Kumo-L, against}} \\
\quad Look-ahead (Kumo-L) & 3\,$|$\,3 & $+0.02$ {\tiny$[+0.01,\,+0.04]$} & \textcolor{.!55}{0.997 {\tiny$[0.994,\,1.000]$}} & 7\,$|$\,4 & $+0.20$ {\tiny$[+0.18,\,+0.23]$} & 1.096 {\tiny$[1.085,\,1.108]$} \\
\quad Rollout (3.5) & 3\,$|$\,4 & $-0.06$ {\tiny$[-0.08,\,-0.03]$} & 0.638 {\tiny$[0.606,\,0.671]$} & 7\,$|$\,7 & $+0.04$ {\tiny$[+0.03,\,+0.06]$} & 1.139 {\tiny$[1.127,\,1.151]$} \\
\quad Buffer & 3\,$|$\,4 & $-0.03$ {\tiny$[-0.06,\,-0.01]$} & 1.064 {\tiny$[1.049,\,1.079]$} & 7\,$|$\,7 & $+0.02$ {\tiny$[+0.01,\,+0.03]$} & 1.177 {\tiny$[1.159,\,1.197]$} \\
\quad FlowMGP & 3\,$|$\,3 & \textcolor{.!55}{$+0.01$ {\tiny$[-0.02,\,+0.04]$}} & 1.070 {\tiny$[1.054,\,1.086]$} & 7\,$|$\,7 & $+0.05$ {\tiny$[+0.03,\,+0.06]$} & 1.021 {\tiny$[1.003,\,1.041]$} \\
\quad EpICL & -- & -- & -- & 7\,$|$\,7 & $+0.03$ {\tiny$[+0.02,\,+0.04]$} & 1.154 {\tiny$[1.142,\,1.167]$} \\
\quad $V_n$ (Kumo-L) & 3\,$|$\,4 & \textcolor{.!55}{$-0.02$ {\tiny$[-0.04,\,0.00]$}} & 1.028 {\tiny$[1.021,\,1.036]$} & 7\,$|$\,7 & \textcolor{.!55}{$0.00$ {\tiny$[-0.01,\,0.00]$}} & 0.962 {\tiny$[0.956,\,0.968]$} \\
\quad NUTS & 3\,$|$\,0 & $+0.19$ {\tiny$[+0.14,\,+0.23]$} & 0.500 {\tiny$[0.476,\,0.527]$} & 7\,$|$\,7 & \textcolor{.!55}{$0.00$ {\tiny$[-0.01,\,+0.01]$}} & 0.730 {\tiny$[0.722,\,0.738]$} \\
\addlinespace[3pt]
\multicolumn{7}{@{}l}{\emph{Other pairs compared in the text}} \\
\quad Look-ahead (Kumo-L) against EpICL & -- & -- & -- & 4\,$|$\,7 & $-0.17$ {\tiny$[-0.19,\,-0.14]$} & 1.053 {\tiny$[1.041,\,1.065]$} \\
\quad Look-ahead (3.5) against $V_n$ (3.5) & 3\,$|$\,3 & $+0.06$ {\tiny$[+0.03,\,+0.08]$} & 0.832 {\tiny$[0.820,\,0.844]$} & 6\,$|$\,7 & $-0.14$ {\tiny$[-0.16,\,-0.12]$} & 0.844 {\tiny$[0.833,\,0.854]$} \\
\quad Buffer against FlowMGP & 4\,$|$\,3 & $+0.05$ {\tiny$[+0.03,\,+0.07]$} & \textcolor{.!55}{1.006 {\tiny$[1.000,\,1.011]$}} & 7\,$|$\,7 & $+0.02$ {\tiny$[+0.01,\,+0.03]$} & 0.867 {\tiny$[0.855,\,0.880]$} \\
\bottomrule
\end{tabular}
\end{table}

\begin{table}[t]
\caption{Setups that reach the reference, per method and group of the main benchmark. Brackets: 5\,\% and 95\,\% quantiles of the count when the repetitions are resampled. Methods and horizons as in \cref{tab:main,tab:main-syn}.}
\label{tab:paired-reach}
\centering
\scriptsize
\setlength{\tabcolsep}{6pt}
\begin{tabular}{@{}l@{\hskip 10pt}cc@{\hskip 14pt}cc@{}}
\toprule
 & \multicolumn{2}{c@{\hskip 14pt}}{Real tables} & \multicolumn{2}{c}{Synthetic setups} \\
\cmidrule(r{14pt}){2-3}\cmidrule{4-5}
 & Binary & Regression & Binary & Regression \\
\midrule
Look-ahead (3.5) & 6/8 {\tiny$[6,\,7]$} & 5/9 {\tiny$[5,\,8]$} & 3/4 {\tiny$[3,\,3]$} & 6/7 {\tiny$[4,\,7]$} \\
Look-ahead + look-back (3.5) & 8/8 {\tiny$[8,\,8]$} & 9/9 {\tiny$[9,\,9]$} & 3/4 {\tiny$[3,\,4]$} & 7/7 {\tiny$[7,\,7]$} \\
Look-ahead (Kumo-L) & 6/8 {\tiny$[6,\,7]$} & 8/9 {\tiny$[5,\,8]$} & 3/4 {\tiny$[3,\,3]$} & 4/7 {\tiny$[1,\,5]$} \\
Look-ahead + look-back (Kumo-L) & 8/8 {\tiny$[7,\,8]$} & 9/9 {\tiny$[9,\,9]$} & 3/4 {\tiny$[3,\,3]$} & 7/7 {\tiny$[7,\,7]$} \\
Rollout (3.5) & 7/8 {\tiny$[7,\,8]$} & 7/9 {\tiny$[4,\,7]$} & 4/4 {\tiny$[4,\,4]$} & 7/7 {\tiny$[7,\,7]$} \\
Buffer & 7/8 {\tiny$[7,\,8]$} & 8/9 {\tiny$[6,\,8]$} & 4/4 {\tiny$[3,\,4]$} & 7/7 {\tiny$[7,\,7]$} \\
FlowMGP & 8/8 {\tiny$[8,\,8]$} & 7/9 {\tiny$[6,\,8]$} & 3/4 {\tiny$[2,\,4]$} & 7/7 {\tiny$[7,\,7]$} \\
EpICL & -- & 9/9 {\tiny$[6,\,9]$} & -- & 7/7 {\tiny$[7,\,7]$} \\
$U_n$ (3.5) & 6/8 {\tiny$[6,\,7]$} & 9/9 {\tiny$[9,\,9]$} & 4/4 {\tiny$[4,\,4]$} & 7/7 {\tiny$[7,\,7]$} \\
$V_n$ (3.5) & 7/8 {\tiny$[6,\,7]$} & 9/9 {\tiny$[9,\,9]$} & 3/4 {\tiny$[2,\,3]$} & 7/7 {\tiny$[7,\,7]$} \\
$U_n$ (Kumo-L) & 6/8 {\tiny$[6,\,7]$} & 9/9 {\tiny$[7,\,9]$} & 4/4 {\tiny$[4,\,4]$} & 7/7 {\tiny$[7,\,7]$} \\
$V_n$ (Kumo-L) & 6/8 {\tiny$[6,\,7]$} & 9/9 {\tiny$[9,\,9]$} & 4/4 {\tiny$[3,\,4]$} & 7/7 {\tiny$[7,\,7]$} \\
NUTS & 6/8 {\tiny$[6,\,7]$} & 9/9 {\tiny$[9,\,9]$} & 0/4 {\tiny$[0,\,1]$} & 7/7 {\tiny$[7,\,7]$} \\
NIG & -- & 6/9 {\tiny$[4,\,7]$} & -- & 7/7 {\tiny$[6,\,7]$} \\
Bayesian bootstrap & 8/8 {\tiny$[8,\,8]$} & 4/9 {\tiny$[2,\,5]$} & 3/4 {\tiny$[2,\,4]$} & 0/7 {\tiny$[0,\,0]$} \\
\bottomrule
\end{tabular}
\end{table}

%% file: sections_v2/app_further.tex
\section{Further Experiments: Protocols and Full Results}
\label{app:further}
This appendix gives the protocols and the full results of the further experiments of \cref{sec:experiments}, in the
order of their paragraphs there. The comparison with EpICL's head on labels with few values has its own
App.~\ref{app:head-atoms}. Unless stated otherwise, the networks run as in App.~\ref{app:repro}.

\subsection{Inference from Few Labels}
\label{app:fewlabels}
\paragraph{Setting.} We use the 13 additional tables (App.~\ref{app:unseen}) whose full data set has at least 5000
rows, 7 with a continuous and 6 with a binary label. For each table and each $n_L\in\{30,100,300\}$, the labeled rows
are the first $n_L$ rows of ten random samples of 500 rows. Each labeled set comes with a pool of 500 further rows,
drawn from ten other samples, whose labels no method sees. The truth is the working model's coefficients on the full
data set. The network is TabPFN~3.5 with one forward pass per call.
We compare the 95\,\% intervals by the interval score \citep{gneiting2007strictly}. For an interval $[l,u]$ and the
true slope $\theta$, it is $(u-l)+40\,(l-\theta)_++40\,(\theta-u)_+$, the width plus $2/0.05=40$ times the distance by
which the interval misses the truth. We average it over the slopes. A lower score is better. Two methods are compared by
the ratio of their mean scores on a table, and we report its geometric mean over the tables with a 90\,\% bootstrap
interval over the tables.

\paragraph{The posterior over labeled and unlabeled rows.} The future covariates come from a P\'olya urn over all
$n_L+500$ rows, the network conditions on the labeled rows, and the look-ahead gives the joint Gaussian of the
regression function at all rows (Proposition~\ref{prop:identity} at any covariate values). \cref{alg:lookahead}
turns 400 draws of it into 400 draws of the slopes. The 95\,\% interval of a slope is the central interval of its draws.

\paragraph{Competitors.} Prediction-powered inference \citep{angelopoulos2023ppi} estimates a parameter from a model's
predictions on all rows and corrects them with the labeled ones. We run it on the same network, with power tuning
\citep{angelopoulos2023ppipp} and with cross-fitting: the labeled rows are split into five folds, the network
conditioned on four of them predicts the fifth and the pool. The weight $\lambda\in\{0,0.25,0.5,0.75,1\}$ of the
predictions is chosen per labeled set by the smallest estimated variance of the slopes. Its intervals are Wald
intervals from the sandwich covariance. The plain fit uses the labeled rows only, with Wald intervals from the HC1
sandwich. Both logistic fits carry the same ridge ($10^{-2}$ on the summed loss). On one regression table (\setupname{nyctaxi}), a
covariate is constant among the labeled rows of six of the ten samples at 30 labels and of one at 100 labels. The
plain fit is not identified there, and the table is left out of its comparisons at these two sizes. $V_n$
\citep{fortini2026decomposition} has no version for unlabeled rows. We run it at its authors' setting, an ensemble of
16 members that see the table through views like those of the TabPFN package, with the mean of five random row orders.
We evaluate its predictions at the labeled and the pool rows, as the target requires. Its read-out is the
look-ahead's, with $V_n/n$ in place of $C$ and the ensemble's prediction as the center.
Against $V_n$, the look-ahead is ahead where the upper end of the 90\,\% interval of the
ratio lies below 1, behind where the lower end lies above 1, and level otherwise.

\paragraph{Results.} \cref{tab:fewlabels} gives the coverage and the interval score. The look-ahead's interval score is below those
of prediction-powered inference and of the plain fit in all six cells. Its coverage is at least 0.93 in regression.
For binary labels it is 0.87 to 0.91, below the nominal level. Prediction-powered inference covers 0.74 there with 30
labels and 0.91 and 0.94 with 100 and 300. Against $V_n$ with the pool, the look-ahead is ahead with 30 binary labels
and level in the other five cells. In regression with 100 labels, the ratio favors $V_n$ (1.06, interval 1.00 to
1.13). With 30 labels, $V_n$'s intervals cover 0.83 and 0.66, and the look-ahead's are 1.5 and 1.6 times as wide.
App.~\ref{app:clt-exact} explains why $V_n$ is too narrow at small $n$. $V_n$ in turn beats prediction-powered inference in
five of the six cells, with ratios from 0.27 to 0.79. The exception is regression with 30 labels (0.73, interval 0.50
to 1.05). So much of the gain over prediction-powered inference comes from the read-out that the look-ahead and $V_n$
share, a posterior around the network's predictions at all rows, and not from the look-ahead's covariance alone.

\paragraph{A trained head.}
In regression, EpICL \citep{braun2026epicl} admits the same read-out. Its joint draws of the regression function at the
labeled and the pool rows take the place of the look-ahead's Gaussian draws, with the same urn weights and 400 draws.
We run its two released models with their default ensembles of 16 estimators, EpICL and KumoL-Epi. They sit on
Kumo-L, not on TabPFN~3.5, so this compares two procedures on two networks. By the same reading as for $V_n$, the
look-ahead is level with both models at all three sizes (\cref{tab:fewlabels-epicl}). Their intervals are 0.77 to 0.94 times as wide as the look-ahead's and cover a little
less. Both are ahead of prediction-powered inference at every size, whose interval score is 1.38 to 1.62 times theirs.
EpICL gives no intervals for binary labels.

\begin{table}[htbp]
\centering\footnotesize\setlength{\tabcolsep}{3.5pt}
\caption{Few labels with a pool of 500 unlabeled rows on TabPFN~3.5 (App.~\ref{app:fewlabels}). Coverage of the
95\,\% intervals of the slopes. Interval score of the look-ahead (LA) relative to each competitor with its 90\,\%
interval, where a ratio below 1 favors the look-ahead, and in parentheses the number of tables on which the look-ahead
is better. PPI: prediction-powered inference.}
\label{tab:fewlabels}
\begin{tabular}{@{}lccccccc@{}}
\toprule
 & \multicolumn{4}{c}{Coverage} & \multicolumn{3}{c}{Interval score, LA /} \\
\cmidrule(lr){2-5}\cmidrule(l){6-8}
Task, $n_L$ & LA & PPI & plain & $V_n$ & PPI & plain & $V_n$ \\
\midrule
Regression, 30 & 0.93 & 0.86 & 0.90 & 0.83 & 0.64 [0.51, 0.79] (7) & 0.52 [0.37, 0.70] (6) & 0.88 [0.75, 1.03] (5) \\
Regression, 100 & 0.96 & 0.93 & 0.96 & 0.94 & 0.64 [0.53, 0.78] (7) & 0.56 [0.45, 0.68] (6) & 1.06 [1.00, 1.13] (3) \\
Regression, 300 & 0.95 & 0.93 & 0.93 & 0.95 & 0.79 [0.69, 0.92] (6) & 0.68 [0.58, 0.80] (6) & 1.00 [0.93, 1.08] (3) \\
\midrule
Binary, 30 & 0.87 & 0.74 & 0.84 & 0.66 & 0.18 [0.11, 0.30] (6) & 0.20 [0.17, 0.26] (6) & 0.67 [0.58, 0.79] (6) \\
Binary, 100 & 0.89 & 0.91 & 0.91 & 0.84 & 0.59 [0.41, 0.79] (6) & 0.49 [0.35, 0.66] (6) & 0.90 [0.80, 1.02] (4) \\
Binary, 300 & 0.91 & 0.94 & 0.94 & 0.91 & 0.74 [0.58, 0.93] (5) & 0.69 [0.54, 0.84] (5) & 1.00 [0.92, 1.08] (3) \\
\bottomrule
\end{tabular}
\end{table}

\begin{table}[htbp]
\centering\footnotesize\setlength{\tabcolsep}{5pt}
\caption{As \cref{tab:fewlabels}, for the look-ahead against EpICL's two released models on the 7 regression
tables.}
\label{tab:fewlabels-epicl}
\begin{tabular}{@{}lccccc@{}}
\toprule
 & \multicolumn{3}{c}{Coverage} & \multicolumn{2}{c}{Interval score, LA /} \\
\cmidrule(lr){2-4}\cmidrule(l){5-6}
$n_L$ & LA & KumoL-Epi & EpICL & KumoL-Epi & EpICL \\
\midrule
30 & 0.93 & 0.90 & 0.91 & 1.03 [0.86, 1.24] & 1.03 [0.89, 1.19] \\
100 & 0.96 & 0.91 & 0.93 & 0.92 [0.76, 1.10] & 0.94 [0.80, 1.08] \\
300 & 0.95 & 0.91 & 0.93 & 1.10 [0.99, 1.19] & 1.09 [0.99, 1.20] \\
\bottomrule
\end{tabular}
\end{table}

\subsection{Center and Width}
\label{app:cw}
\paragraph{Tables.} The tables come from a normal-inverse-gamma prior. The noise variance $\sigma^2$ is inverse gamma
with shape 4 and scale 1.5, the intercept and the $d$ slopes are normal with mean 0 and variances $\sigma^2$ and
$2\sigma^2/d$, the covariates are standard normal, and each label adds normal noise of variance $\sigma^2$. The exact
posterior of the coefficients is therefore known, so a method's center and its width can be judged apart. There are
100 tables for each of the eight cells ($d=3$ and 10, $n=20$, 50, 100 and 200), the same tables for every method.

\paragraph{Methods and reading.} The look-ahead, both forms of the look-back (App.~\ref{app:lb-details}), $U_n$ and
$V_n$ (App.~\ref{app:clt-impl}) run on TabPFN~3.5 and on Kumo-L and share a center, the least-squares fit to the network's
means. EpICL has its own center. Its columns give the released model in the block of TabPFN~3.5 and KumoL-Epi, its copula
on the marginals of Kumo-L (App.~\ref{app:head-atoms}), in the block of Kumo-L. A method reaches the exact level in a cell if
its coverage of the true coefficients is at most 0.03 below the exact posterior's, and the variance is read only where
it does. The variance is relative to the exact posterior's, as the geometric mean over the coefficients and the median
over the tables. A center's distance from the exact posterior mean is in exact posterior standard deviations, again as
the median. To separate center and width, we also compute the look-ahead's coverage with the exact posterior's center and
with the exact posterior's width, and read the sign of the 90\,\% interval of their difference in each cell. The width
costs more coverage in 5 of the 8 cells on TabPFN~3.5 and in 3 on Kumo-L, the center in none. With 100 tables per cell,
a coverage has a standard error of 0.01 to 0.02, so a cell at the threshold can flip. The exact posterior uses the
generator's prior, which no network knows. A distance between the centers is thus partly a different prior and not an
error, whereas the coverage of the true coefficients does not depend on it. \cref{tab:cw} gives every cell.

\input{sections_v2/tab_cw}

\subsection{Coherence Budget}
\label{app:budget}
\paragraph{Estimator.} Proposition~\ref{prop:budget} compares the look-ahead's
matrix with what a rollout spends. For each table, the network imputes $P=8$ prefixes of 300 rows as in a rollout, each
on its own urn path. For the table and for every prefix after $K=50$ and $K=300$ rows, we compute the means $m_K$ and
the look-ahead's matrix $C_K$ at the observed rows, symmetrized and with its negative eigenvalues set to zero as in the
look-ahead's read-out (App.~\ref{app:la-matrix}). The expectations in $\rho(K)$ are
means over the prefixes. The ratio for the coefficients maps both through the working model's fit to the means at the
observed rows with equal weights,
\[ \rho_\theta(K)=\frac{\E\operatorname{tr}(J_KC_KJ_K^\top)+\E\lVert\theta(m_K)-\theta(m_0)\rVert^2}{\operatorname{tr}(J_0C_0J_0^\top)}, \]
with least squares exactly and the logistic fit by its Jacobian $J$ at the fit (App.~\ref{app:lb-details}). A setup's
ratio is the mean over its first four repetitions, and a group's ratio is the median over its setups.
The projection keeps $\rho_\theta$ defined on every table. With the raw matrices, $J_0C_0J_0^\top$ is indefinite on at
least one table in 12 setups for TabPFN~3.5 and in 9 for Kumo-L. On the other setups, the group medians of $\rho_\theta$ agree
within 0.02 with and without the projection, and a cell's $\rho$ is lower by at most 0.06 with it. The setups are the 28
of the main benchmark and the 20
additional tables (App.~\ref{app:unseen}), 26 with a continuous and 22 with a binary label.

\paragraph{Controls.} The same code, tables, urns and prefixes run with rules that are coherent by construction, the
exact normal-inverse-gamma predictive in regression and a Beta$(1,1)$-Bernoulli urn per distinct row for binary labels.
With 8 prefixes and 4 tables per setup, as for the networks, they give 0.95 to 1.04 pooled over a task and 0.94 to 1.07
by group (\cref{tab:budget-nets}). With 32 prefixes and 16 tables, the regression control gives 0.99, and its exact
posterior moments on the same draws give the same ratio within 0.001. So the look-ahead's matrix is exact there, and
the spread at 8 prefixes is noise of the estimator. It is the scale against which the networks' ratios are read.

\paragraph{TabPFN~3.5 and Kumo-L.} In regression, TabPFN~3.5 overspends the budget of the means in every group (1.18 to
1.57) and that of the coefficients on the benchmark's setups (1.34 on the real and 1.79 on the synthetic ones), but not
on the additional tables (0.99). With binary labels, its ratio for the coefficients
ranges from 0.72 on the benchmark's real tables to 1.40 on the additional ones. Its rollout has 1.7 and 1.9 times the
look-ahead's \Size on the benchmark's real and synthetic setups (\cref{tab:main,tab:main-syn}), more than the budget
there (0.72 and 1.18) accounts for, and about twice the look-ahead's on the additional tables (\cref{tab:unseen}).
The budget there (1.40) leans on two single tables with ratios of 18.2 and 39.4, since a setup enters with the mean
over its four tables. With the median over a setup's tables, a reading we added after the results, it is 1.10 (0.73
and 1.24 on the benchmark's real and synthetic setups). With binary labels, the rollout of TabPFN~3.5 thus spreads the
coefficients further than its budget accounts for in all three groups, and the last paragraph of this section
traces this to the drift. Kumo-L stays at or
below the budget in both tasks, lowest for the means on the synthetic binary setups (0.57), where it partly copies the
labels of repeated rows (\cref{tab:copy}).

\paragraph{The control under the benchmark's comparison.} The budget and the benchmark differ in the functional. The
budget fits the working model to the means, and the benchmark refits it to hard labels. They also differ in the draws
(the benchmark clips the drawn means to $[0,1]$) and in the horizon. To see what the benchmark's
comparison yields for a coherent rule, the Beta$(1,1)$-Bernoulli control runs through it on the 22 setups with a binary
label, on the first 30 tables of each with 100 draws per table. The rollout imputes $M=500$ hard labels and refits the
logistic model, and the look-ahead's read-out uses the same urn rows. The trace of the rollout's covariance of the
coefficients is 1.12 times the look-ahead's at $M=500$ (median over the setups, 1.10, 1.11 and 1.14 in the three
groups, 1.07 to 1.29 over the setups), where TabPFN~3.5 has 1.41, 1.94 and 2.16. Against the look-ahead in the limit,
the control has 1.27 and TabPFN~3.5 has 1.49, 1.86 and 2.36. A read-out that draws each row's probability from its exact
Beta law in place of the normal one matches the control's rollout (1.00, 0.95 to 1.11 over the setups). The control's
rows are independent, so the run does not cover a rule whose paths couple the rows.

\paragraph{The rollout without its drift.} With two label values, a row appended at $x_i$ moves the means by the
drift and by the gain times the label's deviation, with no remainder (Proposition~\ref{prop:split}). We rerun the
rollout of TabPFN~3.5 on the 22 setups with a binary label, on 8 tables each with 40 draws and $M=500$, and record at
every step the means after either label, which gives the drift and the gain of the step. The number of ones that a
completed table adds at an observed row then splits exactly into four parts. They are the number of draws of the row
times its mean at the observed table, the drift accumulated up to each draw of the row, the accumulated gain part and
the label noise. We subtract the second part, clip the resulting label fractions to $[0,1]$ and refit the logistic
model. On 14 setups, the clipping restores at most a tenth of what is subtracted. There, the trace of the rollout's
covariance of the coefficients is 1.97 times the look-ahead's at $M=500$ with the drift and 0.81 times without it
(medians over the setups), where the coherent control has 1.12. On all 22 setups, the two ratios are 1.77 and 1.01,
and by group 1.42 and 1.08 on the benchmark's real tables, 1.79 and 0.75 on its synthetic setups and 1.96 and 0.97 on
the additional tables. One Newton step from the rollout's fit in place of the refit needs no clipping and gives 1.06
on the 14 setups, but it is unstable where the subtracted drift is large (1.29 on all 22). The drift thus carries
what the rollout's sets have beyond the look-ahead's. What remains, the gains along the path with the label noise,
stays at or below the ratio of the coherent control. This is a decomposition of the paths that the rollout took, with the gains at the tables
it visited, not a rollout that runs without drift. On the coherent control, the drift is zero at every step to
numerical precision.
\par

\input{sections_v2/tab_budget_nets}

\subsection{Functionals Beyond the Coefficients}
\label{app:functionals}\label{sec:beyond}
\input{sections_v2/tab_func_full}
\paragraph{Protocol.} A functional is a scalar of the completed table, the $n$ observed rows and the future rows of
one posterior draw, and its truth is the same scalar of the setup's population. There are 16 functionals for a
continuous label and 8 for a binary one, the same list on every setup of the main benchmark, in six and four classes
(\cref{tab:func-full,tab:func-real,tab:func-bin}). For a continuous label, the classes are first moments M (mean of
$y$, difference of the group means), second moments S (residual standard deviation, $R^2$), marginal quantiles and
tails Q (0.1, 0.5 and 0.9 quantile of $y$, share and mean of the upper tail), ranks R (rank separation of the groups),
noise shape N (residual band, tail weight, skewness) and within a group H (ratio of the spreads, difference of the 0.9
quantiles and of the tail risks). For a binary label, they are first moments M (event rate, risk difference between
the groups), maps of rates D (log risk ratio, log odds ratio), ranks R (AUC of a covariate, c-statistic) and fit
quality F (Tjur's $R^2$, log loss). Residuals are those of the working model's fit on the completed
table. Functionals of a group split the rows at the population mean of the first covariate that leaves at least
20\,\% of the population on each side, and the tail functionals use the population's 0.9 quantile of the label. All
methods see the same tables, with 100 repetitions and 100 draws. FlowMGP completes a table with
$M=500$ future rows. The look-ahead, the look-backs, $U_n$, $V_n$, EpICL and the bootstrap are read in the limit $M=\infty$,
where the completed table is a law. It has flat Dirichlet weights on the observed rows, and row $i$ carries a label
with the drawn mean $\mu_i$ and Gaussian noise of the fixed scale $s_i$ of App.~\ref{app:la-matrix}, computed from the
method's own matrix, or a Bernoulli label with probability $\mu_i$. Per draw, the functional is computed on 10\,000
rows sampled from this law. For the bootstrap, row $i$ keeps its observed label. For EpICL, the labels of a draw come
from its own joint law, with the mixture component, the function and the noise scale of that draw.

A cell is one setup and one functional. As in the main tables, we read a method's \Rate first, then its \Size, and its
energy score only on the cells it reaches. These functionals have no reference posterior. The \Rate is therefore read
against the nominal 0.95, and a method reaches a cell if its \Rate is at most 0.05 below it. The \Size is the median
interval width relative to that of a plug-in interval. It is the functional of the observed table $\pm$ 1.96 times its
standard deviation over the repetitions, the central 95\,\% interval of a normal distribution with this standard
deviation. The energy score is relative to the bootstrap's. The tables pool the cells of
a class, with the mean for the \Rate, the geometric mean for the \Size, and the geometric mean over the reached cells
for the energy score. Two rows with different counts of reached cells are thus not read on the same cells. The matrix
look-back is the matrix form of App.~\ref{app:lb-details}.

The 13 cells whose plug-in is the same in every repetition are left out of \Size, since the plug-in interval has no
width there. They are the 0.1 quantile of $y$ on \setupname{quake}, whose label has an atom at its minimum, the event
rate on the eight real tables with a binary label, and four further functionals on \setupname{sepsis}. The 0.1
quantile on \setupname{quake} is also left out of the energy score, since the bootstrap's is zero there. A \Rate over 100 repetitions has a standard error of 0.02 to 0.03, so single cells can change sides.

\paragraph{Regression.} For first moments, quantiles and ranks, the look-ahead with the look-back reaches every cell
on the synthetic setups on both networks, and on the real tables all first-moment and rank cells and 37 and 39 of the
45 quantile cells (TabPFN~3.5 and Kumo-L). Without the look-back, the look-ahead reaches about half of the
first-moment and quantile cells on the synthetic setups (7 and 8 of 14, 15 and 13 of 35).
Second moments separate the methods. The look-ahead draws the regression function only. The labels of its limit
have Gaussian noise of a fixed scale, so a functional of the noise, such as the residual variance, gets no uncertainty
of its own. On the 32 cells of a regression setup and a second-moment functional, the look-ahead reaches 3 with
TabPFN~3.5 and 1 with Kumo-L, and with the look-back 17 and 19. FlowMGP, which samples labels, reaches 12. On the
synthetic setups, the look-ahead reaches none of the 14 cells on either
network (\Rate 0.50 and 0.42), and neither do the matrix look-back, $U_n$, EpICL and the bootstrap. The look-back
reaches 7 and 8 cells, $V_n$ 8 and 6, and FlowMGP 4. On the real tables, the look-ahead reaches 3 and 1 of the 18 cells and the look-back 10 and 11. EpICL
reaches 2 and FlowMGP, at $M=500$, 8, and $U_n$ and $V_n$ on TabPFN~3.5 reach 14
each at a \Size of 1.72 and 1.32. For the noise shape, the look-ahead reaches 11 and 8 of 21 cells on the synthetic
setups and 10 of 27 on the real tables on both networks. The look-back reaches 15 and 16, and 19 and 20.

\paragraph{Binary labels.} The matrix look-back is defined for regression, and EpICL is read for regression only, so
\cref{tab:func-bin} has no rows for them. The look-back changes little here, and on TabPFN~3.5 it changes no count. On the real
tables, the look-ahead reaches 12 to 15 of the 16 cells per class on TabPFN~3.5 and 10 to 14 on Kumo-L. For the risk
difference, the risk ratio and the odds ratio, the intervals of every method are about twice as wide as the plug-in's
there (\Size 2.0 to 2.4), at a \Rate of 0.94 to 0.99. On the synthetic setups, the look-ahead reaches 4, 4, 5 and 8 of 8 cells in the
four classes on TabPFN~3.5 and 7, 6, 4 and 6 on Kumo-L, against 7, 8, 7 and 6 for FlowMGP.

%% file: sections_v2/tab_cw.tex
\begin{table}[t]
\caption{Center and width on the conjugate tables (App.~\ref{app:cw}), with $d$ covariates and $n$ observed rows. var: variance relative to the exact posterior's, where 1 is the right width. cov: coverage of the true coefficients, with a star where it is more than 0.03 below the exact posterior's (Exact). center: distance from the exact posterior mean in its standard deviations. Right of the line: EpICL as released, which is not built on TabPFN~3.5, and KumoL-Epi, its authors' variant with EpICL's head on Kumo-L's predictions.}
\label{tab:cw}
\centering
\scriptsize
\setlength{\tabcolsep}{3.2pt}
\newcommand{\cwT}{\rule{0pt}{\dimexpr\ht\strutbox+\belowrulesep\relax}}\newcommand{\cwB}{\rule[-\dimexpr\dp\strutbox+\aboverulesep\relax]{0pt}{0pt}}\newcommand{\cwC}{\rule[-\dimexpr\dp\strutbox+\aboverulesep+\cmidrulewidth\relax]{0pt}{0pt}}
\begin{tabular}{@{}rrc@{\hskip 8pt}ccc@{\hskip 8pt}cc@{\hskip 8pt}cc@{\hskip 8pt}cc@{\hskip 8pt}cc@{\hskip 8pt}|@{\hskip 5pt}ccc@{}}
\toprule
 & & & \multicolumn{3}{c}{Look-ahead} & \multicolumn{2}{c}{\shortstack{Look-back\\(scalar)}} & \multicolumn{2}{c}{\shortstack{Look-back\\(matrix)}} & \multicolumn{2}{c}{$U_n$} & \multicolumn{2}{c@{\hskip 13.4pt}}{$V_n$} & \multicolumn{3}{c}{EpICL} \\
\cmidrule(r{8pt}){4-6}\cmidrule(r{8pt}){7-8}\cmidrule(r{8pt}){9-10}\cmidrule(r{8pt}){11-12}\cmidrule(r{13pt}){13-14}\cmidrule{15-17}
$d$ & $n$ & Exact & var & cov & center & var & cov & var & cov & var & cov & var & \multicolumn{1}{c@{\hskip 13.4pt}}{cov} & var & cov & center \\
\specialrule{\lightrulewidth}{\aboverulesep}{0pt}
\multicolumn{14}{@{}l@{\hskip 8pt}|@{\hskip 5pt}}{\emph{TabPFN~3.5}\cwT} & \multicolumn{3}{c}{} \\
3 & 20 & 0.95 & 0.71 & 0.85\rlap{$^*$} & 0.41 & 1.12 & 0.93 & 1.28 & 0.93 & 1.77 & 0.94 & 1.73 & 0.96 & 0.70 & 0.86\rlap{$^*$} & 0.29 \\
3 & 50 & 0.93 & 0.92 & 0.90\rlap{$^*$} & 0.37 & 1.17 & 0.93 & 1.26 & 0.94 & 2.60 & 0.98 & 2.67 & 0.99 & 0.83 & 0.86\rlap{$^*$} & 0.43 \\
3 & 100 & 0.95 & 0.99 & 0.93 & 0.34 & 1.07 & 0.94 & 1.19 & 0.95 & 2.84 & 0.98 & 3.07 & 1.00 & 0.79 & 0.87\rlap{$^*$} & 0.37 \\
3 & 200 & 0.96 & 0.99 & 0.94 & 0.25 & 1.05 & 0.95 & 1.13 & 0.95 & 2.51 & 0.98 & 3.61 & 1.00 & 0.83 & 0.90\rlap{$^*$} & 0.27 \\
10 & 20 & 0.94 & 0.26 & 0.58\rlap{$^*$} & 0.63 & 1.56 & 0.92 & 1.79 & 0.95 & 1.38 & 0.87\rlap{$^*$} & 2.19 & 0.98 & 1.27 & 0.91 & 0.53 \\
10 & 50 & 0.94 & 0.43 & 0.76\rlap{$^*$} & 0.29 & 1.21 & 0.94 & 1.24 & 0.94 & 3.22 & 0.97 & 2.48 & 0.99 & 0.83 & 0.87\rlap{$^*$} & 0.48 \\
10 & 100 & 0.94 & 0.75 & 0.87\rlap{$^*$} & 0.28 & 1.08 & 0.93 & 1.17 & 0.94 & 4.49 & 0.99 & 3.27 & 1.00 & 0.66 & 0.83\rlap{$^*$} & 0.34 \\
10\cwB & 200 & 0.95 & 0.91 & 0.93 & 0.27 & 1.06 & 0.95 & 1.20 & 0.96 & 5.20 & 1.00 & 3.71 & 1.00 & 0.62 & 0.83\rlap{$^*$} & 0.25 \\
\specialrule{\lightrulewidth}{0pt}{0pt}
\multicolumn{14}{@{}l@{\hskip 8pt}|@{\hskip 5pt}}{\emph{Kumo-L}\cwT\cwC} & \multicolumn{3}{c}{KumoL-Epi} \\
\noalign{\vskip-\dimexpr\aboverulesep+\cmidrulewidth\relax}\cmidrule{15-17}\noalign{\vskip-\belowrulesep}
3\cwT & 20 & 0.95 & 0.35 & 0.69\rlap{$^*$} & 0.24 & 1.31 & 0.95 & 1.37 & 0.95 & 0.58 & 0.74\rlap{$^*$} & 1.97 & 0.97 & 0.23 & 0.63\rlap{$^*$} & 0.22 \\
3 & 50 & 0.93 & 0.81 & 0.88\rlap{$^*$} & 0.24 & 1.16 & 0.94 & 1.23 & 0.94 & 1.63 & 0.94 & 1.78 & 0.97 & 0.54 & 0.78\rlap{$^*$} & 0.23 \\
3 & 100 & 0.95 & 0.97 & 0.92 & 0.25 & 1.11 & 0.93 & 1.22 & 0.94 & 1.91 & 0.97 & 1.65 & 0.97 & 0.66 & 0.86\rlap{$^*$} & 0.25 \\
3 & 200 & 0.96 & 0.98 & 0.93\rlap{$^*$} & 0.22 & 1.10 & 0.94 & 1.16 & 0.94 & 1.33 & 0.96 & 1.48 & 0.98 & 0.72 & 0.87\rlap{$^*$} & 0.21 \\
10 & 20 & 0.94 & 0.38 & 0.61\rlap{$^*$} & 0.69 & 1.87 & 0.96 & 2.04 & 0.97 & 0.82 & 0.77\rlap{$^*$} & 1.87 & 0.95 & 0.21 & 0.52\rlap{$^*$} & 0.66 \\
10 & 50 & 0.94 & 0.81 & 0.86\rlap{$^*$} & 0.27 & 1.19 & 0.94 & 1.35 & 0.95 & 2.89 & 0.95 & 1.37 & 0.95 & 0.45 & 0.76\rlap{$^*$} & 0.25 \\
10 & 100 & 0.94 & 0.98 & 0.90\rlap{$^*$} & 0.30 & 1.09 & 0.92 & 1.28 & 0.94 & 2.83 & 0.98 & 1.31 & 0.95 & 0.56 & 0.80\rlap{$^*$} & 0.28 \\
10\cwB & 200 & 0.95 & 1.02 & 0.94 & 0.22 & 1.06 & 0.95 & 1.23 & 0.96 & 1.58 & 0.97 & 1.31 & 0.96 & 0.57 & 0.82\rlap{$^*$} & 0.22 \\
\specialrule{\heavyrulewidth}{0pt}{\belowbottomsep}
\end{tabular}
\end{table}

%% file: sections_v2/tab_budget_nets.tex
\begin{table*}[t]
\caption{Coherence budget after $K=300$ imputed rows, with the look-ahead's matrices projected as in its read-out (App.~\ref{app:budget}). A cell is $\rho$ / $\rho_\theta$, the ratio for the means at the observed rows and for the coefficients, as the median over the setups of a group. 1 is coherent, and above 1 a rollout spends more variance than the look-ahead reads. --: not run.}
\label{tab:budget-nets}
\centering
\small
\setlength{\tabcolsep}{4pt}
\begin{tabular}{@{}l@{\hskip 10pt}cccc@{\hskip 10pt}cccc@{}}
\toprule
 & \multicolumn{4}{c}{Regression} & \multicolumn{4}{c}{Binary labels} \\
\cmidrule(lr){2-5}\cmidrule(l){6-9}
 & real & synthetic & additional & all & real & synthetic & additional & all \\
\midrule
Coherent control & 0.94 / 0.96 & 0.96 / 0.96 & 0.97 / 0.94 & 0.95 / 0.96 & 0.99 / 0.99 & 1.00 / 1.03 & 1.00 / 1.07 & 1.00 / 1.04 \\
\quad 32 prefixes, 16 tables & 0.98 / 0.97 & 1.00 / 1.02 & 0.99 / 0.99 & 0.99 / 0.99 & -- & -- & -- & -- \\ \midrule
TabPFN~3.5 & 1.30 / 1.34 & 1.57 / 1.79 & 1.18 / 0.99 & 1.38 / 1.35 & 0.96 / 0.72 & 0.77 / 1.18 & 1.13 / 1.40 & 1.02 / 1.11 \\
Kumo-L & 1.00 / 0.91 & 0.93 / 0.75 & 1.09 / 0.98 & 1.04 / 0.86 & 0.95 / 0.67 & 0.57 / 0.75 & 0.91 / 1.03 & 0.77 / 0.94 \\
\bottomrule
\end{tabular}
\end{table*}

%% file: sections_v2/tab_func_full.tex
\begin{table}[tbp]
\caption{Functionals beyond the coefficients on the seven synthetic regression setups (App.~\ref{app:functionals}). A block of columns pools the cells of one class. \Rate: coverage of the 95\,\% intervals, nominal 0.95. \emph{ref?}: cells whose \Rate is at most 0.05 below it. \Size (relative to the plug-in interval's) and \ES (relative to the bootstrap's, on the reached cells, -- if none): lower is better among methods that reach the nominal \Rate. In parentheses the network.}
\label{tab:func-full}
\centering
\scriptsize
\setlength{\tabcolsep}{4pt}
\begin{tabular}{@{}l@{\hskip 9pt}cccc@{\hskip 9pt}cccc@{\hskip 9pt}cccc@{}}
\toprule
\textbf{Synthetic, 7 setups} & \multicolumn{4}{c}{M, first moments (14 cells)} & \multicolumn{4}{c}{S, second moments (14 cells)} & \multicolumn{4}{c}{Q, quantiles and tails (35 cells)} \\
\cmidrule(lr){2-5}\cmidrule(lr){6-9}\cmidrule(lr){10-13}
 & \Rate & \textcolor{.!55}{\emph{ref?}} & \Size & \ES & \Rate & \textcolor{.!55}{\emph{ref?}} & \Size & \ES & \Rate & \textcolor{.!55}{\emph{ref?}} & \Size & \ES \\
\midrule
Look-ahead (3.5) & 0.90 & \textcolor{.!55}{7/14} & 0.87 & 0.99 & 0.50 & \textcolor{.!55}{0/14} & 0.45 & -- & 0.86 & \textcolor{.!55}{15/35} & 0.79 & 0.91 \\
\quad + look-back & 0.95 & \textcolor{.!55}{14/14} & 1.10 & 0.98 & 0.82 & \textcolor{.!55}{7/14} & 0.96 & 0.36 & 0.97 & \textcolor{.!55}{35/35} & 1.20 & 0.86 \\
\quad + look-back (matrix) & 0.96 & \textcolor{.!55}{14/14} & 1.13 & 0.98 & 0.40 & \textcolor{.!55}{0/14} & 0.46 & -- & 0.98 & \textcolor{.!55}{35/35} & 1.19 & 0.84 \\
Look-ahead (Kumo-L) & 0.90 & \textcolor{.!55}{8/14} & 0.87 & 0.99 & 0.42 & \textcolor{.!55}{0/14} & 0.37 & -- & 0.85 & \textcolor{.!55}{13/35} & 0.79 & 0.90 \\
\quad + look-back & 0.96 & \textcolor{.!55}{14/14} & 1.10 & 0.99 & 0.85 & \textcolor{.!55}{8/14} & 0.99 & 0.37 & 0.98 & \textcolor{.!55}{35/35} & 1.24 & 0.84 \\
\quad + look-back (matrix) & 0.96 & \textcolor{.!55}{14/14} & 1.11 & 0.99 & 0.27 & \textcolor{.!55}{0/14} & 0.41 & -- & 0.98 & \textcolor{.!55}{35/35} & 1.17 & 0.83 \\
\midrule
FlowMGP & 0.93 & \textcolor{.!55}{14/14} & 0.88 & 0.91 & 0.59 & \textcolor{.!55}{4/14} & 1.51 & 0.31 & 0.91 & \textcolor{.!55}{24/35} & 0.77 & 0.79 \\
\midrule
EpICL & 0.92 & \textcolor{.!55}{11/14} & 0.93 & 0.96 & 0.72 & \textcolor{.!55}{0/14} & 1.30 & -- & 0.89 & \textcolor{.!55}{20/35} & 0.83 & 0.83 \\
$U_n$ (3.5) & 0.93 & \textcolor{.!55}{13/14} & 1.08 & 1.00 & 0.81 & \textcolor{.!55}{0/14} & 0.94 & -- & 0.96 & \textcolor{.!55}{33/35} & 1.26 & 0.91 \\
$V_n$ (3.5) & 0.98 & \textcolor{.!55}{14/14} & 1.29 & 0.99 & 0.84 & \textcolor{.!55}{8/14} & 0.99 & 0.40 & 0.99 & \textcolor{.!55}{35/35} & 1.40 & 0.84 \\
$U_n$ (Kumo-L) & 0.92 & \textcolor{.!55}{13/14} & 0.94 & 0.99 & 0.62 & \textcolor{.!55}{0/14} & 0.67 & -- & 0.91 & \textcolor{.!55}{26/35} & 1.01 & 0.92 \\
$V_n$ (Kumo-L) & 0.97 & \textcolor{.!55}{14/14} & 1.25 & 1.01 & 0.75 & \textcolor{.!55}{6/14} & 0.76 & 0.38 & 0.99 & \textcolor{.!55}{35/35} & 1.34 & 0.84 \\
\midrule
Bootstrap & 0.90 & \textcolor{.!55}{9/14} & 0.86 & 1 & 0.13 & \textcolor{.!55}{0/14} & 0.28 & -- & 0.78 & \textcolor{.!55}{9/35} & 0.78 & 1 \\
\midrule
\textbf{Synthetic, 7 setups} & \multicolumn{4}{c}{R, ranks (7 cells)} & \multicolumn{4}{c}{N, noise shape (21 cells)} & \multicolumn{4}{c}{H, within a group (21 cells)} \\
\cmidrule(lr){2-5}\cmidrule(lr){6-9}\cmidrule(lr){10-13}
 & \Rate & \textcolor{.!55}{\emph{ref?}} & \Size & \ES & \Rate & \textcolor{.!55}{\emph{ref?}} & \Size & \ES & \Rate & \textcolor{.!55}{\emph{ref?}} & \Size & \ES \\
\midrule
Look-ahead (3.5) & 0.94 & \textcolor{.!55}{7/7} & 0.93 & 0.95 & 0.72 & \textcolor{.!55}{11/21} & 0.66 & 0.47 & 0.77 & \textcolor{.!55}{4/21} & 0.72 & 0.59 \\
\quad + look-back & 0.97 & \textcolor{.!55}{7/7} & 1.07 & 0.91 & 0.89 & \textcolor{.!55}{15/21} & 1.30 & 0.55 & 0.88 & \textcolor{.!55}{19/21} & 1.10 & 0.80 \\
\quad + look-back (matrix) & 0.98 & \textcolor{.!55}{7/7} & 1.06 & 0.93 & 0.70 & \textcolor{.!55}{12/21} & 0.92 & 0.63 & 0.87 & \textcolor{.!55}{18/21} & 1.04 & 0.76 \\
Look-ahead (Kumo-L) & 0.93 & \textcolor{.!55}{7/7} & 0.93 & 0.97 & 0.61 & \textcolor{.!55}{8/21} & 0.34 & 0.20 & 0.75 & \textcolor{.!55}{4/21} & 0.62 & 0.40 \\
\quad + look-back & 0.98 & \textcolor{.!55}{7/7} & 1.07 & 0.91 & 0.90 & \textcolor{.!55}{16/21} & 1.34 & 0.55 & 0.89 & \textcolor{.!55}{19/21} & 1.14 & 0.79 \\
\quad + look-back (matrix) & 0.98 & \textcolor{.!55}{7/7} & 1.07 & 0.94 & 0.67 & \textcolor{.!55}{12/21} & 0.85 & 0.54 & 0.86 & \textcolor{.!55}{18/21} & 1.03 & 0.78 \\
\midrule
FlowMGP & 0.94 & \textcolor{.!55}{7/7} & 0.89 & 0.86 & 0.60 & \textcolor{.!55}{8/21} & 0.40 & 0.15 & 0.81 & \textcolor{.!55}{17/21} & 0.47 & 0.44 \\
\midrule
EpICL & 0.96 & \textcolor{.!55}{7/7} & 0.90 & 0.88 & 0.68 & \textcolor{.!55}{7/21} & 0.38 & 0.17 & 0.77 & \textcolor{.!55}{10/21} & 0.54 & 0.46 \\
$U_n$ (3.5) & 0.97 & \textcolor{.!55}{7/7} & 1.03 & 0.94 & 0.87 & \textcolor{.!55}{12/21} & 1.26 & 0.64 & 0.86 & \textcolor{.!55}{17/21} & 1.05 & 0.83 \\
$V_n$ (3.5) & 0.98 & \textcolor{.!55}{7/7} & 1.09 & 0.89 & 0.89 & \textcolor{.!55}{16/21} & 1.30 & 0.55 & 0.89 & \textcolor{.!55}{19/21} & 1.20 & 0.78 \\
$U_n$ (Kumo-L) & 0.95 & \textcolor{.!55}{7/7} & 0.96 & 0.97 & 0.80 & \textcolor{.!55}{12/21} & 0.84 & 0.42 & 0.79 & \textcolor{.!55}{8/21} & 0.81 & 0.67 \\
$V_n$ (Kumo-L) & 0.98 & \textcolor{.!55}{7/7} & 1.09 & 0.93 & 0.85 & \textcolor{.!55}{15/21} & 1.14 & 0.55 & 0.89 & \textcolor{.!55}{19/21} & 1.15 & 0.78 \\
\midrule
Bootstrap & 0.93 & \textcolor{.!55}{6/7} & 0.95 & 1 & 0.68 & \textcolor{.!55}{13/21} & 1.38 & 1 & 0.77 & \textcolor{.!55}{5/21} & 0.94 & 1 \\
\bottomrule
\end{tabular}
\end{table}

\begin{table}[tbp]
\caption{As \cref{tab:func-full}, on the nine real regression tables.}
\label{tab:func-real}
\centering
\scriptsize
\setlength{\tabcolsep}{4pt}
\begin{tabular}{@{}l@{\hskip 9pt}cccc@{\hskip 9pt}cccc@{\hskip 9pt}cccc@{}}
\toprule
\textbf{Real, 9 setups} & \multicolumn{4}{c}{M, first moments (18 cells)} & \multicolumn{4}{c}{S, second moments (18 cells)} & \multicolumn{4}{c}{Q, quantiles and tails (45 cells)} \\
\cmidrule(lr){2-5}\cmidrule(lr){6-9}\cmidrule(lr){10-13}
 & \Rate & \textcolor{.!55}{\emph{ref?}} & \Size & \ES & \Rate & \textcolor{.!55}{\emph{ref?}} & \Size & \ES & \Rate & \textcolor{.!55}{\emph{ref?}} & \Size & \ES \\
\midrule
Look-ahead (3.5) & 0.93 & \textcolor{.!55}{15/18} & 0.98 & 0.94 & 0.74 & \textcolor{.!55}{3/18} & 0.73 & 0.54 & 0.87 & \textcolor{.!55}{30/45} & 0.90 & 0.93 \\
\quad + look-back & 0.96 & \textcolor{.!55}{18/18} & 1.15 & 0.96 & 0.87 & \textcolor{.!55}{10/18} & 1.01 & 0.70 & 0.93 & \textcolor{.!55}{37/45} & 1.19 & 0.96 \\
\quad + look-back (matrix) & 0.96 & \textcolor{.!55}{18/18} & 1.13 & 0.96 & 0.71 & \textcolor{.!55}{2/18} & 0.79 & 0.51 & 0.93 & \textcolor{.!55}{34/45} & 1.12 & 0.98 \\
Look-ahead (Kumo-L) & 0.93 & \textcolor{.!55}{18/18} & 0.99 & 0.96 & 0.75 & \textcolor{.!55}{1/18} & 0.80 & 0.59 & 0.90 & \textcolor{.!55}{29/45} & 0.93 & 0.92 \\
\quad + look-back & 0.96 & \textcolor{.!55}{18/18} & 1.18 & 0.97 & 0.88 & \textcolor{.!55}{11/18} & 1.17 & 0.71 & 0.96 & \textcolor{.!55}{39/45} & 1.27 & 0.94 \\
\quad + look-back (matrix) & 0.96 & \textcolor{.!55}{18/18} & 1.13 & 0.97 & 0.71 & \textcolor{.!55}{0/18} & 0.89 & -- & 0.94 & \textcolor{.!55}{40/45} & 1.14 & 0.97 \\
\midrule
FlowMGP & 0.92 & \textcolor{.!55}{15/18} & 0.91 & 0.90 & 0.85 & \textcolor{.!55}{8/18} & 0.86 & 0.43 & 0.90 & \textcolor{.!55}{30/45} & 0.88 & 0.95 \\
\midrule
EpICL & 0.93 & \textcolor{.!55}{16/18} & 0.99 & 0.97 & 0.75 & \textcolor{.!55}{2/18} & 0.83 & 0.72 & 0.92 & \textcolor{.!55}{34/45} & 0.91 & 0.88 \\
$U_n$ (3.5) & 0.98 & \textcolor{.!55}{18/18} & 1.46 & 1.04 & 0.94 & \textcolor{.!55}{14/18} & 1.72 & 0.90 & 0.98 & \textcolor{.!55}{45/45} & 1.77 & 1.19 \\
$V_n$ (3.5) & 0.99 & \textcolor{.!55}{18/18} & 1.48 & 1.02 & 0.93 & \textcolor{.!55}{14/18} & 1.32 & 0.65 & 0.99 & \textcolor{.!55}{44/45} & 1.70 & 1.13 \\
$U_n$ (Kumo-L) & 0.96 & \textcolor{.!55}{18/18} & 1.23 & 1.00 & 0.87 & \textcolor{.!55}{10/18} & 1.45 & 0.96 & 0.96 & \textcolor{.!55}{43/45} & 1.48 & 1.06 \\
$V_n$ (Kumo-L) & 0.98 & \textcolor{.!55}{18/18} & 1.32 & 1.00 & 0.85 & \textcolor{.!55}{8/18} & 1.12 & 0.77 & 0.97 & \textcolor{.!55}{42/45} & 1.45 & 1.01 \\
\midrule
Bootstrap & 0.92 & \textcolor{.!55}{12/18} & 0.98 & 1 & 0.56 & \textcolor{.!55}{0/18} & 0.73 & -- & 0.86 & \textcolor{.!55}{25/45} & 0.94 & 1 \\
\midrule
\textbf{Real, 9 setups} & \multicolumn{4}{c}{R, ranks (9 cells)} & \multicolumn{4}{c}{N, noise shape (27 cells)} & \multicolumn{4}{c}{H, within a group (27 cells)} \\
\cmidrule(lr){2-5}\cmidrule(lr){6-9}\cmidrule(lr){10-13}
 & \Rate & \textcolor{.!55}{\emph{ref?}} & \Size & \ES & \Rate & \textcolor{.!55}{\emph{ref?}} & \Size & \ES & \Rate & \textcolor{.!55}{\emph{ref?}} & \Size & \ES \\
\midrule
Look-ahead (3.5) & 0.94 & \textcolor{.!55}{8/9} & 0.87 & 0.85 & 0.73 & \textcolor{.!55}{10/27} & 0.62 & 0.76 & 0.88 & \textcolor{.!55}{19/27} & 0.72 & 0.77 \\
\quad + look-back & 0.97 & \textcolor{.!55}{9/9} & 1.00 & 0.86 & 0.85 & \textcolor{.!55}{19/27} & 0.97 & 0.88 & 0.94 & \textcolor{.!55}{24/27} & 0.98 & 0.82 \\
\quad + look-back (matrix) & 0.96 & \textcolor{.!55}{9/9} & 1.00 & 0.88 & 0.76 & \textcolor{.!55}{13/27} & 0.72 & 0.88 & 0.91 & \textcolor{.!55}{22/27} & 0.82 & 0.80 \\
Look-ahead (Kumo-L) & 0.94 & \textcolor{.!55}{8/9} & 0.88 & 0.89 & 0.75 & \textcolor{.!55}{10/27} & 0.70 & 0.82 & 0.90 & \textcolor{.!55}{18/27} & 0.76 & 0.78 \\
\quad + look-back & 0.97 & \textcolor{.!55}{9/9} & 1.02 & 0.88 & 0.89 & \textcolor{.!55}{20/27} & 1.17 & 0.87 & 0.96 & \textcolor{.!55}{25/27} & 1.06 & 0.83 \\
\quad + look-back (matrix) & 0.96 & \textcolor{.!55}{9/9} & 1.02 & 0.91 & 0.79 & \textcolor{.!55}{13/27} & 0.85 & 0.93 & 0.93 & \textcolor{.!55}{22/27} & 0.89 & 0.81 \\
\midrule
FlowMGP & 0.93 & \textcolor{.!55}{8/9} & 0.88 & 0.86 & 0.82 & \textcolor{.!55}{13/27} & 0.76 & 0.63 & 0.92 & \textcolor{.!55}{20/27} & 0.74 & 0.71 \\
\midrule
EpICL & 0.91 & \textcolor{.!55}{7/9} & 0.85 & 0.93 & 0.76 & \textcolor{.!55}{14/27} & 0.70 & 0.75 & 0.91 & \textcolor{.!55}{19/27} & 0.72 & 0.74 \\
$U_n$ (3.5) & 0.98 & \textcolor{.!55}{9/9} & 1.08 & 0.88 & 0.93 & \textcolor{.!55}{22/27} & 1.54 & 1.06 & 0.97 & \textcolor{.!55}{25/27} & 1.22 & 0.87 \\
$V_n$ (3.5) & 0.98 & \textcolor{.!55}{9/9} & 1.16 & 0.89 & 0.91 & \textcolor{.!55}{22/27} & 1.24 & 0.89 & 0.98 & \textcolor{.!55}{26/27} & 1.22 & 0.84 \\
$U_n$ (Kumo-L) & 0.95 & \textcolor{.!55}{9/9} & 0.99 & 0.89 & 0.93 & \textcolor{.!55}{24/27} & 1.36 & 0.98 & 0.94 & \textcolor{.!55}{23/27} & 1.05 & 0.85 \\
$V_n$ (Kumo-L) & 0.97 & \textcolor{.!55}{9/9} & 1.09 & 0.92 & 0.87 & \textcolor{.!55}{19/27} & 1.05 & 0.88 & 0.96 & \textcolor{.!55}{25/27} & 1.10 & 0.85 \\
\midrule
Bootstrap & 0.92 & \textcolor{.!55}{8/9} & 0.92 & 1 & 0.88 & \textcolor{.!55}{18/27} & 1.18 & 1 & 0.90 & \textcolor{.!55}{17/27} & 1.00 & 1 \\
\bottomrule
\end{tabular}
\end{table}

\begin{table}[tbp]
\caption{As \cref{tab:func-full}, on the setups with a binary label, synthetic (top) and real (bottom). FlowMGP has seven of the eight real tables (without \setupname{telescope}).}
\label{tab:func-bin}
\centering
\scriptsize
\setlength{\tabcolsep}{2.6pt}
\begin{tabular}{@{}l@{\hskip 9pt}cccc@{\hskip 9pt}cccc@{\hskip 9pt}cccc@{\hskip 9pt}cccc@{}}
\toprule
\textbf{Synthetic, 4 setups} & \multicolumn{4}{c}{M, first moments (8 cells)} & \multicolumn{4}{c}{D, maps of rates (8 cells)} & \multicolumn{4}{c}{R, ranks (8 cells)} & \multicolumn{4}{c}{F, fit quality (8 cells)} \\
\cmidrule(lr){2-5}\cmidrule(lr){6-9}\cmidrule(lr){10-13}\cmidrule(lr){14-17}
 & \Rate & \textcolor{.!55}{\emph{ref?}} & \Size & \ES & \Rate & \textcolor{.!55}{\emph{ref?}} & \Size & \ES & \Rate & \textcolor{.!55}{\emph{ref?}} & \Size & \ES & \Rate & \textcolor{.!55}{\emph{ref?}} & \Size & \ES \\
\midrule
Look-ahead (3.5) & 0.90 & \textcolor{.!55}{4/8} & 0.83 & 0.93 & 0.90 & \textcolor{.!55}{4/8} & 0.81 & 0.91 & 0.92 & \textcolor{.!55}{5/8} & 1.13 & 0.65 & 0.96 & \textcolor{.!55}{8/8} & 1.14 & 0.42 \\
\quad + look-back & 0.90 & \textcolor{.!55}{4/8} & 0.83 & 0.93 & 0.90 & \textcolor{.!55}{4/8} & 0.81 & 0.91 & 0.92 & \textcolor{.!55}{5/8} & 1.15 & 0.65 & 0.97 & \textcolor{.!55}{8/8} & 1.15 & 0.42 \\
Look-ahead (Kumo-L) & 0.91 & \textcolor{.!55}{7/8} & 0.83 & 0.93 & 0.90 & \textcolor{.!55}{6/8} & 0.79 & 0.89 & 0.90 & \textcolor{.!55}{4/8} & 1.03 & 0.57 & 0.94 & \textcolor{.!55}{6/8} & 1.00 & 0.36 \\
\quad + look-back & 0.92 & \textcolor{.!55}{8/8} & 0.85 & 0.91 & 0.92 & \textcolor{.!55}{8/8} & 0.81 & 0.87 & 0.91 & \textcolor{.!55}{4/8} & 1.07 & 0.57 & 0.95 & \textcolor{.!55}{6/8} & 1.05 & 0.36 \\
\midrule
FlowMGP & 0.91 & \textcolor{.!55}{7/8} & 0.82 & 0.89 & 0.92 & \textcolor{.!55}{8/8} & 0.79 & 0.84 & 0.92 & \textcolor{.!55}{7/8} & 0.84 & 0.61 & 0.94 & \textcolor{.!55}{6/8} & 0.74 & 0.27 \\
\midrule
$U_n$ (3.5) & 0.98 & \textcolor{.!55}{8/8} & 1.12 & 0.97 & 0.98 & \textcolor{.!55}{8/8} & 1.11 & 0.95 & 0.98 & \textcolor{.!55}{8/8} & 1.75 & 0.98 & 1.00 & \textcolor{.!55}{8/8} & 1.77 & 0.59 \\
$V_n$ (3.5) & 0.98 & \textcolor{.!55}{8/8} & 1.03 & 0.90 & 0.99 & \textcolor{.!55}{8/8} & 0.98 & 0.87 & 0.89 & \textcolor{.!55}{5/8} & 1.31 & 0.91 & 0.81 & \textcolor{.!55}{2/8} & 1.08 & 0.47 \\
$U_n$ (Kumo-L) & 0.96 & \textcolor{.!55}{8/8} & 1.06 & 0.96 & 0.97 & \textcolor{.!55}{8/8} & 1.07 & 0.93 & 0.98 & \textcolor{.!55}{8/8} & 1.77 & 0.92 & 1.00 & \textcolor{.!55}{8/8} & 1.89 & 0.56 \\
$V_n$ (Kumo-L) & 0.93 & \textcolor{.!55}{8/8} & 0.90 & 0.92 & 0.92 & \textcolor{.!55}{8/8} & 0.84 & 0.88 & 0.94 & \textcolor{.!55}{6/8} & 1.05 & 0.59 & 0.97 & \textcolor{.!55}{8/8} & 1.02 & 0.34 \\
\midrule
Bootstrap & 0.91 & \textcolor{.!55}{6/8} & 0.92 & 1 & 0.90 & \textcolor{.!55}{5/8} & 0.91 & 1 & 0.70 & \textcolor{.!55}{3/8} & 0.82 & 1 & 0.44 & \textcolor{.!55}{0/8} & 0.87 & -- \\
\midrule
\textbf{Real, 8 setups} & \multicolumn{4}{c}{M, first moments (16 cells)} & \multicolumn{4}{c}{D, maps of rates (16 cells)} & \multicolumn{4}{c}{R, ranks (16 cells)} & \multicolumn{4}{c}{F, fit quality (16 cells)} \\
\cmidrule(lr){2-5}\cmidrule(lr){6-9}\cmidrule(lr){10-13}\cmidrule(lr){14-17}
 & \Rate & \textcolor{.!55}{\emph{ref?}} & \Size & \ES & \Rate & \textcolor{.!55}{\emph{ref?}} & \Size & \ES & \Rate & \textcolor{.!55}{\emph{ref?}} & \Size & \ES & \Rate & \textcolor{.!55}{\emph{ref?}} & \Size & \ES \\
\midrule
Look-ahead (3.5) & 0.97 & \textcolor{.!55}{15/16} & 2.03 & 0.88 & 0.94 & \textcolor{.!55}{13/16} & 2.07 & 0.79 & 0.92 & \textcolor{.!55}{12/16} & 1.31 & 0.77 & 0.92 & \textcolor{.!55}{12/16} & 1.10 & 0.58 \\
\quad + look-back & 0.97 & \textcolor{.!55}{15/16} & 2.06 & 0.90 & 0.94 & \textcolor{.!55}{13/16} & 2.09 & 0.78 & 0.93 & \textcolor{.!55}{12/16} & 1.37 & 0.80 & 0.93 & \textcolor{.!55}{12/16} & 1.13 & 0.59 \\
Look-ahead (Kumo-L) & 0.97 & \textcolor{.!55}{14/16} & 2.05 & 0.90 & 0.94 & \textcolor{.!55}{13/16} & 2.11 & 0.80 & 0.91 & \textcolor{.!55}{11/16} & 1.29 & 0.77 & 0.90 & \textcolor{.!55}{10/16} & 1.11 & 0.64 \\
\quad + look-back & 0.98 & \textcolor{.!55}{15/16} & 2.12 & 0.97 & 0.95 & \textcolor{.!55}{14/16} & 2.16 & 0.80 & 0.93 & \textcolor{.!55}{12/16} & 1.36 & 0.77 & 0.93 & \textcolor{.!55}{12/16} & 1.16 & 0.60 \\
\midrule
FlowMGP & 0.99 & \textcolor{.!55}{14/14} & 2.39 & 0.91 & 0.98 & \textcolor{.!55}{12/14} & 2.42 & 0.76 & 0.97 & \textcolor{.!55}{14/14} & 1.56 & 0.85 & 0.97 & \textcolor{.!55}{14/14} & 1.53 & 0.73 \\
\midrule
$U_n$ (3.5) & 0.98 & \textcolor{.!55}{15/16} & 2.17 & 1.04 & 0.95 & \textcolor{.!55}{14/16} & 2.19 & 0.84 & 0.95 & \textcolor{.!55}{13/16} & 1.48 & 0.76 & 0.97 & \textcolor{.!55}{15/16} & 1.33 & 0.62 \\
$V_n$ (3.5) & 0.99 & \textcolor{.!55}{15/16} & 2.19 & 1.02 & 0.95 & \textcolor{.!55}{14/16} & 2.17 & 0.80 & 0.96 & \textcolor{.!55}{14/16} & 1.52 & 0.85 & 0.98 & \textcolor{.!55}{14/16} & 1.28 & 0.63 \\
$U_n$ (Kumo-L) & 0.98 & \textcolor{.!55}{15/16} & 2.11 & 0.92 & 0.95 & \textcolor{.!55}{14/16} & 2.22 & 0.78 & 0.93 & \textcolor{.!55}{13/16} & 1.41 & 0.72 & 0.93 & \textcolor{.!55}{13/16} & 1.27 & 0.61 \\
$V_n$ (Kumo-L) & 0.98 & \textcolor{.!55}{15/16} & 2.16 & 0.96 & 0.96 & \textcolor{.!55}{14/16} & 2.20 & 0.81 & 0.95 & \textcolor{.!55}{13/16} & 1.45 & 0.78 & 0.95 & \textcolor{.!55}{14/16} & 1.25 & 0.58 \\
\midrule
Bootstrap & 0.98 & \textcolor{.!55}{15/16} & 2.21 & 1 & 0.98 & \textcolor{.!55}{15/16} & 2.40 & 1 & 0.89 & \textcolor{.!55}{11/16} & 1.34 & 1 & 0.83 & \textcolor{.!55}{7/16} & 1.33 & 1 \\
\bottomrule
\end{tabular}
\end{table}

%% file: sections_v2/app_head.tex
\section{Comparison with EpICL's Head}
\label{app:head}
EpICL \citep{braun2026epicl} trains a head for the joint law of the labels on the trunk of Kumo-L. It is a baseline on
the benchmarks (\cref{tab:main,tab:unseen}), on the conjugate tables (\cref{tab:cw}) and with few labels
(App.~\ref{app:fewlabels}). The two experiments here ask what the head adds to its trunk, and where its continuous law
of the labels fails.

\subsection{The Same Network with and without the Head}
\label{app:head-trunk}
\paragraph{What is tested.} The comparison with EpICL in App.~\ref{app:fewlabels} pairs two networks, so it cannot say
what the trained head adds to its trunk. Here both methods start from the same forward pass of the same trunk. The
look-ahead, without the look-back, runs on Kumo-L with one estimator, and EpICL runs with one estimator. The two differ
only in where the joint law of the labels comes from, the look-ahead's update of the trunk's own predictions or the
trained head. We ask whether the head gives better intervals than the look-ahead gets from the same trunk. The measure
is the ratio of the two interval scores (App.~\ref{app:fewlabels}), the look-ahead's over the head's, so that a ratio
below 1 favors the look-ahead. As there, the look-ahead is ahead where the 90\,\% interval of the ratio lies below 1,
behind where it lies above 1, and level otherwise.

\paragraph{Real tables.} The targets are the coefficients of the working model on the benchmark's nine real regression
setups and on the ten additional tables, and the slopes in the setting of App.~\ref{app:fewlabels} with 30, 100 and
300 labels. In all five settings, the look-ahead is level with the head or ahead of it, and it covers 0.89 to 0.95
of the targets against the head's 0.86 to 0.91 (\cref{tab:sametrunk-real}). With 300 labels, the look-ahead fails on
one table, where it covers 0.70 of the slopes against the head's 0.96. On the benchmark's seven synthetic setups the
head is ahead, and on the nine real setups EpICL's released ensemble of 16 estimators is slightly ahead of the
look-ahead.

\paragraph{Tables with a known truth.} On real tables, the truth at single rows is unknown. We therefore draw tables
whose regression function is linear or a draw from a Gaussian process, with standard normal noise. Four standard
normal covariates describe 30 or 100 labeled rows and a pool of 500. The pool shares the distribution of the labeled
rows, is shifted by three standard deviations in one covariate, or holds a group that is rare or absent among the
labeled rows. This gives 16 cells of 40 tables, and we draw two independent sets of them. \cref{tab:sametrunk} counts the cells in which the look-ahead is ahead of, level with or
behind the head, for four targets. For the coefficients, the look-ahead is never behind the head, while the head is
ahead at single rows in most cells. The calibration at single rows points to the diagonal of the look-ahead's matrix
$C$, the reaction of a row to its own copy, as the unreliable part of this trunk's update. A coefficient hardly
depends on it. Kumo-L's pull toward a copied row is the largest among the networks we use ($\psi=0.25$ in
regression, \cref{tab:copy}), so the weak diagonal may belong to this trunk and not to the look-ahead. The single rows
have not been compared on a second network.

\paragraph{Cost.} The head needs one forward pass, under a second per table. The look-ahead takes under two seconds
per table on the benchmark, and about one to four minutes with a pool of 500 rows.

\begin{table}[htbp]
\centering\footnotesize\setlength{\tabcolsep}{5pt}
\caption{The look-ahead on Kumo-L against EpICL's head on the same forward pass (App.~\ref{app:head-trunk}). Ratio: the
look-ahead's interval score over the head's with its 90\,\% interval, where below 1 favors the look-ahead. Coverage:
share of the targets inside the intervals.}
\label{tab:sametrunk-real}
\begin{tabular}{@{}lccc@{}}
\toprule
 & & \multicolumn{2}{c}{Coverage} \\
\cmidrule(l){3-4}
Setting & Ratio & look-ahead & head \\
\midrule
\multicolumn{4}{@{}l}{\emph{Real tables, against the head}} \\
Benchmark, nine regression setups & 0.99 [0.96, 1.03] & 0.91 & 0.90 \\
Additional tables, ten & 0.97 [0.91, 1.02] & 0.89 & 0.86 \\
Few labels, 30 & 0.94 [0.88, 0.99] & 0.95 & 0.91 \\
Few labels, 100 & 0.96 [0.84, 1.09] & 0.94 & 0.91 \\
Few labels, 300 & 1.08 [0.94, 1.28] & 0.91 & 0.91 \\
\addlinespace
\multicolumn{4}{@{}l}{\emph{Synthetic setups, against the head}} \\
Benchmark, seven regression setups & 1.12 [1.10, 1.14] & 0.85 & 0.93 \\
\addlinespace
\multicolumn{4}{@{}l}{\emph{Real tables, against EpICL as released (16)}} \\
Benchmark, nine regression setups & 1.02 [1.01, 1.04] & 0.91 & 0.91 \\
\bottomrule
\end{tabular}
\end{table}

\begin{table}[htbp]
\centering\footnotesize\setlength{\tabcolsep}{4pt}
\caption{As \cref{tab:sametrunk-real}, on the tables with a known truth. Number of the 16 cells in which the
look-ahead is ahead of, level with or behind the head.}
\label{tab:sametrunk}
\begin{tabular}{@{}lcccccc@{}}
\toprule
 & \multicolumn{3}{c}{First set} & \multicolumn{3}{c}{Second set} \\
\cmidrule(lr){2-4}\cmidrule(l){5-7}
Target & ahead & level & behind & ahead & level & behind \\
\midrule
Coefficients of the working model & 2 & 14 & 0 & 6 & 10 & 0 \\
Mean over the pool & 4 & 10 & 2 & 4 & 9 & 3 \\
Single pool rows & 3 & 4 & 9 & 3 & 3 & 10 \\
Single labeled rows & 0 & 3 & 13 & 1 & 3 & 12 \\
\bottomrule
\end{tabular}
\end{table}

\subsection{Labels with Few Values}
\label{app:head-atoms}
\paragraph{What is tested.} EpICL's head returns a continuous law of the labels, which its authors expect to fit
labels with atoms poorly
\citep[Secs.~4.1 and~6]{braun2026epicl}. We test whether this shows in the coefficients. The look-ahead on Kumo-L is
compared with the head on the same forward pass (App.~\ref{app:head-trunk}) and with the two released models, EpICL
and KumoL-Epi, with 16 estimators each. KumoL-Epi is the copula version that the authors recommend where the marginals
matter most \citep[Sec.~4.1]{braun2026epicl}. Its marginals are the 999 quantiles of Kumo-L.

\paragraph{Labels.} We use three kinds of labels with few values. First, the labels of the benchmark's real setups and
of the additional tables are cut into five ordered levels, with equal shares (fewer levels where labels tie) or with
the unequal shares of a real rating (0.09, 0.28, 0.40, 0.20 and 0.03, those of \setupname{LEV}). Second, the same
labels are reduced to their excess over the median, which sets half of them to zero. One table, whose stored rows do
not reproduce its truth, is left out, so 18 tables remain. Third, four public tables from
OpenML \citep{bischl2021openml} have labels that are ordinal by nature, \setupname{LEV}, \setupname{SWD},
\setupname{ERA} and \setupname{ESL}, with 488 to 1000 rows, four to ten inputs and 4 to 9 levels. From each, 50
labeled rows are drawn 100 times, and 100 labeled rows on the three tables with 1000 rows. For these tables,
\cref{tab:atoms} gives the geometric mean of the per-table ratios and the number of tables on which the look-ahead is
ahead, by the 90\,\% bootstrap interval over the draws. The truth is always the least-squares fit of the new label
over all rows of a table. The first two kinds are also run in the setting of App.~\ref{app:fewlabels}, with 30 or 100
labels and a pool of 500 rows on 7 tables, where the targets are the slopes.

\paragraph{Results.} With the cut levels, with either set of shares, the look-ahead is ahead of all three models
(\cref{tab:atoms}). Its interval score is below the head's and below EpICL's on every one of the 18 tables. On the
original labels, it is level with the head on the benchmark's real setups and on the additional tables
(\cref{tab:sametrunk-real}). On the public tables, it is ahead of all three models on each of the four. The three
models are overconfident on these labels. They cover 0.82 to 0.87 of the coefficients against the look-ahead's 0.91
to 0.93. With the cut levels, the look-ahead's intervals are 12\,\% wider than the head's (equal shares) and 17 and
22\,\% wider than KumoL-Epi's. The copula version helps EpICL with the cut levels, where EpICL's interval score is 1.06
and 1.08 times KumoL-Epi's, but the look-ahead stays ahead of it. With half of the labels at zero, the look-ahead is
ahead of the head and of KumoL-Epi on the benchmark but level with EpICL as released. In the setting with a pool, the look-ahead is ahead with five levels and 30 labels and not ahead in the
other cells. Four small public tables are not a survey of ordinal data, but they agree with the controlled test on
the cut levels.

\begin{table}[htbp]
\centering\footnotesize\setlength{\tabcolsep}{4pt}
\caption{Labels with few values: the look-ahead on Kumo-L against EpICL's head and the two released models
(App.~\ref{app:head-atoms}). Ratio of the interval scores with its 90\,\% interval, where below 1 favors the look-ahead,
and for the public tables the number of tables on which it is ahead. Coverage: the look-ahead, the head, EpICL and
KumoL-Epi, in this order.}
\label{tab:atoms}
\begin{tabular}{@{}lcccc@{}}
\toprule
 & \multicolumn{3}{c}{The look-ahead against} & \\
\cmidrule(lr){2-4}
Setting & the head & EpICL (16) & KumoL-Epi (16) & Coverage \\
\midrule
\multicolumn{5}{@{}l}{\emph{Five levels of equal share}} \\
Benchmark & 0.87 [0.85, 0.90] & 0.90 [0.88, 0.92] & 0.95 [0.93, 0.98] & 0.911 / 0.858 / 0.866 / 0.865 \\
Pool, 30 labels & 0.88 [0.81, 0.95] & 0.92 [0.84, 1.00] & 0.91 [0.83, 0.98] & 0.943 / 0.880 / 0.885 / 0.881 \\
Pool, 100 labels & 0.84 [0.72, 1.00] & 0.87 [0.75, 1.00] & 0.92 [0.80, 1.07] & 0.938 / 0.852 / 0.863 / 0.875 \\
\addlinespace
\multicolumn{5}{@{}l}{\emph{Five levels with the shares of a rating}} \\
Benchmark & 0.84 [0.81, 0.87] & 0.87 [0.84, 0.89] & 0.93 [0.90, 0.96] & 0.917 / 0.842 / 0.850 / 0.860 \\
\addlinespace
\multicolumn{5}{@{}l}{\emph{Ordinal labels of public tables}} \\
Four tables, 50 labels & 0.78 (4 of 4) & 0.78 (4 of 4) & 0.80 (4 of 4) & 0.911 / 0.820 / 0.820 / 0.825 \\
Three tables, 100 labels & 0.78 (3 of 3) & 0.78 (3 of 3) & 0.77 (3 of 3) & 0.926 / 0.820 / 0.820 / 0.816 \\
\addlinespace
\multicolumn{5}{@{}l}{\emph{Half of the labels at zero}} \\
Benchmark & 0.95 [0.92, 0.98] & 0.98 [0.95, 1.01] & 0.97 [0.95, 0.99] & 0.892 / 0.872 / 0.879 / 0.858 \\
Pool, 30 labels & 1.05 [0.95, 1.17] & 1.09 [1.00, 1.18] & 1.01 [0.94, 1.07] & 0.932 / 0.890 / 0.909 / 0.898 \\
Pool, 100 labels & 0.90 [0.76, 1.05] & 0.98 [0.84, 1.13] & 0.95 [0.84, 1.09] & 0.941 / 0.855 / 0.880 / 0.868 \\
\bottomrule
\end{tabular}
\end{table}

%% file: sections_v2/app_clt.tex
\section{Comparison with the Predictive Central Limit Theorem (\texorpdfstring{$U_n$ and $V_n$}{U\_n and V\_n})}
\label{app:clt}
\citet{fortini2026decomposition} estimate the covariance of the regression function for TabPFN from a predictive
central limit theorem, with two estimators: $U_n$ from the movement of the predictions after a single appended
observation, and $V_n$ from their movement along the observed rows. Both are consistent as $n$ grows. The look-ahead
also appends one observation, but weights the reaction by the label's deviation from its mean. We put both estimators
into the look-ahead's read-out, so that only the covariance differs.

\subsection{The Estimators and Their Cost}
\label{app:clt-impl}
With $D_{ik}$ the change of the means at the observed rows after row $i$ is appended with the label at quadrature
node $k$, and $w_k$ the node's weight, $U_n=\sum_i\sum_kw_kD_{ik}D_{ik}^\top$. It uses the look-ahead's network calls
and no further ones. For $V_n$, let $\Delta_k$ be the step of the means when the $k$-th row of a random order joins
the table. Then $V_n/n=\sum_{k=2}^{n}k^2\Delta_k\Delta_k^\top/\bigl(n(n-1)\bigr)$, which we average over five random
orders, at $5(n-2)$ further calls on prefixes of the table. Both matrices pass through the look-ahead's read-out in the
limit (App.~\ref{app:la-matrix}) with the same center, urn weights and random numbers, so that only the covariance
differs. In the setting with few labels, $V_n$ runs at its authors' setting instead (App.~\ref{app:fewlabels}). Per
posterior, $U_n$ takes the look-ahead's time and $V_n$ two to three times as long (\cref{sec:cost}).

\paragraph{$V_n$ and the look-back.} Of the two estimators, $V_n$ is the closer to the look-back
(\cref{sec:la-lookback}): both read how the predictions respond to the observed rows with their observed labels, where
the look-ahead and $U_n$ use labels from the predictive. They differ in where they read it. $V_n$ takes the step of
the predictions when the $k$-th row joins the first $k-1$ and rescales it by $k$. It therefore depends on the order of
the rows, and it calls the TFM on tables of two, three and more rows, where a rule that shrinks toward its prior moves
less than this scaling assumes, while the jump of a row's prediction toward its own label inflates it at the labeled
rows (App.~\ref{app:clt-exact}). The jackknife removes rows from the full table, so no order enters, and every call
has nearly the size $n$ at which the posterior is wanted. It is justified as a jackknife of the center, a smooth
function of i.i.d.\ rows, and needs no coherence of the rule, whereas the predictive central limit theorem behind
$V_n$ rests on martingale conditions that TabPFN violates \citep{fortini2026decomposition}. Finally, $V_n$ is the
estimate itself, and the look-back is a lower bound for the look-ahead's width. Neither dominates on our benchmarks
(App.~\ref{app:clt-nets}).
\par

\subsection{On TabPFN~3.5 and Kumo-L}
\label{app:clt-nets}
$U_n$ and $V_n$ are rows of every benchmark table, on both networks. On the main benchmark, each reaches the
reference on 26 of the 28 setups on both networks, and the look-ahead with the look-back on 27
(\cref{tab:main,tab:main-syn,tab:setup-rate}). The three differ in the \Size and the \ES.

In regression, $U_n$ and $V_n$ cover at least as often as the look-back, with larger sets, except $U_n$ on Kumo-L,
which reaches 5 of the 10 wider tables against 6 and has smaller sets there and on the synthetic setups. On the additional tables,
their \Size is 2.0 to 3.2 against the look-back's 1.4 and 1.5, at an \ES of 0.87 to 0.92 against 0.84 and 0.86
(\cref{tab:unseen}). On the conjugate tables, where the exact posterior is known, $U_n$ has 1.4 to 5.2 and $V_n$ 1.7
to 3.7 times the exact variance on TabPFN~3.5, more at $n=200$ than at $n=20$, and the matrix form of the look-back
1.1 to 1.8
(\cref{tab:cw}). On the wider tables, the larger sets pay in coverage for $V_n$ on TabPFN~3.5, which reaches the
reference on 9 of the 10 regression tables at a \Size of 3.3, where the look-back reaches 6 at 2.1.

With binary labels, the three are level in the \Rate on the real tables. $V_n$ on TabPFN~3.5 has the lowest \ES of the
three on the additional and the wider tables (0.33 and 0.31, against 0.35 and 0.34 for the look-back), with sets 1.4
and 1.2 times the look-back's. $U_n$'s sets are about twice the look-back's there. On the synthetic setups, $V_n$ on
TabPFN~3.5 misses \setupname{GMM(0)} (\Rate 0.63 against a reference of 0.91), as the look-back does (0.79), and
$U_n$ covers it with sets nearly four times the look-back's.

At small $n$ the estimators are too narrow, as the exact predictive below predicts. On Kumo-L at $n=20$, $U_n$
has 0.58 and 0.82 of the exact variance and covers 0.74 and 0.77 of the coefficients (\cref{tab:cw}). With 30 labels
and a pool, $V_n$'s intervals cover 0.83 and 0.66 (\cref{tab:fewlabels}).

\subsection{On Rules with a Known Posterior}
\label{app:clt-exact}
\paragraph{The exact one-step predictive.} On the conjugate tables of App.~\ref{app:cw} with $d=10$, the three
estimators can run on the exact one-step predictive in place of a network. The look-ahead then returns the exact
posterior variance of the coefficients at every $n$ (Proposition~\ref{prop:identity}). $U_n$ is too small at small
$n$, with 0.43, 0.72, 0.85 and 0.92 of the exact variance at $n=20$, 50, 100 and 200 (median over 100 tables), and
$V_n$ scatters around it (0.61, 0.95, 1.07 and 1.08). On TabPFN~3.5, both lie far above the exact variance
(\cref{tab:cw}).
There, the part of the network's reaction that does not depend on the appended label carries most of $U_n$'s excess.
Without it, $U_n$ has 0.52, 0.78, 1.02 and 1.35 of the exact variance, from 1.38, 3.22, 4.49 and 5.20. On Kumo-L it
carries a third of the excess at $n=20$ and about two thirds from $n=50$ on (0.69, 1.45, 1.50 and 1.16, from 0.82, 2.89,
2.83 and 1.58). The look-ahead is linear in the reaction and centered
by the label's deviation, so this part drops out (Proposition~\ref{prop:drift}).

\paragraph{The three parts of the reaction.} Summed over the rows, Proposition~\ref{prop:split} splits $U_n$ into the
squares of the drift, the gain and the remainder (remark (i) of App.~\ref{app:proof-split}), and \cref{tab:split} gives their
shares on the conjugate tables. The identity holds up to
rounding on every table. On the exact one-step predictive, drift and remainder are zero, so all of $U_n$ is the gain's
part. On TabPFN~3.5, the drift carries about half to two thirds of $U_n$'s variance of the coefficients and the
remainder up to a quarter, most at $d=10$. On Kumo-L, the gain has the largest share in most cells, and the remainder
reaches 0.38. For the means at the rows, the gain's share is smaller than for the coefficients in every cell. The
gain's part of $U_n$, $C^\top V^{-1}C$, has 0.79 to 1.07 times the look-ahead's variance of the coefficients, so
what $U_n$ has beyond the look-ahead is the drift and the remainder. On the benchmark's regression setups, TabPFN~3.5
shows the same picture: the drift has 0.55 to 0.81 of $U_n$'s variance of the coefficients on the real setups and 0.47
to 0.54 on the synthetic ones, the gain 0.17 to 0.40 and 0.23 to 0.27, and the remainder 0.02 to 0.20 and 0.22 to 0.25
(range over the setups of the median over 100 repetitions). On Kumo-L, the gain has the largest share on most setups
(0.36 to 0.81 and 0.47 to 0.51), the drift has 0.07 to 0.37 and 0.09 to 0.13, and the remainder 0.11 to 0.42 and 0.36
to 0.42. On these setups, the gain's part of $U_n$ has 0.66 to 1.38 times the look-ahead's variance.

On the conjugate tables, the exact rule has neither drift nor remainder, so both are errors of the networks there. A
sizeable part of the reaction depends on the label but not linearly; the look-ahead does not read it, and $U_n$
counts it as variance, as it does the drift. The split does not say which width is right: the look-ahead reads the
gain alone and is too narrow at small $n$ (\cref{tab:cw}), which the look-back corrects. With three label values per
row, the remainder is the curvature of the move over them (remark (ii) of App.~\ref{app:proof-split}), so a remainder that is odd in
the label does not show.

\paragraph{The two factors of the look-ahead's error.} Against a posterior $\Pi$, the look-ahead's matrix is off by
the product of two factors, the rule's predictive variance and its gain, each relative to its value under $\Pi$
(remark (v) of App.~\ref{app:proof-identity}); drift and remainder do not enter. On
the conjugate tables, $\Pi$ is the exact posterior, so each factor can be computed alone on every table. The variance
factor belongs to a rule with the network's predictive variances and Bayes' gains, whose look-ahead matrix has the
entries $(v_i/v_i^{\Pi})\,\Cov(\mu_i,\mu_j\mid D)$. The gain factor belongs to a rule with the exact predictive
variances and the network's gains, with the entries $(v_i^{\Pi}/v_i)\,C_{ij}$. Both are reported as the look-ahead
itself is, as variance of the coefficients relative to the exact posterior's (\cref{tab:factors}). On the exact
one-step predictive, both factors are 1 in every cell. At the rows, the two multiply to the look-ahead's error exactly;
for the coefficients, the look-ahead's ratio is 0.98 to 1.01 times their product in all cells but one (0.87 for
TabPFN~3.5 at $d=10$ and $n=20$).

Where the look-ahead has less than half of the exact variance, at $n=20$ on Kumo-L and at $d=10$ with $n\le50$ on
TabPFN~3.5, the network's predictive is too narrow at the observed rows: the variance factor is 0.21 to 0.54, and
the gain factor is 0.78 to 1.41, above 1 for both networks at $d=10$ and $n=20$. The shortfall of the look-ahead on
small tables is thus mostly an error of the predictive that the network returns in a single call, and not of its
reaction to an appended row. In the other cells, the variance factor is 0.83 to 1.06 and the gain factor 0.84 to
0.99, and neither is the larger error throughout. From $n=50$, the gain factor is 0.87 to 0.99 on both networks. These
factors need the exact posterior and so exist on the conjugate tables only. At single rows, the picture differs: the
network's gain $b_{ii}$ is 1.5 to 3.9 times Bayes' gain (median over the rows, then over the tables), so a prediction
follows the label of its own copy more closely than under the linear model, and from $n=50$, $C_{ii}$ is 1.3 to 3.6
times the exact posterior variance of $\mu_i$. The coefficients average over the rows, and this excess does not
reach their variance.

The look-ahead asks for these two factors alone, and $U_n$ for a reaction without drift and with Bayes' remainder as
well (\cref{sec:la-rollout}). With 100 rows or more, the look-ahead's variance is 0.75 to 1.02 times the exact one on
both networks, and $U_n$ is at 1.3 to 5.2 times; with 20 and 50 rows, the look-ahead is too narrow (0.26 to 0.92), and
$U_n$ ranges from 0.58 to 3.2 (\cref{tab:cw}).
\par

\begin{table}[htbp]
\centering\footnotesize\setlength{\tabcolsep}{5pt}
\caption{The three parts of the reaction on the conjugate tables (Proposition~\ref{prop:split}): shares of the drift,
the gain and the remainder in $U_n$, for the variance of the coefficients and for the means at the rows (trace), and
the gain's part of $U_n$ relative to the look-ahead's variance of the coefficients. Median over 100 tables; the shares
add to 1 on each table.}
\label{tab:split}
\begin{tabular}{@{}rrccccccc@{}}
\toprule
 & & \multicolumn{3}{c}{Coefficients} & \multicolumn{3}{c}{Rows} & \\
\cmidrule(lr){3-5}\cmidrule(lr){6-8}
$d$ & $n$ & drift & gain & remainder & drift & gain & remainder & gain / look-ahead \\
\midrule
\multicolumn{9}{@{}l}{\emph{TabPFN~3.5}} \\
3 & 20 & 0.48 & 0.34 & 0.15 & 0.69 & 0.14 & 0.16 & 0.79 \\
3 & 50 & 0.58 & 0.37 & 0.05 & 0.83 & 0.07 & 0.10 & 0.91 \\
3 & 100 & 0.54 & 0.44 & 0.01 & 0.91 & 0.05 & 0.01 & 0.94 \\
3 & 200 & 0.51 & 0.48 & 0.01 & 0.95 & 0.04 & 0.01 & 0.96 \\
10 & 20 & 0.54 & 0.22 & 0.23 & 0.56 & 0.18 & 0.24 & 0.92 \\
10 & 50 & 0.68 & 0.17 & 0.14 & 0.81 & 0.06 & 0.12 & 0.96 \\
10 & 100 & 0.69 & 0.20 & 0.10 & 0.83 & 0.05 & 0.13 & 0.95 \\
10 & 200 & 0.66 & 0.25 & 0.09 & 0.77 & 0.06 & 0.17 & 1.07 \\
\midrule
\multicolumn{9}{@{}l}{\emph{Kumo-L}} \\
3 & 20 & 0.19 & 0.59 & 0.21 & 0.24 & 0.34 & 0.38 & 0.79 \\
3 & 50 & 0.34 & 0.48 & 0.16 & 0.65 & 0.08 & 0.27 & 0.97 \\
3 & 100 & 0.32 & 0.52 & 0.15 & 0.62 & 0.08 & 0.30 & 1.03 \\
3 & 200 & 0.16 & 0.77 & 0.08 & 0.53 & 0.18 & 0.30 & 1.01 \\
10 & 20 & 0.12 & 0.50 & 0.38 & 0.08 & 0.41 & 0.48 & 1.05 \\
10 & 50 & 0.48 & 0.31 & 0.20 & 0.69 & 0.08 & 0.24 & 0.92 \\
10 & 100 & 0.45 & 0.33 & 0.18 & 0.68 & 0.05 & 0.27 & 0.92 \\
10 & 200 & 0.26 & 0.61 & 0.12 & 0.61 & 0.08 & 0.30 & 0.95 \\
\bottomrule
\end{tabular}
\end{table}

\begin{table}[htbp]
\centering\footnotesize\setlength{\tabcolsep}{5pt}
\caption{The two factors of the look-ahead's error on the conjugate tables (remark (v) of
App.~\ref{app:proof-identity}): variance of the coefficients relative to the exact posterior's, for the look-ahead,
for a rule with the network's predictive variances and Bayes' gains (variance), and for a rule with the exact
predictive variances and the network's gains (gain). Median over 100 tables.}
\label{tab:factors}
\begin{tabular}{@{}rrcccccc@{}}
\toprule
 & & \multicolumn{3}{c}{TabPFN~3.5} & \multicolumn{3}{c}{Kumo-L} \\
\cmidrule(lr){3-5}\cmidrule(lr){6-8}
$d$ & $n$ & look-ahead & variance & gain & look-ahead & variance & gain \\
\midrule
3 & 20 & 0.71 & 0.93 & 0.84 & 0.35 & 0.45 & 0.78 \\
3 & 50 & 0.92 & 1.03 & 0.92 & 0.81 & 0.94 & 0.89 \\
3 & 100 & 0.99 & 1.04 & 0.97 & 0.97 & 1.00 & 0.97 \\
3 & 200 & 0.99 & 1.03 & 0.97 & 0.98 & 1.00 & 0.99 \\
10 & 20 & 0.26 & 0.21 & 1.41 & 0.38 & 0.28 & 1.30 \\
10 & 50 & 0.43 & 0.54 & 0.87 & 0.81 & 0.95 & 0.88 \\
10 & 100 & 0.75 & 0.83 & 0.91 & 0.98 & 1.06 & 0.94 \\
10 & 200 & 0.91 & 0.94 & 0.99 & 1.02 & 1.03 & 0.99 \\
\bottomrule
\end{tabular}
\end{table}

\paragraph{Why $V_n$ is too narrow at small $n$.} The weight $k^2$ in $V_n$ (App.~\ref{app:clt-impl}) treats the
change $\Delta_k$ of the means at the $k$-th row as if it were of order $1/k$. Under a Bayesian rule whose prior is
worth $c$ rows, that is, counts like $c$ observed rows, the change is about $1/(k+c)$, and $k^2$ underweights it. For
the mean of a normal sample, averaged over data sets drawn from the prior,
\[ \frac{\E[V_n/n]}{\Var(\theta\mid D)}=\frac{n+c}{n(n-1)}\sum_{k=2}^{n}\frac{k^2}{(k-1+c)(k+c)}, \]
which is below 1 from $c=1$ on (0.64 for $c=5$ at $n=30$) and approaches 1 only as $n$ grows well past $c$. At the
labeled rows, a second effect pulls the other way: when a row joins, the prediction at that row jumps toward its own
label, and the weight $k^2$ counts the jump as posterior movement. Unlabeled rows in the target, as in
\cref{sec:fewlabels}, dilute these jumps.

\cref{tab:clt-exact} runs $V_n$ and the look-ahead on rules with a known posterior, Bayesian linear regression with a
prior worth $c$ rows and Gaussian processes with a squared-exponential kernel of length scale $\ell$ and signal
variance 1. The covariates are $x\sim\mathcal N(0,I_4)$, the regression function is drawn from the rule's prior, and
the noise variance is 1 unless stated. The target is the slope vector of the least-squares projection of the regression
function at the labeled rows, or at these and 500 unlabeled rows. A cell is the variance from $V_n$ relative to the
exact one, averaged over the four slopes and 40 tables, so values below 1 mean intervals that are too narrow.

On every table where we ran it, the look-ahead returns the exact posterior covariance. $V_n$ follows the formula once
the prior is worth 10 rows or more, and it is too narrow for the Gaussian processes in the same way. At 30 labeled
rows, its 95\,\% intervals then cover 0.61 to 0.80 of the slopes, against 0.93 to 0.95 for the exact posterior. For
$c=3$, it is about unbiased, so the normal-mean picture does not carry over to a prior this weak in five dimensions.
With nearly noise-free labels, the jumps make $V_n$ too large, less so once the unlabeled rows enter the target.

\begin{table}[htbp]
\centering\footnotesize\setlength{\tabcolsep}{4pt}
\caption{$V_n$ on rules with a known posterior (App.~\ref{app:clt-exact}): variance of the slopes from $V_n$ relative
to the exact one, where 1 is ideal. The look-ahead equals the exact posterior in every cell.}
\label{tab:clt-exact}
\begin{tabular}{@{}lcccccc@{}}
\toprule
 & \multicolumn{3}{c}{Labeled rows, $n$} & \multicolumn{3}{c}{Plus 500 unlabeled} \\
\cmidrule(lr){2-4}\cmidrule(l){5-7}
Rule & 30 & 100 & 300 & 30 & 100 & 300 \\
\midrule
Linear, $c=3$ & 1.06 & 1.05 & 1.06 & 0.99 & 1.00 & 1.03 \\
Linear, $c=10$ & 0.49 & 0.75 & 0.89 & 0.52 & 0.74 & 0.89 \\
Linear, $c=30$ & 0.24 & 0.47 & 0.69 & 0.27 & 0.47 & 0.71 \\
Gaussian process, $\ell=2$ & 0.52 & 0.79 & 0.93 & 0.43 & 0.70 & 0.84 \\
Gaussian process, $\ell=4$ & 0.33 & 0.59 & 0.78 & 0.29 & 0.56 & 0.76 \\
Gaussian process, $\ell=2$, noise 0.1 & 2.62 & 2.39 & 1.92 & 1.22 & 1.46 & 1.54 \\
\bottomrule
\end{tabular}
\end{table}

%% file: sections_v2/app_other_tfms.tex
\section{Analysis of Other TFMs}
\label{sec:quality}
The main text runs the look-ahead on TabPFN~3.5 and Kumo-L. This appendix gives the check by which we chose the two
among nine networks, and the benchmark with TabPFN~v2, the network of \citet{ng2026tabmgp}.

\subsection{Copy Check}
\label{app:copy}
Every row that the look-ahead appends duplicates an observed row, and the prediction it reads is at observed rows. A
network that hands a duplicated row its twin's label thus returns the reaction of a lookup, not of a posterior.
Predictive resampling needs the same property, since its urn repeats observed rows as well.

\paragraph{Protocol.} We draw 256 tables with $n=50$ rows and $d$ uniform on 1 to 5, with standard normal covariates
and a direction $w$ uniform on the unit sphere. In regression, $y=x^\top w+\varepsilon$ with
$\varepsilon\sim\mathcal N(0,0.5^2)$, and with binary labels $y\sim\mathrm{Bernoulli}(\sigma(2x^\top w))$. In every
table, one row $i$ is drawn at random, and the network predicts at $x_i$ twice, with row $i$ in the context and with
row $i$ removed. Over the tables, let $e_{\mathrm w}$ and $e_{\mathrm o}$ be the mean absolute errors of the two
predictive means at the label $y_i$, and $p_{\mathrm w}$ and $p_{\mathrm o}$ the mean probabilities that the two
predictives give $y_i$. The pull toward the twin's label is
\[ \psi=1-\frac{e_{\mathrm w}}{e_{\mathrm o}}\ \text{(regression)},\qquad
\psi=\frac{p_{\mathrm w}-p_{\mathrm o}}{1-p_{\mathrm o}}\ \text{(binary labels)}. \]
In regression, $\rho$ is the median ratio of the two predictive variances. A
Bayesian predictive moves by one observation's worth, so $\psi$ is about $(d+1)/n$ and $\rho$ slightly below 1.
A network copies if $\psi>0.4$ or $\rho<0.5$, does not copy if $\psi<0.3$ and $\rho>0.7$, and copies partly otherwise,
with binary labels by $\psi$ alone (\cref{tab:copy}). Every network runs as in the look-ahead, with one forward pass
per call in single precision and the means and variances that the look-ahead reads (App.~\ref{app:la-calls}).

\paragraph{Nine networks.} We check TabPFN~v2 \citep{hollmann2025tabpfn}, TabPFN~3.5
\citep{priorlabs2026tabpfn35} as shipped and with the query fingerprinted as a new row, TabICLv2
\citep{qu2026tabiclv2}, TabDPT \citep{ma2025tabdpt}, Kumo Tabular Small and Large \citep{qu2026kumo}, and Seldon-mini
and Seldon \citep{angebault2026seldon}. TabPFN~v2 ($\psi=0.10$ with binary labels and 0.12 in regression) and TabPFN~3.5 with the
query as a new row (0.19 and 0.20) do not copy. Kumo-L copies partly with binary labels and not in regression (0.37 and
0.25). The other six copy in at least one task and are not part of the benchmark.

\paragraph{TabPFN~3.5 as shipped.} TabPFN~3.5 marks repeated rows with a fingerprint feature. As shipped, a query
that equals a context row gets the fingerprint of that row's first copy, and the network then returns that row's label
($\psi=0.60$ and 0.47). Fingerprinted as a new row, the query gets a fingerprint of its own, as a further repetition of
that row would, and the pull falls to 0.19 and 0.20. All our runs on TabPFN~3.5 use this setting (App.~\ref{app:repro}).
With TabPFN~3.5 as shipped, the rollout's \Rate on the benchmark is 0.17 below TabPFN~v2's in regression and 0.02
below for binary labels, paired by setup. With the query fingerprinted as a new row, it is level with TabPFN~v2
(within 0.02).

\input{sections_v2/tab_copy}

\subsection{TabPFN~v2 as the Network}
\label{app:v2}
\cref{tab:main-v2} repeats \cref{tab:main,tab:main-syn} with TabPFN~v2 as the network of the look-ahead, the
look-back, the rollout, $U_n$ and $V_n$. Below each of its rows, the table repeats in gray the same method on
TabPFN~3.5. \citet{ng2026tabmgp} average TabPFN~v2 over 8 ensemble members in regression
and 4 for class labels. Our rollout and look-ahead use one member, one forward pass per call, on all three networks.

\paragraph{Look-ahead.} Against the look-ahead on TabPFN~v2, the look-ahead on TabPFN~3.5 and on Kumo-L has the lower
\ES in three of the four groups, all but the real binary tables (0.53 and 0.57 against 0.50). On the synthetic binary
setups, the look-ahead on TabPFN~v2 covers 0.22 against a reference of 0.88 and reaches it on none of the four setups,
with the look-back 0.60. TabPFN~3.5 and Kumo-L cover 0.90 and 0.87 there without the look-back.

\paragraph{Rollout.} With binary labels, the rollout on TabPFN~3.5 has a higher \ES than the rollout on TabPFN~v2
(0.71 against 0.64 on the real tables, 0.78 against 0.55 on the synthetic setups). In regression, the two are level
(0.89 against 0.90, and 0.90 against 0.93). The main text keeps the rollout on TabPFN~3.5, so that the look-ahead and
the rollout it is compared with share a network.

\input{sections_v2/tab_main_v2}

%% file: sections_v2/tab_copy.tex
\begin{table}[tbp]
\caption{Copy check on nine networks (App.~\ref{app:copy}). $\psi$: pull of the prediction at a copied row toward that
row's label, where 0 is none and 1 a copy. $\rho$: ratio of the predictive variances with and without the row. A
Bayesian predictive has $\psi$ between 0.04 and 0.12 and $\rho$ slightly below 1.}
\label{tab:copy}
\centering
\footnotesize
\setlength{\tabcolsep}{4pt}
\begin{tabular}{@{}lccccc@{}}
\toprule
 & \multicolumn{2}{c}{Binary} & \multicolumn{3}{c}{Regression} \\
\cmidrule(lr){2-3}\cmidrule(l){4-6}
Network & $\psi$ & copies & $\psi$ & $\rho$ & copies \\
\midrule
TabPFN~v2 & 0.10 & no & 0.12 & 0.97 & no \\
TabPFN~3.5, query as a new row & 0.19 & no & 0.20 & 0.91 & no \\
Kumo Tabular Large (Kumo-L) & 0.37 & partly & 0.25 & 0.94 & no \\
Seldon-mini & 0.41 & copies & 0.33 & 0.86 & partly \\
Kumo Tabular Small & 0.23 & no & 0.60 & 0.53 & copies \\
TabPFN~3.5 as shipped & 0.60 & copies & 0.47 & 0.64 & copies \\
Seldon & 0.66 & copies & 0.60 & 0.50 & copies \\
TabICLv2 & 0.50 & copies & 0.77 & 0.08 & copies \\
TabDPT v1.3 & 0.75 & copies & 0.74 & 0.08 & copies \\
\bottomrule
\end{tabular}
\end{table}

%% file: sections_v2/tab_main_v2.tex
\begin{table}[t]
\caption{As \cref{tab:main,tab:main-syn}, with TabPFN~v2 as the network (App.~\ref{app:v2}). Below each row, in gray, the same method on TabPFN~3.5. $M$: the number of future rows, $\infty$ for the limit.}
\label{tab:main-v2}
\centering
\footnotesize
\setlength{\tabcolsep}{4pt}
\begin{tabular}{@{}lc@{\hskip 12pt}cccc@{\hskip 12pt}cccc@{\hskip 12pt}cccc@{\hskip 12pt}cccc@{}}
\toprule
 & & \multicolumn{4}{c}{Binary, real} & \multicolumn{4}{c}{Regression, real} & \multicolumn{4}{c}{Binary, synthetic} & \multicolumn{4}{c}{Regression, synthetic} \\
 & & \multicolumn{4}{c}{8 setups, ref.\ 0.89} & \multicolumn{4}{c}{9 setups, ref.\ 0.91} & \multicolumn{4}{c}{4 setups, ref.\ 0.88} & \multicolumn{4}{c}{7 setups, ref.\ 0.86} \\
\cmidrule(lr){3-6}\cmidrule(lr){7-10}\cmidrule(lr){11-14}\cmidrule(lr){15-18}
 & $M$ & \Rate & \textcolor{.!55}{\emph{ref?}} & \Size & \ES & \Rate & \textcolor{.!55}{\emph{ref?}} & \Size & \ES & \Rate & \textcolor{.!55}{\emph{ref?}} & \Size & \ES & \Rate & \textcolor{.!55}{\emph{ref?}} & \Size & \ES \\
\midrule
Look-ahead (v2) & $\infty$ & 0.94 & \textcolor{.!55}{7/8} & 0.18 & 0.50 & 0.79 & \textcolor{.!55}{3/9} & 0.68 & 0.96 & 0.22 & \textcolor{.!55}{0/4} & 0.26 & 0.60 & 0.86 & \textcolor{.!55}{5/7} & 1.30 & 1.06 \\
\textcolor{black!45}{Look-ahead (3.5)} & \textcolor{black!45}{$\infty$} & \textcolor{black!45}{0.92} & \textcolor{black!45}{6/8} & \textcolor{black!45}{0.18} & \textcolor{black!45}{0.53} & \textcolor{black!45}{0.89} & \textcolor{black!45}{5/9} & \textcolor{black!45}{0.73} & \textcolor{black!45}{0.91} & \textcolor{black!45}{0.90} & \textcolor{black!45}{3/4} & \textcolor{black!45}{0.35} & \textcolor{black!45}{0.51} & \textcolor{black!45}{0.86} & \textcolor{black!45}{6/7} & \textcolor{black!45}{0.79} & \textcolor{black!45}{0.94} \\
\quad + look-back (v2) & $\infty$ & 0.97 & \textcolor{.!55}{8/8} & 0.21 & 0.51 & 0.90 & \textcolor{.!55}{7/9} & 1.09 & 0.95 & 0.60 & \textcolor{.!55}{0/4} & 0.32 & 0.53 & 0.93 & \textcolor{.!55}{7/7} & 1.94 & 1.09 \\
\textcolor{black!45}{\quad + look-back (3.5)} & \textcolor{black!45}{$\infty$} & \textcolor{black!45}{0.98} & \textcolor{black!45}{8/8} & \textcolor{black!45}{0.21} & \textcolor{black!45}{0.51} & \textcolor{black!45}{0.97} & \textcolor{black!45}{9/9} & \textcolor{black!45}{1.10} & \textcolor{black!45}{0.92} & \textcolor{black!45}{0.90} & \textcolor{black!45}{3/4} & \textcolor{black!45}{0.35} & \textcolor{black!45}{0.51} & \textcolor{black!45}{0.99} & \textcolor{black!45}{7/7} & \textcolor{black!45}{2.67} & \textcolor{black!45}{1.04} \\ \midrule
Rollout (v2) & 500 & 0.96 & \textcolor{.!55}{7/8} & 0.27 & 0.64 & 0.88 & \textcolor{.!55}{7/9} & 0.64 & 0.90 & 0.93 & \textcolor{.!55}{4/4} & 0.48 & 0.55 & 0.98 & \textcolor{.!55}{7/7} & 1.49 & 0.93 \\
\textcolor{black!45}{Rollout (3.5)} & \textcolor{black!45}{500} & \textcolor{black!45}{0.97} & \textcolor{black!45}{7/8} & \textcolor{black!45}{0.30} & \textcolor{black!45}{0.71} & \textcolor{black!45}{0.88} & \textcolor{black!45}{7/9} & \textcolor{black!45}{0.68} & \textcolor{black!45}{0.89} & \textcolor{black!45}{0.95} & \textcolor{black!45}{4/4} & \textcolor{black!45}{0.66} & \textcolor{black!45}{0.78} & \textcolor{black!45}{0.95} & \textcolor{black!45}{7/7} & \textcolor{black!45}{0.90} & \textcolor{black!45}{0.90} \\ \midrule
$U_n$ (v2) & $\infty$ & 0.95 & \textcolor{.!55}{7/8} & 0.25 & 0.53 & 0.92 & \textcolor{.!55}{8/9} & 1.49 & 1.01 & 0.51 & \textcolor{.!55}{0/4} & 0.50 & 0.60 & 0.90 & \textcolor{.!55}{7/7} & 2.35 & 1.14 \\
\textcolor{black!45}{$U_n$ (3.5)} & \textcolor{black!45}{$\infty$} & \textcolor{black!45}{0.93} & \textcolor{black!45}{6/8} & \textcolor{black!45}{0.25} & \textcolor{black!45}{0.55} & \textcolor{black!45}{0.99} & \textcolor{black!45}{9/9} & \textcolor{black!45}{2.30} & \textcolor{black!45}{1.01} & \textcolor{black!45}{1.00} & \textcolor{black!45}{4/4} & \textcolor{black!45}{1.22} & \textcolor{black!45}{0.62} & \textcolor{black!45}{0.99} & \textcolor{black!45}{7/7} & \textcolor{black!45}{2.72} & \textcolor{black!45}{1.04} \\
$V_n$ (v2) & $\infty$ & 0.95 & \textcolor{.!55}{7/8} & 0.21 & 0.52 & 0.98 & \textcolor{.!55}{9/9} & 2.11 & 1.01 & 0.50 & \textcolor{.!55}{0/4} & 0.43 & 0.60 & 0.92 & \textcolor{.!55}{7/7} & 2.35 & 1.13 \\
\textcolor{black!45}{$V_n$ (3.5)} & \textcolor{black!45}{$\infty$} & \textcolor{black!45}{0.93} & \textcolor{black!45}{7/8} & \textcolor{black!45}{0.20} & \textcolor{black!45}{0.53} & \textcolor{black!45}{1.00} & \textcolor{black!45}{9/9} & \textcolor{black!45}{2.32} & \textcolor{black!45}{0.99} & \textcolor{black!45}{0.84} & \textcolor{black!45}{3/4} & \textcolor{black!45}{0.46} & \textcolor{black!45}{0.61} & \textcolor{black!45}{1.00} & \textcolor{black!45}{7/7} & \textcolor{black!45}{4.00} & \textcolor{black!45}{1.11} \\
\bottomrule
\end{tabular}
\end{table}

%% file: sections_v2/app_flowmgp.tex
\section{FlowMGP and the Cached Sampler}
\label{sec:flowmgp}
Flow and diffusion models for tables synthesize or impute rows, from GANs \citep{xu2019ctgan} to diffusion
\citep{kotelnikov2023tabddpm,zhang2024tabsyn} and gradient-boosted flows \citep{jolicoeur2024forestflow}, but none of them
generates the future labels of a martingale posterior jointly given a context of observed rows. To compare the
look-ahead with the strongest trained alternative we could build, we therefore designed such a sampler, trained it on a
prior of its own and tested its coherence. This appendix describes it.

The look-ahead replaces the rollout by two moments of the regression function. FlowMGP keeps the rollout's completed tables, but generates the labels of all future rows jointly in one pass instead of autoregressively, while keeping their coupling. App.~\ref{app:buffer} describes the Buffer, the cached autoregressive
sampler of \citet{hassan2026buffer}, which shares FlowMGP's network size, prior and training schedule.

\subsection{A Joint Predictive}
\label{sec:flow-joint}
The martingale posterior depends only on the joint law of the imputed rows, not on whether they are drawn one at a time. As in the rollout, we draw the covariates $x_{n+1:N}$ of the $M$ future rows from the P\'olya urn. Our PFN then samples their labels from a learned joint distribution ${q_\phi(y_{n+1:N}\mid x_{n+1:N},D)}$, which approximates the Bayesian joint
predictive ${p(y_{n+1:N}\mid x_{n+1:N},D)}$ of its training prior (\cref{sec:flow-prior}). Each completed
table yields one posterior draw $\theta(F_N^{(b)})$ and the process is repeated for $b=1,\dots,B$ (\cref{fig:rollout-flow}).

\subsection{Flow Matching and Sampling}
\label{sec:flow-sampling}
\label{app:solver}
Flow matching learns a velocity field $v(z, t)$ whose ODE ${\dot z^{(t)} = v(z^{(t)},t)}$ represents the flow from a latent to a target distribution
\citep{lipman2023flow,liu2023rectified,albergo2023interpolants}. For straight paths ${z^{(t)} = (1-t)\,y + t\,\varepsilon}$,
$\varepsilon\sim\mathcal N(0, I)$ between label ($t=0$) and noise ($t=1$), the field that generates the marginal path is
{\setlength{\abovedisplayskip}{5pt}\setlength{\belowdisplayskip}{6pt}
\[ v(z,t) = \bigl(z - \mathbb{E}[\,y \mid z^{(t)} = z\,]\bigr)/t.\]}%
Thus, it suffices to train the network on the clean-label prediction $\hat y_\phi(z^{(t)},t)\approx\mathbb{E}[y\mid z^{(t)}]$ by least squares, where the expectation is also conditional on $x_{n+1:N}$ and $D$. Sampling integrates the ODE from $t=1$ to $t=0$ with
DPM-Solver++(2M) \citep{lu2022dpmsolverpp} over ten network calls. The calls sit on a grid shifted toward the noisy end, where the
coupling of the future rows is decided,
\begin{equation*}
  t_k = \frac{2u_k}{1 + u_k}, \qquad u_k = 1 - \frac{k}{10}, \qquad k = 0, \dots, 9,
\end{equation*}
that is $t_{0:9} = 1, 0.947, 0.889, 0.824, 0.750, 0.667, 0.571, 0.462, 0.333, 0.182$. Starting from pure noise $z^{(1)} = \varepsilon \sim N(0, I)$, call $k$ returns the estimates
$\hat y_k = \hat y_\phi(z^{(t_k)}, t_k)$ of all future labels at once. With $\lambda_t = \log\bigl((1-t)/t\bigr)$ and
$h_k = \lambda_{t_{k+1}} - \lambda_{t_k}$, the solver then sets, for $k = 0, \dots, 8$,
\begin{equation*}
  z^{(t_{k+1})} = \frac{t_{k+1}}{t_k}\, z^{(t_k)} + \Bigl(1 - \frac{t_{k+1}}{t_k}\Bigr) \tilde{y}_k, \qquad
  \tilde{y}_k = \begin{cases} \hat y_k, & k \le 1, \\[2pt] \hat y_k + \dfrac{h_k}{2h_{k-1}}\,\bigl(\hat y_k - \hat y_{k-1}\bigr), & k \ge 2. \end{cases}
\end{equation*}
Each step moves every noisy label toward $\tilde{y}_k$ by the share $1 - t_{k+1}/t_k$. From the third call on, $\tilde{y}_k$ extrapolates the
last two estimates. At $k = 0$ there is no earlier estimate, and at $k = 1$ the weight $h_1/(2h_0)$ vanishes since
$\lambda_{t_0} = -\infty$. After the tenth call the estimates $\hat y_9$ are the labels (binary labels are their signs). Within one draw, FlowMGP needs ten network calls where the rollout needs $M$ consecutive calls, so the advantage grows with the horizon.

\begin{figure}[t]
  \begin{minipage}[b]{0.47\textwidth}\raggedright
  \input{figures/method}
  \end{minipage}\hfill
  \begin{minipage}[b]{0.52\textwidth}\raggedleft
  \input{figures/recipe_narrow}
  \end{minipage}

  \vspace{4pt}
  \begin{minipage}[t]{0.45\textwidth}
  \caption{Rollout against joint generation. (a) TabMGP: one TFM call per future row, each on a context extended by the earlier draws.
  (b) FlowMGP: all future labels at once. Each future row sees the context $D$ and the other rows' noisy labels
  $\smash{z_{n+1:N}^{(t)}}$ (red: attention of row $j$), which are updated over ten calls. Each completed table gives one
  posterior draw $\theta(F_N^{(b)})$.}
  \label{fig:rollout-flow}
  \end{minipage}\hfill
  \begin{minipage}[t]{0.52\textwidth}
  \caption{The prior's recipe (App.~\ref{sec:flow-prior}). Top: the two sources of the training tasks and their shares.
  Below: what the regression and the binary model change on the SCM tables, and the exact laws.}
  \label{fig:recipe}
  \end{minipage}
\end{figure}

\subsection{Architecture}
\label{sec:flow-coupling}
Each row is one token, without positional encoding over rows. As in TFMs \citep{hollmann2025tabpfn,qu2026tabiclv2}, context rows enter as embeddings of their covariates $x_i$ and their label $y_i$ and attend to context rows only, so the context is encoded once and cached. Query rows (the future rows) enter with their covariates $x_j$, $j>n$, their noisy label $\smash{z_j^{(t)}}$ and the time $t$. They attend to the context and, unlike in TFMs, to each other, which couples the generated labels (\cref{fig:rollout-flow} (b)). Binary labels are encoded as $\pm1$ and get a separate network of the same architecture, which outputs a logit $\ell_j$ per row and is trained by cross-entropy. With the logistic function $\sigma$, the conditional mean of the label is $\hat y_j = 2\sigma(\ell_j) - 1$, so both tasks share the sampler. Multiclass labels would need a vector-valued noisy label per row and are not covered. \cref{tab:hyper} lists the network's size.

\begin{table}[htbp]
  \centering\small
  \caption{Hyperparameters of FlowMGP, shared by the regression and the binary model and by the Buffer. Pairs are regression / binary.
  The transformer is pre-norm with GELU activations.}
  \label{tab:hyper}
  \begin{tabular}{@{}lr@{}}
    \toprule
    Setting & Value \\
    \midrule
    Transformer layers & 8 \\
    Model width & 384 \\
    Attention heads & 6 \\
    Feed-forward width & 1536 \\
    Dropout & 0 \\
    Sinusoidal features of the time $t$ & 64 \\
    Parameters & 14.8M / 14.7M \\
    \midrule
    Training steps & 200{,}000 \\
    Tasks per step (batchsize) & 64 \\
    Flow time $t$ per task & $U(0, 1)$ \\
    Loss weighting in $t$ & none \\
    Optimizer & AdamW \\
    $\beta_1$, $\beta_2$ & 0.9, 0.99 \\
    Weight decay & 0.01 \\
    Peak learning rate & $3\cdot10^{-4}$ \\
    Linear warm-up steps & 2000 \\
    Learning-rate decay & cosine to 0 \\
    Gradient-norm clipping & 1 \\
    EMA decay & 0.9995 \\
    Precision & bfloat16 \\
    \bottomrule
  \end{tabular}
\end{table}

\subsection{Prior and Training}
\label{sec:flow-prior}\label{app:prior}
Our network is mainly trained on synthetic tables with up to 12 covariates generated by the TabICLv2 SCM prior \citep{qu2026tabiclv2}.
We use this prior because it is public.
We cut each standardized table into disjoint subsets of $n\le 256$ context rows plus $m\le 512$ future rows for which labels have to be generated, since a whole table would reveal its label sum.
 This prior is built for single prediction tasks, yet the objective posed by MGP requires joint labels of many future rows. Moreover, joint labels are generated for copies of observed rows, which is exactly what the prior cannot provide, since this requires fresh labels for copied covariates. Labels from the prior do not carry their own noise, only hidden state a copy would inherit. We therefore adapt the prior in three ways, partly differing between regression and classification.
\begin{enumerate}
    \item 25\,\% of the training tasks come from an exact law with a known $p(y\mid x,\theta)$ instead of an SCM. In half
    of them, the future rows are urn copies of observed rows with labels drawn afresh from the task's rule.

    \item In regression, 10\,\% of the SCM tables get their label replaced by an observation model with explicit noise,
    and their future rows are urn copies with fresh noise. With binary labels, half of the SCM tables pass their labels
    through a noisy channel, so that two rows with equal covariates can disagree.

    \item We apply a slot scatter to 75\,\% of all training tasks, placing the $d$ columns in $d$ distinct input slots drawn at random from the 12. The remaining tasks keep the layout used at inference (slots $1,\dots,d$). Tables with many features are rare in the prior, so the high slots ($d \ge 9$) would hardly be trained, causing the model to shrink the coefficients of these slots toward zero and to be too narrow there.
\end{enumerate}
\cref{fig:recipe} gives an overview, and the paragraphs below give every part. The training sizes ($d\le12$,
$n\le256$, $N-n\le512$) cover the main benchmark ($n\le100$, $N-n=500$). Beyond them, the network extrapolates.

The parts of the prior were chosen in pilot runs with one seed per variant. The early pilots and the binary pilots were judged
on the prior alone, by the energy distance of the generated posterior to the exact one on exact-law tasks. The final regression
recipe was chosen on ten real cells, seven of the benchmark's nine real regression setups and three TabArena tables ($n = 100$,
500 future rows). For the binary model, the range of the label noise was set with the benchmark's label noise in view, and the
final model was chosen on the benchmark. The results on the main benchmark are therefore partly in-sample for these choices.

\paragraph{Batches.} 64 tasks per step. A whole batch is either SCM by 75\,\% chance or exact law by 25\,\%, and all its tasks
  share one $n \sim U\{1,\dots,256\}$ and one $m \sim U\{1,\dots,512\}$. An SCM batch holds 16 tables of 3072 rows, each cut
  into 4 disjoint random subsets of $n + m$ rows. The number of features $d$ comes per SCM table from the generator (1 to 12) and per exact-law task
  from $U\{1,\dots,12\}$.
\paragraph{Regression (exact law).} The exact-law tasks for the regression model are equally drawn from one of the following three laws.
All three share one frame. Covariates $x \sim N(0, I_d)$, a noise variance $\sigma^2 \sim \mathrm{InvGamma}(4, 1.5)$ (shape,
scale) and labels $y = f(x) + \sigma\varepsilon$ with $\varepsilon \sim N(0, 1)$. They differ only in the random function $f$.
Given $\sigma^2$, $f$ is Gaussian with prior variance $\sigma^2$ for its offset and $2\sigma^2$ for the part that depends on
$x$, so $x$ explains about two thirds of the label variance. Hence the joint law of the labels of any set of rows is known in
closed form, which gives fresh labels for copied rows and an exact posterior to compare with.
\begin{itemize}
  \item \textbf{Linear:} $f(x) = \beta_0 + x^\top\beta$ with $\beta_0 \sim N(0, \sigma^2)$ and $\beta_j \sim N(0, 2\sigma^2/d)$,
  that is Bayesian linear regression with a normal-inverse-gamma prior.
  \item \textbf{Polynomial:} The linear law plus the quadratic terms $(x_j^2 - 1)/\sqrt2$ and all pairwise products $x_j x_k$,
  each with a Gaussian coefficient. A share $\rho \sim U\{0, 0.4, 0.8\}$ of the variance $2\sigma^2$ goes to these nonlinear
  terms (half to the quadratic and half to the pairwise ones) and $1 - \rho$ to the linear terms. $\rho = 0$ is the purely linear law.
  In addition, each column is nominal with probability 0.3. A nominal column takes one of $K \sim U\{2, \dots, 5\}$ categories
  with Dirichlet(1) frequencies instead of a Gaussian value and enters $f$ only through one Gaussian effect per category.
  \item \textbf{Gaussian process:} $f \sim \mathcal{GP}(0, \sigma^2 k)$ with a linear plus a squared-exponential kernel,
  \begin{equation*}
    k(x, x') = 1 + 2(1 - \rho)\,\frac{x^\top x'}{d} + 2\rho\,\exp\Bigl(-\frac{\lVert x - x'\rVert^2}{2\ell^2 d}\Bigr),
  \end{equation*}
  where $\rho \sim U\{0, 0.4, 0.8\}$ is the share of the squared-exponential part and $\ell \sim U\{0.5, 1, 2\}$ its length
  scale. $\rho = 0$ is again the purely linear law.
\end{itemize}

\paragraph{Regression (SCM).} 10\,\% of SCM tables for regression training are modified by swapping the label with an observation model $y=g(x_S)+s(x_S)\varepsilon$. We draw $S$ as a random subset of $U\{1,\dots,d\}$ columns and $g$
  as a standardized function from the TabICLv2 prior. The second term is a noise scale $s(x_S)$ and a Gaussian or Student-$t$ error $\varepsilon$. 20\,\% of these tables are null ($y$ independent of $x$). The noise scale is log-uniform on $[0.01, 3]$. Tables are
  heteroscedastic on half of the non-null tables, $s(x) = s_0 \exp(c\,h(x_S))$, $c \sim U(0, 1)$, and $\varepsilon$ is Student-$t$ with
  $\mathrm{df} \sim U(2.5, 30)$ on 30\,\% of the tables, else Gaussian. Labels are clipped at $\pm 4$ sd and standardized with
  constants that stay fixed for the copies' fresh labels.

\paragraph{Binary (exact law).} An exact-law task for the binary model is a logistic regression with covariates
$x \sim N(0, I_d)$ and the logit
\begin{equation*}
  \ell(x) = b + w^\top x + \sum_{k=1}^{2} c_k\, x_{i_k} x_{j_k} ,
\end{equation*}
whose two pairs of different features $i_k \neq j_k$ are drawn uniformly per task (none for $d = 1$). The coefficients are
independent, $b \sim N(0, 1)$, $w_j \sim N(0, 6.75/d)$ and $c_k \sim N(0, 1)$, so the linear part $w^\top x$ has the variance
$6.75$ for every $d$, which keeps tasks of different width comparably hard. Since $p(y \mid x, \theta)$ is known, copied rows get
fresh labels as exact draws from the rule.

\paragraph{Binary (SCM).} Half of the SCM tables for the binary model pass their labels through a noisy channel. With one
noise level $\eta \sim U(0.05, 0.3)$ per table and $q$ the table's share of positive labels, the observed label is
$y_{\mathrm{obs}} = (1 - u)\, y + u\, r$ with $u \sim \mathrm{Bernoulli}(\eta)$ and $r \sim \mathrm{Bernoulli}(q)$ drawn
independently per row. A label is thus kept with probability $1 - \eta$ and otherwise replaced by a draw that ignores the
row's covariates, so $p(y_{\mathrm{obs}} = 1 \mid x) = (1 - \eta)\, p(y = 1 \mid x) + \eta\, q$ and the share of positive
labels stays $q$ in expectation. The channel is applied to all 3072 labels of a table before the cut, so context and future
labels are both noisy and the training target is the noisy label.

\paragraph{Urn.} Future row $i$ copies one of the $n + i - 1$ earlier rows uniformly (context and earlier copies) and gets a
  fresh label from the known $p(y \mid x, \theta)$. Urn tasks are half of the tasks with exact law and, in regression, all tasks of the 10\,\%
  relabeled SCM tables. In total this makes 20\,\% of all regression tasks, 12.5\,\% of all binary tasks. All other future rows are further rows of
  the table (SCM) or fresh draws (exact law).

\paragraph{Standardization.} Covariates and regression labels of an SCM table are clipped at 4 sd and standardized over
  its 3072 rows. Regression labels then get a random location and scale per table, $y \leftarrow a + b\,y$,
  $a \sim U(-1, 1)$, $\log b \sim U(-0.5, 0.3)$. Tasks from exact laws are used as drawn. At inference, the benchmark tables come
  standardized by population moments. The model does not standardize by the context.
\paragraph{Training.} Both models share one network and one training schedule, listed in \cref{tab:hyper}. They
differ in the encoding of the label, in the loss and in the two parts of the prior named above. Each model is
trained once, for 200{,}000 steps. All results use the EMA weights after the last step.

\subsection{Projectivity}
\label{app:flow-proj}

The first $m$ rows of an autoregressive rollout have the same law whatever the horizon. FlowMGP has to learn this, so we
measure it on synthetic tasks with an exact joint. We compare the posterior of $\theta$ from the first $m$ of $M$ rows
generated in one pass with that from $m$ rows generated directly, for $n=20$ to 250, $m=50$ to 300 and $M$ up to 2000,
beyond the trained 512, with 128 tasks per setting. In 46 of 48 comparisons, the two posteriors differ by at most half of
FlowMGP's distance (ES) to the exact posterior, with variances within 10\,\%. The other two, $m=50$ of $M=500$ rows at
$n=20$ and 100, exceed this tolerance by 0.003 and 0.002. Single regression labels agree less well, with the first labels
of a longer pass 3 to 13\,\% more variable. On the 28 setups of the benchmark, the first $m$ of 500 rows and a direct
generation of $m$ rows agree within 4\,\% in \Size and 3\,\% in \ES.

\subsection{The Cached Sampler}
\label{app:buffer}
The Buffer is our implementation of the cached autoregressive sampler of \citet{hassan2026buffer}. It generates the
future labels one at a time, as a rollout does, but encodes the observed rows only once. The labels generated so far
sit in a buffer of at most 32 rows, to which the next row attends together with the cached context. After every 32
rows, the buffer is merged into the context, which is then encoded again.

We train it from scratch on FlowMGP's two priors, with FlowMGP's network size, optimizer and 200{,}000 steps
(\cref{tab:hyper}), one model for regression and one for binary labels. A training task holds a context of up to 736
rows, of which up to 480 are urn copies with fresh labels, as after merges, a buffer of 1 to 32 labeled rows and 128
target rows, half of which see the context only.

On the benchmark at $M=500$, the Buffer reaches the reference on 26 of the 28 setups and FlowMGP on 25
(\cref{tab:main,tab:main-syn}). Its \ES is within 5\,\% of FlowMGP's in three of the four groups and 13\,\% lower on the
synthetic regression setups. Per posterior, it takes 5.05\,s against FlowMGP's 1.65\,s, on one RTX A6000 in the same
jobs (\cref{sec:cost}).

%% file: figures/method.tex
\begin{tikzpicture}[x=1cm, y=1cm, font=\scriptsize, >={Stealth[length=1.5mm]}, line width=0.5pt,   %
    ctx/.style={draw=black, fill=teal!15},              %
    fut/.style={draw=black, fill=white},
    noisy/.style={draw=black, pattern=north east lines, pattern color=orange!85!black},
    clean/.style={draw=black, fill=blue!20},
    net/.style={draw=black, rounded corners=2pt, fill=yellow!22, minimum width=0.8cm, minimum height=0.55cm, inner sep=1.5pt},
    att/.style={->, red!75!black, semithick},
    flow/.style={->, black, semithick},
    urn/.style={densely dashed, black!80},
    note/.style={font=\tiny, black, inner sep=1pt}]
  \node[anchor=west, font=\scriptsize\bfseries] at (-0.05,5.2) {(a) Rollout (TabMGP)};
  \draw[ctx] (0.3,4.2) rectangle (2.4,4.65) node[midway, font=\tiny] {$D$, $(x, y)_{n+1:i-1}$};
  \node[net, align=center] (tfm) at (3.3,4.425) {TFM};
  \draw[flow] (2.4,4.425) -- (tfm);
  \draw[clean] (4.15,4.225) rectangle (4.75,4.625) node[midway] {$y_i$};
  \draw[flow] (tfm) -- (4.15,4.425);
  \draw[flow] (4.45,4.625) |- (1.35,4.87) node[note, pos=0.75, above] {append, $i \to i+1$} -- (1.35,4.65);
  \draw[urn, ->] (1.35,4.2) |- (3.15,3.75) node[note, pos=0.75, below] {urn};
  \node[note] at (3.3,3.75) {$x_i$};
  \draw[flow] (3.3,3.85) -- (tfm);
  \node[note, anchor=west, align=left] at (4.95,4.425) {one call per future row:\\ $M$ calls in sequence};
  \node[anchor=west, font=\scriptsize\bfseries] at (-0.05,3.32) {(b) Joint generation (FlowMGP)};
  \draw[ctx] (0.35,2.5) rectangle (1.35,3.0) node[midway] {$x_{1:n}$};
  \draw[ctx] (1.35,2.5) rectangle (1.95,3.0) node[midway] {$y_{1:n}$};
  \node[anchor=east] at (0.08,2.75) {$D$};
  \foreach \r in {0,...,4} {
    \pgfmathsetmacro{\yt}{2.4 - 0.4*\r} \pgfmathsetmacro{\yb}{2.0 - 0.4*\r}
    \draw[fut] (0.35,\yb) rectangle (1.35,\yt);
    \draw[noisy] (1.35,\yb) rectangle (1.95,\yt);
  }
  \node at (0.85,1.4) {$x_j$};
  \node[fill=white, inner sep=0.5pt] at (1.65,1.4) {$z_j^{(t)}$};
  \draw[red!75!black, thick] (0.33,1.18) rectangle (1.97,1.62);
  \draw[urn] (0.33,2.95) -- (0.2,2.95) -- (0.2,1.66) -- (0.33,1.66);
  \draw[urn, ->] (0.2,1.66) |- (0.31,1.4);
  \node[note, rotate=90] at (0.08,2.05) {urn};
  \draw[att] (1.97,1.48) to[out=10, in=-10, looseness=1.3] (1.95,2.75);
  \draw[att] (1.97,1.32) to[out=-10, in=10, looseness=1.3] (1.95,0.6);
  \node[net, align=center] (f) at (3.3,1.4) {PFN\\[-1pt] {\tiny (ours)}};
  \draw[flow] (2.45,1.4) -- (f);
  \draw[flow] (3.3,0.68) node[note, below] {$t$} -- (f);
  \foreach \r in {0,...,4} {
    \pgfmathsetmacro{\yt}{2.4 - 0.4*\r} \pgfmathsetmacro{\yb}{2.0 - 0.4*\r}
    \draw[clean] (4.2,\yb) rectangle (4.75,\yt);
  }
  \node at (4.475,1.4) {$\hat y_j$};
  \draw[flow] (f) -- (4.2,1.4);
  \draw[flow] (4.475,0.4) -- (4.475,0.12) -- (1.65,0.12) node[note, pos=0.5, below] {update $z_{n+1:N}^{(t)}$, 10 calls} -- (1.65,0.4);
  \node[net, font=\tiny, minimum width=0.6cm, fill=violet!12] (theta) at (5.48,1.4) {$\theta(F_N^{(b)})$};
  \draw[flow] (4.75,1.4) -- (theta);
  \foreach \h [count=\k from 0] in {0.12,0.3,0.55,0.75,0.6,0.35,0.15} {
    \fill[blue!45] (6.27+0.15*\k,0.95) rectangle ++(0.13,\h);
  }
  \draw[black] (6.22,0.95) -- (7.33,0.95);
  \draw[flow] (theta) -- (6.17,1.4);
  \node[note, align=center] at (6.78,2.0) {posterior of $\theta$};
  \node[note] at (6.78,0.78) {$b = 1, \dots, B$};
\end{tikzpicture}

%% file: figures/recipe_narrow.tex
\begin{tikzpicture}[x=1cm, y=1cm, font=\scriptsize, line width=0.5pt]
  \definecolor{scmF}{RGB}{226,232,240}\definecolor{scmC}{RGB}{71,85,105}
  \definecolor{ancF}{RGB}{220,252,231}\definecolor{ancC}{RGB}{21,128,61}
  \definecolor{rgF}{RGB}{237,233,254}\definecolor{rgC}{RGB}{109,40,217}
  \definecolor{bnF}{RGB}{255,237,213}\definecolor{bnC}{RGB}{194,65,12}
  \draw[scmC, fill=scmF, rounded corners=3pt] (0,0) rectangle (6.55,0.7);
  \node[text=scmC] at (3.275,0.35) {\textbf{SCM tables} (TabICLv2 prior)\quad 75\,\%};
  \draw[ancC, fill=ancF, rounded corners=3pt] (6.7,0) rectangle (8.85,0.7);
  \node[text=ancC] at (7.775,0.35) {\textbf{exact law}\enspace 25\,\%};
  \foreach \xa/\xb/\xm/\C/\F/\head/\body in {
      0/3.2/1.6/rgC/rgF/regression model/{10\,\% of the tables\\ get a new label\\[0.6ex]
        $y = g(x_S) + s(x_S)\,\varepsilon$\\[0.6ex] future rows: urn copies\\ with a fresh $\varepsilon$},
      3.35/6.55/4.95/bnC/bnF/binary model/{50\,\% of the tables\\ get label noise\\[0.6ex]
        $y_{\mathrm{obs}} = (1 - u)\,y + u\,r$\\[0.6ex] $u \sim \mathrm{Bernoulli}(\eta)$\\ $r \sim \mathrm{Bernoulli}(q)$}} {
    \draw[\C, fill=\F, rounded corners=2pt] (\xa,-0.55) rectangle (\xb,-3.3);
    \begin{scope}
      \clip[rounded corners=2pt] (\xa,-0.55) rectangle (\xb,-3.3);
      \fill[\C!25] (\xa,-0.55) rectangle (\xb,-0.95);
    \end{scope}
    \draw[\C] (\xa,-0.95) -- (\xb,-0.95);
    \draw[\C, rounded corners=2pt] (\xa,-0.55) rectangle (\xb,-3.3);
    \node[text=\C, font=\scriptsize\bfseries] at (\xm,-0.75) {\head};
    \node[text=\C, align=center] at (\xm,-2.125) {\body};
  }
  \draw[ancC, fill=ancF, rounded corners=2pt] (6.7,-0.55) rectangle (8.85,-3.3);
  \node[text=ancC, align=center] at (7.775,-1.925)
    {\textcolor{rgC}{\textbf{regression}}\\ \textcolor{rgC}{linear,}\\ \textcolor{rgC}{polynomial, GP}\\[0.6ex]
     \textcolor{bnC}{\textbf{binary}}\\ \textcolor{bnC}{logistic rule}\\[0.6ex] half of the tasks:\\ urn copies};
  \draw[scmC, line width=1pt] (1.6,-0.55) -- (1.6,-0.275) -- (4.95,-0.275) -- (4.95,-0.55) (3.275,0) -- (3.275,-0.275);
  \draw[ancC, line width=1pt] (7.775,0) -- (7.775,-0.55);
  \draw[decorate, decoration={brace, amplitude=4pt}, scmC] (0,0.82) -- (8.85,0.82)
    node[midway, above=4pt, text=black]
    {every task: $d \le 12$ covariates,\enspace $n \le 256$ context rows,\enspace $m \le 512$ future rows};
\end{tikzpicture}